\documentclass{article} 
\usepackage{iclr2027_conference,times}

\usepackage{amsmath,amsfonts,bm}

\def\eqref#1{equation~\ref{#1}}

\def\1{\bm{1}}

\DeclareMathAlphabet{\mathsfit}{\encodingdefault}{\sfdefault}{m}{sl}
\SetMathAlphabet{\mathsfit}{bold}{\encodingdefault}{\sfdefault}{bx}{n}

\usepackage{hyperref}
\usepackage{url}
\usepackage{graphicx}
\usepackage{subcaption}

\usepackage{booktabs}
\usepackage{tabularx}
\usepackage[table]{xcolor}
\PassOptionsToPackage{dvipsnames}{xcolor}

\usepackage{xcolor}
\usepackage{listings}

\definecolor{algocomment}{RGB}{90,120,90}
\definecolor{algopink}{RGB}{190,60,120}
\definecolor{algoblue}{RGB}{40,100,190}

\definecolor{tabsection}{HTML}{F9F9E9}
\usepackage[dvipsnames]{xcolor}

\usepackage{listings}
\usepackage{float}
\usepackage{tcolorbox}

\definecolor{algocomment}{RGB}{70,130,135}
\definecolor{algopink}{RGB}{220,45,120}
\definecolor{algoblue}{RGB}{40,60,255}
\definecolor{algogreen}{RGB}{0,150,10}
\providecolor{RedViolet}{cmyk}{0.07,0.90,0,0.34}

\lstdefinelanguage{trainalgo}{
  sensitive=true,
  morecomment=[l]{\#},
  commentstyle=\color{algocomment},
  alsoletter={_},
  morekeywords={
    uniform,randn_like,haar,
    net,l2_loss,clip,randn
  },
  keywordstyle=\color{algopink},
  literate=
    {t*}{{{\color{algogreen}t*}}}2
    {htime}{{{\color{algogreen}htime}}}2
    {*}{{{\color{algoblue}*}}}1
    {+}{{{\color{algoblue}+}}}1
    {-}{{{\color{algoblue}-}}}1
    {/}{{{\color{algoblue}/}}}1,
}

\newlength{\snippetheight}
\newcounter{snippet}
\renewcommand{\thesnippet}{\arabic{snippet}}

\newcommand{\snippettitle}[2]{%
  \refstepcounter{snippet}%
  \label{#1}%
  {\bfseries\footnotesize Snippet~\thesnippet. #2}%
}

\title{A Spectral Perspective on Latent Diffusion Language Models}

\author{
\makebox[\textwidth][c]{
Nikita Starodubcev$^{1}$ \quad
Denis Kuznedelev$^{1}$ \quad
Ilia Sudakov$^{1}$
} \\
\makebox[\textwidth][c]{
\textbf{Viacheslav Meshchaninov}$^{2}$ \quad
\textbf{Dmitry Baranchuk}$^{1}$
}
\vspace{3mm} \\
\makebox[\textwidth][c]{
$^{1}$Yandex Research\quad
$^{2}$Constructor University
}
}

\iclrfinalcopy 
\begin{document}

\maketitle

\begin{abstract}

A spectral Fourier perspective provides a natural lens for understanding visual Diffusion Models. This view inspires a broad range of insights and practical methods. 
Unlike vision, the text domain does not naturally admit a spectral interpretation due to its discrete nature. 
However, the rise of {latent Diffusion Language Models (DLMs)}, which perform diffusion in the continuous representation space of pretrained text encoders, makes the spectral perspective more natural to investigate in the text domain. 
In this work, we study {latent} DLMs through a Fourier lens. 
We show that the representation spaces of widely used text models, such as Qwen3.8, Gemma 4, and Nemotron-3, exhibit an approximate power-law spectral structure across sequence length, similar to that observed in images.
Notably, this phenomenon persists across different model sizes, architectural families, data domains, training specializations, and instruction-tuning settings.
We then analyze the information carried by different frequency bands and uncover a key distinction from vision: high-frequency components in text retain more energy and carry more information about the original input. 
{Motivated by these observations, we introduce a frequency-aware diffusion strategy that processes low- and high-frequency components separately across diffusion timesteps.}
Across multiple tasks and representation spaces, this approach yields consistent improvements.



\end{abstract}

\section{Introduction}

An insightful framework for analyzing visual Diffusion Models (DMs)~\citep{ho2020denoising, song2019generative, lipman2023flow} is through a \textit{spectral perspective}~\citep{dieleman2024spectral, falck2025fourier}: the Fourier power spectrum of natural images approximately follows a power law, with most of the signal energy concentrated at low spatial frequencies~\citep{van1996modelling, torralba2003statistics, simoncelli2001natural}. This implies the existence of a frequency hierarchy: high-frequency components are destroyed first during the noising process, followed by lower-frequency components, resulting in a coarse-to-fine reconstruction process during generation~\citep{rissanen2023generative,hoogeboom2023blurring,phung2023wavelet}. Beyond vision, similar power-law spectral structure also appears in audio and speech, motivating frequency-aware generative modeling in these domains~\citep{khatami2018origins,koizumi2022specgrad}.

This perspective gives rise to a wide range of methods that improve different aspects of DMs, including generation quality~\citep{pavasovic2026wait,qian2024boosting},  latent space diffusability~\citep{skorokhodov2025diffusability,ning2026spectrum}, and sampling speed~\citep{starodubcev2026scalewise,phung2023wavelet,yang2023diffusion,han2026adaptive}. Notably, it applies across different image representations, including raw pixels~\citep{li2026back, ma2026deco} and continuous latent spaces~\citep{skorokhodov2025diffusability}.

However, it remains unclear whether the \textit{spectral perspective} is also applicable to Diffusion Language Models (DLMs). For discrete DLMs~\citep{hoogeboom2021argmax,austin2021structured,campbell2022continuous,gat2024discrete}, it is not obvious how to investigate such a perspective, since the discrete diffusion space does not admit a natural notion of frequency.

The rapid rise of DLMs brings ideas from vision DMs into the text domain. For example, a promising direction is to train latent DLMs in the representation space of a pretrained text encoder. This direction is inspired by latent DMs in vision~\citep{rombach2022high, esser2024scaling, kingma2013auto, zheng2026diffusion}, where an encoder maps an image into a compact continuous representation~\citep{oquab2023dinov2}, and the DM is then trained to model the distribution of these latent codes. For text, instead of applying diffusion directly to discrete tokens, these models first map text into continuous representations and then perform the diffusion process in the resulting continuous space~\citep{hu2026elf, hu2024flow, li2022diffusionlm, dieleman2022continuous, chen2026langflow}.

So, the move toward continuous representations makes it natural to ask whether the \textit{spectral perspective} also extends to latent DLMs.



\begin{figure*}[t]
    \centering
    \begin{subfigure}[t]{0.495\linewidth}
        \centering
        \includegraphics[width=\linewidth]{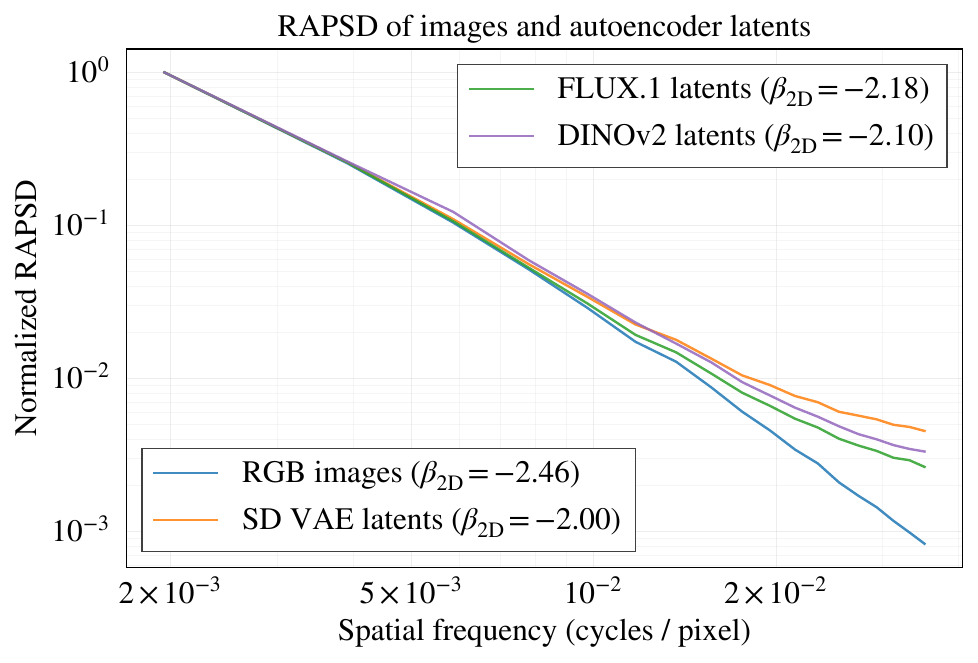}
        \caption{}
        \label{fig:spectrum_a}
    \end{subfigure}
    \hfill
    \begin{subfigure}[t]{0.495\linewidth}
        \centering
        \includegraphics[width=\linewidth]{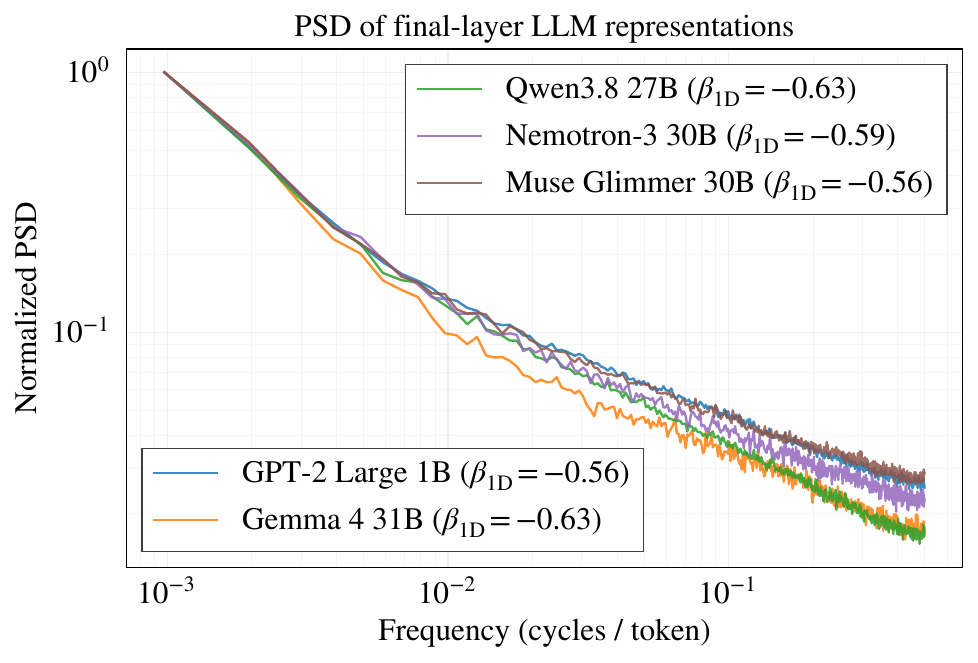}
        \caption{}
        \label{fig:spectrum_b}
    \end{subfigure}

    \caption{
    \textbf{Power spectra of image and text representation spaces.}
    (a) Radially averaged power spectral density  of RGB images and latent representations from image autoencoders.
    (b) Power spectral density of final-layer representations from different text models.
    \textcolor{black}{
    Both image and text spectra exhibit approximate power-law scaling, with \(\beta\) denoting the 2D PSD exponent in (a) and the 1D PSD exponent in (b). 
    Text representations show slower spectral decay even with the same 1D estimator  for both modalities (Fig.~\ref{fig:fig_1d_spectra}), indicating relatively higher energy at high frequencies.}
}
    \label{fig:analysis_rapsd_psd}
\end{figure*}

\textbf{Contributions.} In this paper, we analyze state-of-the-art latent DLMs through a Fourier lens. We first show that the representation spaces of widely used text models exhibit an approximate power-law spectral structure across sequence length, as shown in Figure~\ref{fig:analysis_rapsd_psd}. 
Importantly, this phenomenon appears to be general across model sizes, architectural families, and data domains.

We then characterize the information carried by different frequency components and identify a key distinction from images. In text, high-frequency components carry relatively more energy. They retain substantial information, allowing for better reconstruction of the original sequence, whereas in images they primarily capture fine-grained details and provide little information for reconstruction.

{Based on the spectral structure}, we design a diffusion formulation that assigns separate denoising trajectories to low- and high-frequency components, allowing their distinct roles to be modeled explicitly.
We show that it improves performance in most settings across different tasks and text representation spaces.
Interestingly, these gains may come from improved modeling of semantic relationships between words.
This demonstrates the practical value of the \textit{spectral perspective} for designing latent DLMs.

To our knowledge, our findings establish the first \textit{spectral perspective} on latent DLMs operating in text encoder representation spaces. We believe that it opens the door to a wide range of frequency-aware approaches to improve their design and training. 

\section{Spectral Analysis of LLM Representations}
\label{sec:analysis}

The latent DLMs considered in this work map sequences of discrete tokens into sequences of continuous vectors using a pretrained text model, which we refer to as a \textit{text encoder}.\footnote{We use the term \textit{text encoder} functionally rather than architecturally: it denotes any text model used to encode an input sequence into continuous representations for DLM training, including models originally described as decoder-only models or LLMs.} These DLMs typically apply diffusion to the final-layer hidden states produced by this model. Accordingly, throughout this work, the \textit{representation space} of a text encoder refers to the space of its final-layer hidden states, which serves as the diffusion space for training the DLM.

In this section, we first analyze the spectral properties of these representation spaces independently of the diffusion model. To examine whether these properties generalize across model families and scales, we consider smaller models ---T5-small~\citep{raffel2020t5}, GPT-2 Base and GPT-2 Large~\citep{radford2019language}, and Qwen3.5 0.8B~\citep{qwen35}---as well as substantially larger models---Qwen3.8 27B~\citep{qwen38},
Nemotron 3 Nano 30B-A3B~\citep{nemotron3nano},
Muse Glimmer 30B~\citep{museglimmer2026}, and
Gemma 4 31B~\citep{gemma4}.



\begin{figure*}[t!]
    \centering
    \begin{subfigure}[t!]{0.495\linewidth}
        \centering
        \includegraphics[width=\linewidth]{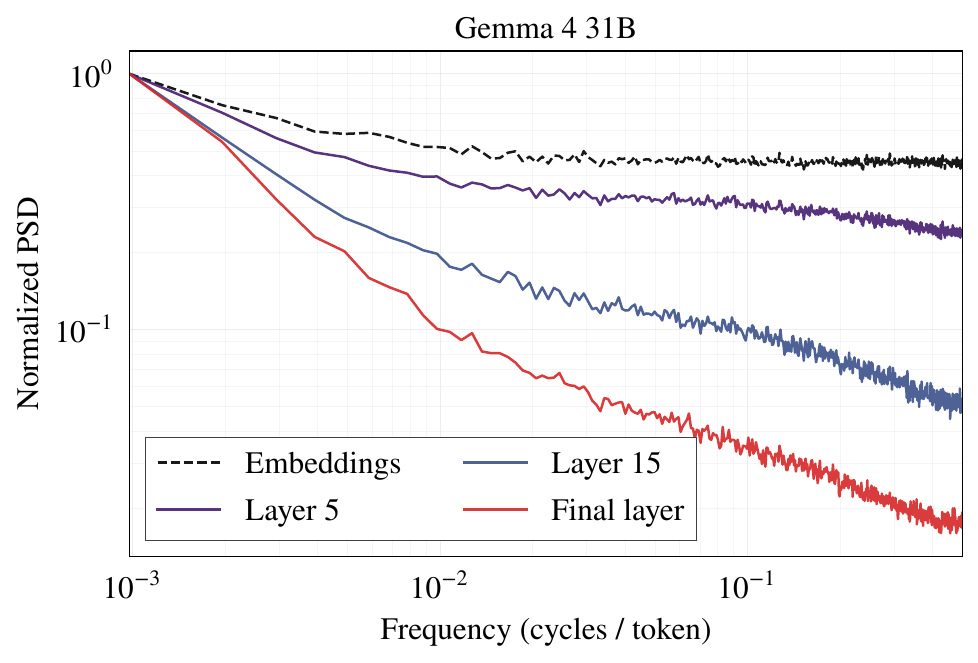}
        \caption{}
        \label{fig:spectrum_a}
    \end{subfigure}
    \hfill
    \begin{subfigure}[t!]{0.495\linewidth}
        \centering
        \includegraphics[width=\linewidth]{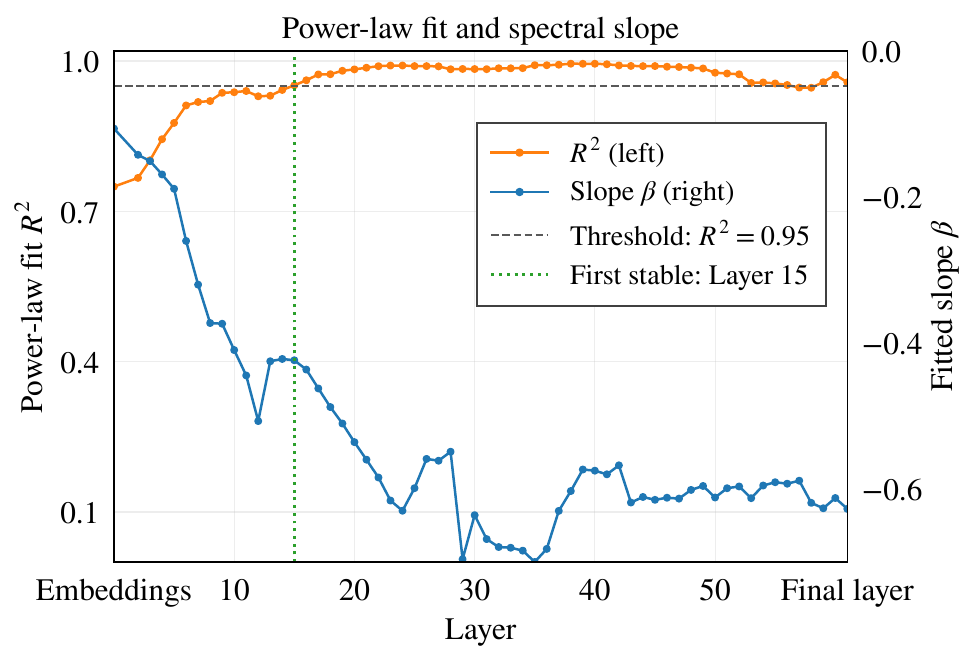}
        \caption{}
        \label{fig:spectrum_b}
    \end{subfigure}

    \caption{
\textbf{Power spectra, $R^2$, and $\beta$ across layers of Gemma 4 31B.}
(a) Power spectra of the embedding layer, intermediate layers, and final layer.
(b) Power-law fit quality ($R^2$) and spectral slope ($\beta$) across layers. The power-law structure emerges already in relatively early layers, with the spectral slope progressively steepening in deeper layers.
}
    \label{fig:analysis_psd_r2_beta}
\end{figure*}

\subsection{Text Encoder Representation Spaces Exhibit a Power Law}

We compute the power spectrum for different text encoders on the natural text dataset~\citep{penedo2024the} by applying a discrete Fourier transform along the sequence dimension independently to each hidden dimension and averaging the squared coefficient magnitudes across dimensions. More details are provided in App.~\ref{app:background}.

We present the results for the larger models in Figure~\ref{fig:analysis_rapsd_psd}. Interestingly, we find that the representation spaces of all considered text encoders exhibit a clear frequency hierarchy: low-frequency components contain more energy, while the energy gradually decreases toward higher frequencies. In other words, the spectra of text encoders approximately follow a power law.

Importantly, the power-law exponent $\beta$ is remarkably similar across different text encoders. Moreover, it remains systematically higher than that observed for images. This indicates that text representations preserve more relative energy at high frequencies compared to image representations.  In Figure~\ref{fig:fig_1d_spectra}, we use 1D spectra for images, as for text, and still observe slower spectral decay in text.


Interestingly, the power-law structure emerges already in relatively early layers and is then progressively refined. We illustrate this effect for Gemma 4 31B~\citep{gemma4} in Figure~\ref{fig:analysis_psd_r2_beta}, which shows the power spectra, power-law fit quality ($R^2$), and spectral slope ($\beta$) across layers. The initial vocabulary embeddings exhibit a nearly flat spectrum, while a clear power-law structure emerges around layer 15 ($R^2 > 0.95$) of 60. The spectral slope progressively steepens until the middle of the network and then remains nearly constant. We show this effect for other models in {Figure~\ref{fig:analysis_all_models_layers}}.

We provide more analyses in App.~\ref{app:additional_analysis}. 
Notably, we find that the power-law structure is preserved across models of different sizes and architectural families. Moreover, this phenomenon persists across different data domains, domain-specific training, and instruction tuning. Overall, these results suggest that the observed spectral structure is a robust property of text representation spaces rather than a specificity of a particular model, dataset, or training setup.

The observed power-law structure may help explain why DMs are effective in these representation spaces, as the noising process of DMs naturally induces a similar frequency hierarchy: high-frequency components are corrupted at low noise levels, while lower-frequency components are progressively destroyed as the noise level increases~\citep{dieleman2024spectral}.

\subsection{Information Encoded Across Frequency Bands}

\begin{figure*}[t!]
    \centering
    \includegraphics[width=1.0\linewidth]{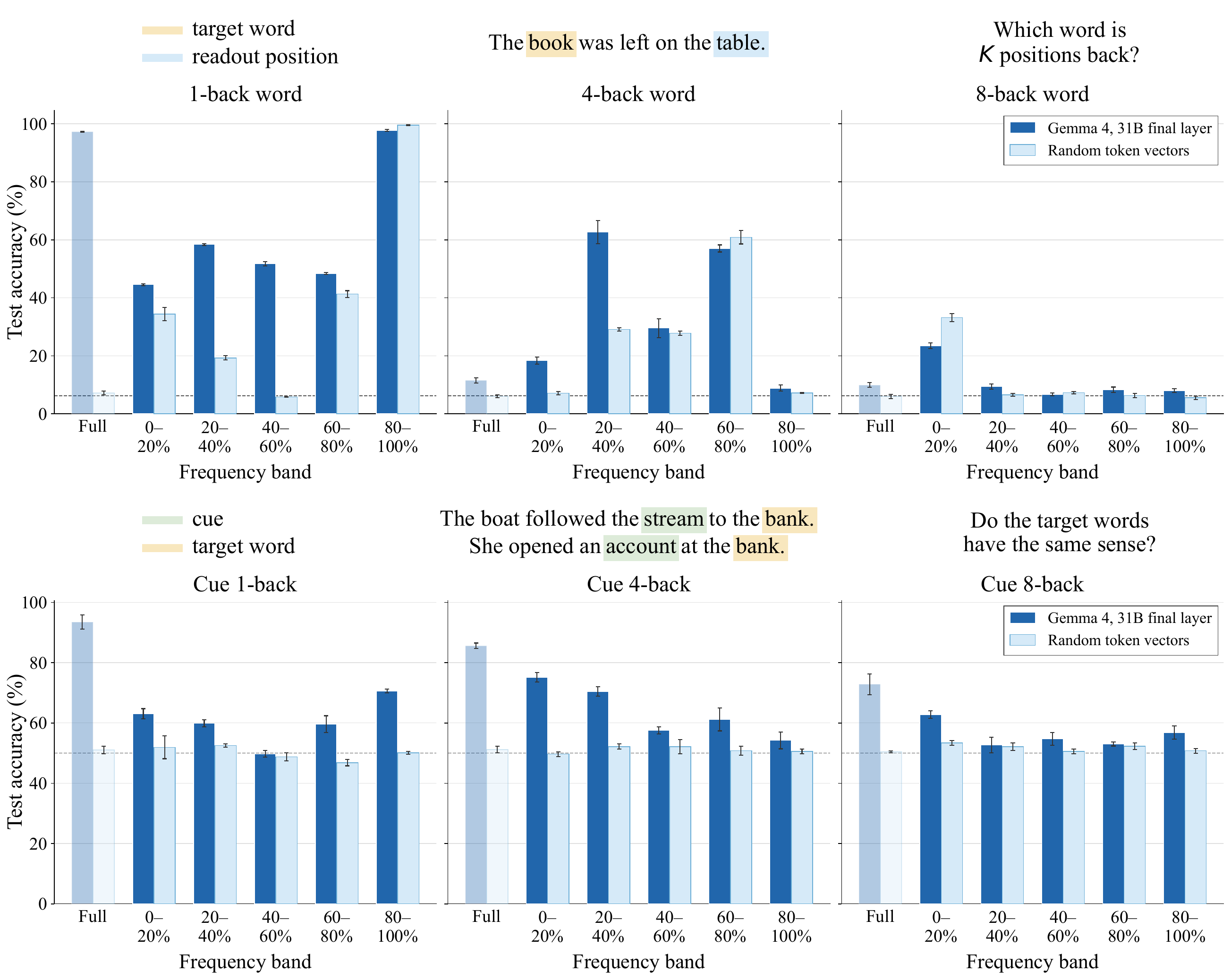}
\caption{
\textbf{Accuracy for relative word-position (top) and contextualization (bottom) tasks for Gemma 4 31B and random token vectors across five frequency bands.} (Top) Both representations show a similar pattern when predicting words $K$ positions earlier. (Bottom) When predicting word sense using a cue $K$ positions earlier, Gemma representations show a clear frequency-dependent pattern, while random vectors remain close to chance level.
}
    \label{fig:analysis_tasks_back_word}
\end{figure*}

A natural question is what different frequencies are actually responsible for. For images, this question is relatively well understood: low frequencies primarily capture global structure and coarse semantic content, while high frequencies encode finer details, local variations, and textures. We next investigate whether a similar separation of information emerges in the text representation space.



First, we aim to understand a basic property: \textcolor{black}{the scale} at which each frequency band operates. To this end, we consider a relative word-position task, where a linear classifier predicts the token $K$ positions earlier using the final-layer representation at the current position. Specifically, we extract final-layer representations across the sequence and apply the FFT along the token dimension. We divide the spectrum into five equal-width, non-overlapping bands. For each band, we apply a frequency mask and the inverse FFT to obtain band-specific representations in the token domain. We then train a separate linear classifier on each band representations to predict the corresponding $K$-back token. More details are in App.~\ref{app:freqs_tasks_1}.


\begin{figure*}[t!]
    \centering
    \includegraphics[width=1.0\linewidth]{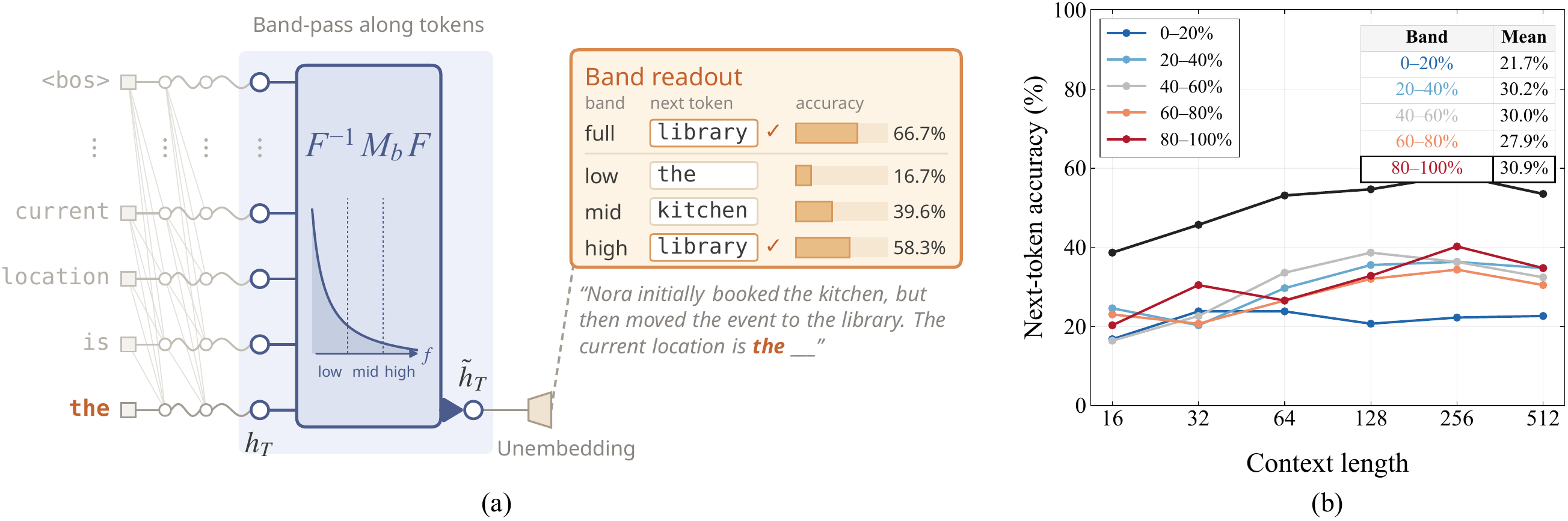}
    \caption{
\textbf{Next-token prediction accuracy for Gemma 4 31B.}
(a) We band-pass text-model representations using the Fourier transform along the token dimension and apply the model unembedding head to the masked representations.
(b) We divide the spectrum into five equal bands and compare their performance with the full spectrum across different context lengths. The table reports mean accuracy across context lengths. High-frequency components retain substantial information about the next token.
}
    \label{fig:analysis_next_token_accuracy_gemma}
\end{figure*}

We present results for Gemma 4 31B~\citep{gemma4} in Figure~\ref{fig:analysis_tasks_back_word} (top). We find that high frequencies ($80$–$100\%$) capture information about the closest neighboring words, performing best at predicting the word one position earlier. Mid frequencies ($20$–$80\%$) operate at an intermediate scale, performing best at predicting words four positions earlier. Finally, low frequencies ($0$–$20\%$) perform best on 8-back word prediction, reflecting longer-range dependencies.

In addition to Gemma representations, we evaluate the relative word-position task using random token vectors. Specifically, we assign each token a fixed, independently sampled vector with the same dimensionality as Gemma representations, then apply the same frequency filtering and linear-probe procedure. We find that the same band-wise pattern holds for random vectors (Figure~\ref{fig:analysis_tasks_back_word}, top). This implies that the scale at which each frequency band operates is determined by the mathematical properties of Fourier filtering, rather than the representations learned by the language model.

This raises the next question: what do the learned representations contribute to different frequency bands? To answer this, we construct a task that combines scale and semantics by adapting the contextualization task from~\cite{mozer2026recirculation}. We construct pairs of sentences containing the same ambiguous target word in different senses, indicated by a cue placed $K$ tokens earlier. For each frequency band, we train a classifier to predict the target word intended sense from its representation. Thus, successful sense prediction requires the target representation to encode the semantic relation between the cue and the ambiguous word. More details are in App~\ref{app:freqs_tasks_1}.

The results for Gemma and random representations are shown in Figure~\ref{fig:analysis_tasks_back_word} (bottom). Gemma representations show a clear pattern: high frequencies perform better when the cue is one word back, while low frequencies become more effective as the distance to the cue increases. While random representations show no pattern, with accuracy remaining close to $50\%$. Other models are in Table~\ref{tab:app_analysis_contextualization_all_models}.

Thus, an important conclusion of our analysis is that \textit{different frequency bands in text encode semantic relationships between words at different scales}.  Intuitively, Fourier bands alone answer the question \textit{Can I see the word $K$ positions earlier?}, while combining them with learned representations answers \textit{Can I understand the word $K$ positions earlier?}

For DLMs, our results can suggest that errors in certain frequency components may lead to less coherent predictions across tokens at the corresponding scale. For example, if predicting the current token requires information about the immediately preceding token, errors in high-frequency components may contribute to incorrect predictions.

In Figure~\ref{fig:app_analysis_gemma_other_tasks}, we also consider language tasks from~\cite{tamkin2020language}, such as part-of-speech prediction and topic classification. We find that high-frequency components perform better on part-of-speech prediction, suggesting that they capture local variations at the word level. In contrast, low frequencies perform better on topic classification, indicating that they capture global structure.

\begin{figure*}[t!]
    \centering
    \begin{subfigure}[t]{0.495\linewidth}
        \centering
        \includegraphics[width=\linewidth]{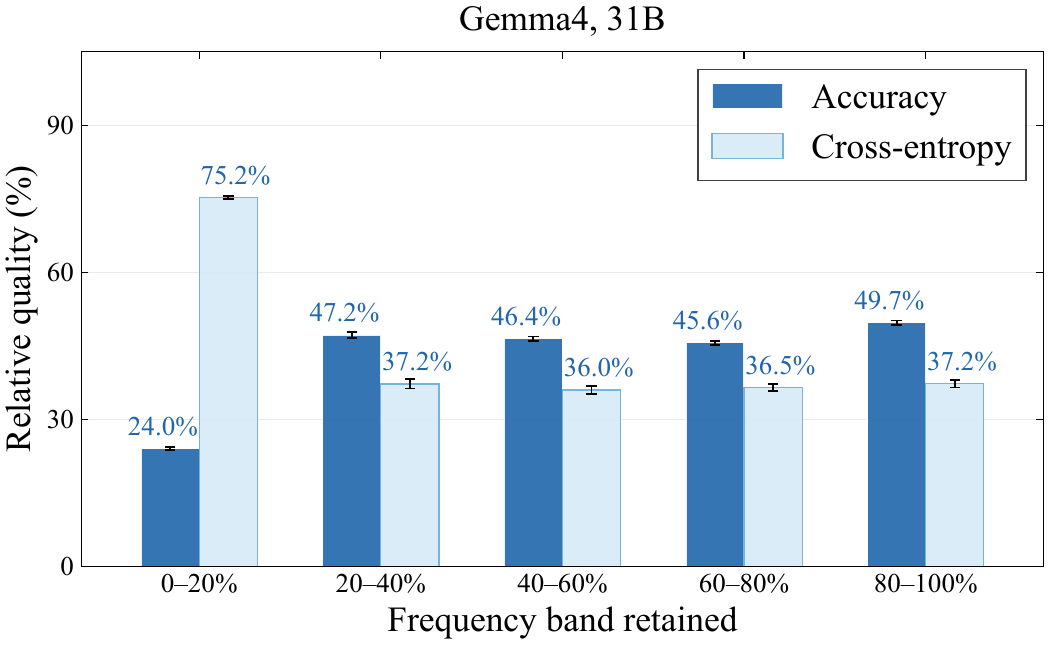}
        \caption{}
    \end{subfigure}
    \hfill
    \begin{subfigure}[t]{0.495\linewidth}
        \centering
        \includegraphics[width=\linewidth]{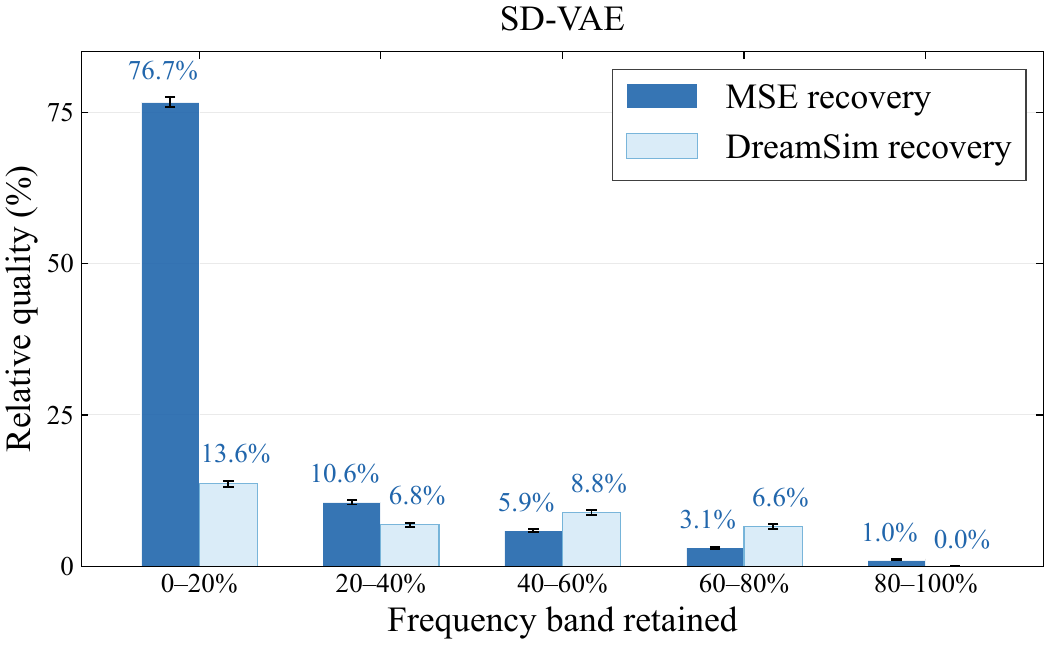}
        \caption{}
    \end{subfigure}
    \caption{
  \textbf{Relative reconstruction quality across frequency bands for text (left) and images (right).}
  We decode isolated frequency bands and compare the outputs with the original text or images. We measure relative token accuracy and cross-entropy for text, and relative MSE and DreamSim for images, with full-spectrum quality set to
  100\%. High-frequency bands retain substantial token accuracy in text, while image quality relies more on low frequencies.
  }
    \label{fig:analysis_recon_band}
\end{figure*}

\begin{figure*}[t!]
    \centering
    \begin{subfigure}[t]{0.495\linewidth}
        \centering
        \includegraphics[width=\linewidth]{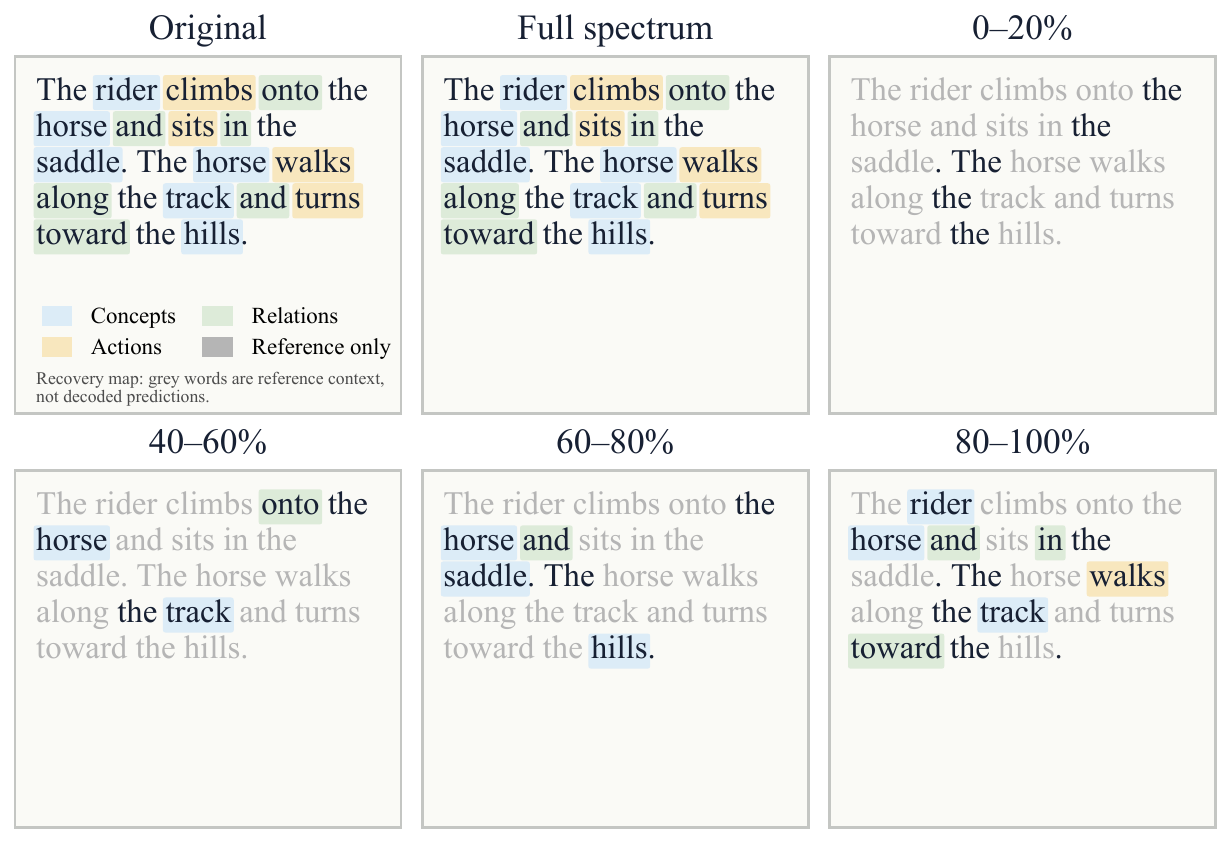}
        \caption{}
    \end{subfigure}
    \hfill
    \begin{subfigure}[t]{0.495\linewidth}
        \centering
        \includegraphics[width=\linewidth]{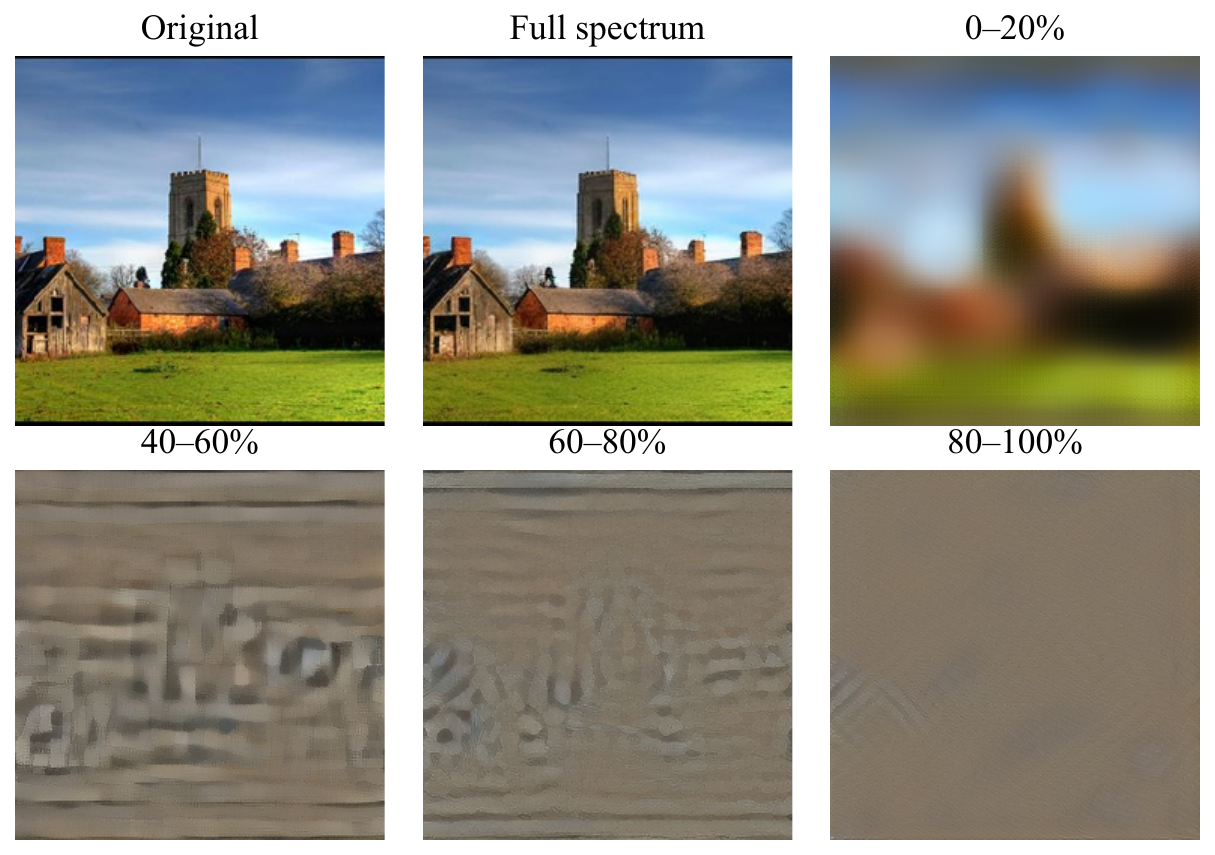}
        \caption{}
    \end{subfigure}
\caption{
\textbf{Reconstruction examples of text (left) and image (right) representations.}
We decode the original representations (full spectrum) and those with different frequency bands retained, using the LLM head for text and the SD-VAE decoder for images.
Unlike images, high-frequency text components preserve substantial decodable content, including concepts, actions, and relations.
}
    \label{fig:analysis_recon_band_examples}
\end{figure*}

\subsection{High Frequencies Are More Informative in Text Than in Images}

In the previous section, we show that information is separated across frequency bands in text similarly to images: high frequencies capture local correlations, while low frequencies encode long-range relationships. However, despite this similarity, there is an important difference: text representations exhibit a flatter power-law spectrum than images, meaning that high frequencies retain more energy. The implications of this difference remain unclear, motivating our next analysis.

\textbf{Next-token prediction.} We start with the basic LLM task of predicting next tokens given a context. Our goal is to understand which frequency bands contain the most information about the next token.

The configuration is shown in Figure~\ref{fig:analysis_next_token_accuracy_gemma}a. Specifically, we provide a natural-text context~\citep{penedo2024the} to the frozen LLM and extract its final-layer hidden states. Then, we apply the FFT along the sequence dimension and divide the resulting spectrum into five equal frequency bands. Each band is isolated by applying a mask and then transformed back into the token domain. And finally we apply the model head to the last reconstructed state and compare its prediction with the actual held-out next token.

The results for Gemma 4 31B across different context lengths are shown in Figure~\ref{fig:analysis_next_token_accuracy_gemma}b. Interestingly, we find that high frequencies retain substantial information about the next predicted token and generally outperform the low-frequency band. Other models are in Table~\ref{tab:app_next_token_five_bands_all_models}.

{We link this result to our relative word-position analysis (Figure~\ref{fig:analysis_tasks_back_word}), which shows that high frequencies capture information about the closest neighboring tokens. In next-token prediction, the information about the next token is contained in the last hidden state, making high frequencies particularly suitable for this task.}

\textbf{Reconstruction.} The previous analysis gives us a hint that high frequencies can be important in text. So, next we provide a direct comparison between the role of high frequences in text and images.

Specifically, we consider a reconstruction task to measure how much information each frequency band retains about the target output. For images, we use a latent autoencoder, SD-VAE~\citep{rombach2022high}, which encodes an input image into a continuous latent representation. We then isolate different frequency bands in this representation and decode them separately to evaluate reconstruction quality. Since high frequencies in images primarily capture fine-grained details, we expect them to contribute little to reconstruction, with most information preserved in low frequencies.

To construct a similar setup for text, we pass an input sequence through a frozen LLM and extract its final-layer hidden states. We apply the FFT along the sequence dimension and transform each frequency band back into the token domain. We then use the model head as a decoder, applying it at every position and comparing its predictions with the original text shifted by one token.

The results are in Figure~\ref{fig:analysis_recon_band}. For images, we measure MSE and DreamSim~\citep{fu2023dreamsim} between the decoded and original images. For text, we measure token accuracy and cross-entropy. All metrics are normalized so that zero-input decoding scores 0\% and full-spectrum decoding scores 100\%, enabling comparison of relative decoding quality across domains.

The results show a clear distinction between the two modalities. In images, high frequencies alone provide almost no reconstruction of the original image: the 80--100\% band retains only 1.0\% of MSE quality and 0.0\% of DreamSim quality. In text, the same band retains 49.7\% of the full-spectrum accuracy, the highest accuracy among all bands and well above the lowest band. Cross-entropy also indicates informative high frequencies in text. The lowest band scores higher on this metric since it mostly predicts frequent function words, keeping the loss moderate even when wrong.

To provide further intuition, Figure~\ref{fig:analysis_recon_band_examples} presents a qualitative decoding example. In text, the low-frequency band primarily recovers common function words, such as articles, while retaining little content-specific information. While the high-frequency band recovers more diverse information, including concepts, actions, and relations. In images, reconstruction is dominated by low frequencies.

For a closer comparison with image autoencoders, we also use ELF decoders trained to reconstruct tokens at their original positions (App.~\ref{app:freqs_tasks_3}).
We also consider other image autoencoders, such as RAE~\citep{zheng2026diffusion}, which uses a transformer architecture similar to text encoders.

\begin{tcolorbox}[
    width=\linewidth,
    colback=red!3!white,
    colframe=black!30,
    boxrule=0.4pt,
    arc=1mm,
    left=3pt,
    right=3pt,
    top=2pt,
    bottom=2pt,
    title=\textbf{Key findings},
    coltitle=black,
    colbacktitle=red!8!white,
    fonttitle=\bfseries,
]

\textbf{1. General spectral structure.}
Power-law spectral structure emerges as a general property of text representation spaces, persisting across model scales, architectural families, data domains, training specializations, and instruction tuning.

\vspace{2mm}

\textbf{2. Informative high frequencies.}
High-frequency components retain a larger fraction of information in text representations than in image representations.

\end{tcolorbox}

\section{Exploiting Spectral Structure in DLMs}
\begin{figure*}[t!]
    \centering
        \centering
        \includegraphics[width=\linewidth]{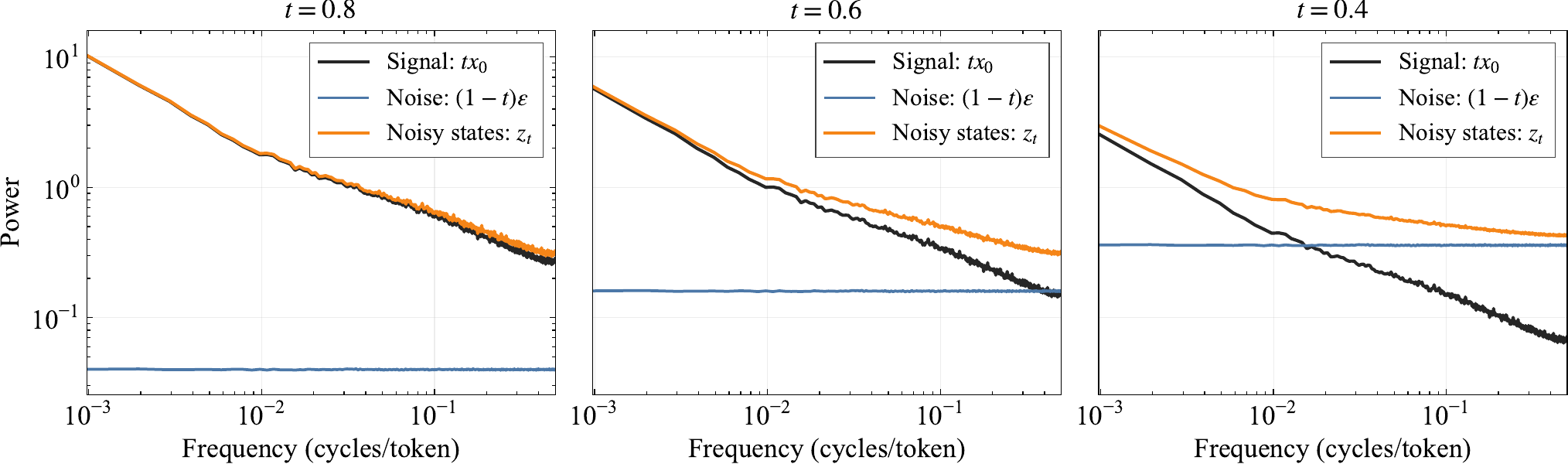}
        \caption{
  \textbf{Power spectra of noisy Qwen3.5 0.8B representations.}
  We show the power spectra of the signal, noise, and their mixture at different flow-matching timesteps, where $t=1$ corresponds to clean data and $t=0$ to
  noise. At noisier timesteps, only low-frequency components remain distinguishable from noise, while higher frequencies emerge progressively during denoising.
  }

        \label{fig:analysis_qwen_noisy_hidden_psd}
\end{figure*}

\begin{table}[t!]
  \centering

  \lstset{
    language=trainalgo,
    basicstyle=\fontfamily{cmtt}\fontsize{7.5}{8.5}\selectfont,
    showstringspaces=false,
    frame=none,
    xleftmargin=0pt,
    xrightmargin=0pt,
    aboveskip=0pt,
    belowskip=0pt,
    keepspaces=true,
    columns=fullflexible,
    breaklines=true,
    gobble=2
  }

  \begin{minipage}[t]{0.485\linewidth}
  \hrule height 0.8pt
  \vspace{0.25em}

  {\snippettitle{snip:haar_train}{FFT Delay, Training}}

  \vspace{0.25em}
  \hrule height 0.5pt
  \vspace{0.35em}

  \begin{lstlisting}
  # Split data and noise into FFT projections
  x_lf, x_hf = fft(x)
  e_lf, e_hf = fft(randn_like(x))

  # Sample one timestep per example
  t = sample_t()
  u = htime(t, t*)

  # HF stays pure noise until t*
  z_lf = t * x_lf + (1 - t) * e_lf
  z_hf = u * x_hf + (1 - u) * e_hf

  # Predict clean representations
  x_hat = net(z_lf + z_hf, t)
  err_lf, err_hf = fft(x_hat - x)

  # Flow matching loss
  dv_lf = err_lf / (1 - t)
  dv_hf = err_hf / (1 - u)
  loss = l2_loss(dv_lf + (t > t*) * dv_hf)
  \end{lstlisting}




  \hrule height 0.5pt
  \end{minipage}
  \hfill
  \begin{minipage}[t]{0.485\linewidth}
  \hrule height 0.8pt
  \vspace{0.25em}

  {\snippettitle{snip:haar_inference}{FFT Delay, Inference}}

  \vspace{0.25em}
  \hrule height 0.5pt
  \vspace{0.35em}

  \begin{lstlisting}
  # Align the grid and initialize both bands
  grid = move_nearest_interior(grid, t*)
  z_lf, z_hf = fft(randn())
    
  for t, t_next in pairwise(grid):
    # Predict both bands together
    x_hat = net(z_lf + z_hf, t)
    xhat_lf, xhat_hf = fft(x_hat)
    
    # HF time stays at zero until t*
    u = htime(t, t*)
    u_next = htime(t_next, t*)
    
    # Euler updates in each band's local time
    v_lf = (xhat_lf - z_lf) / (1 - t)
    v_hf = (xhat_hf - z_hf) / (1 - u)
    z_lf += (t_next - t) * v_lf
    z_hf += (u_next - u) * v_hf
  
  return z_lf + z_hf
  \end{lstlisting}
  



  \hrule height 0.5pt
  \end{minipage}

\end{table}

\textbf{Motivation.} Our analysis demonstrates that the representation spaces used to train continuous DLMs exhibit a spectral structure. This motivates the next question: how can these properties be explicitly exploited to improve the performance of latent text DMs? For ELF~\citep{hu2026elf} training, we use the final hidden states of GPT-2 Base, T5-small, and Qwen3.5-0.8B-Base.

We apply the FFT to noisy versions of the {Qwen3.5 0.8B} representation states. We then analyze how the spectral energy of different frequency components evolves across diffusion timesteps. The results in Figure~\ref{fig:analysis_qwen_noisy_hidden_psd} reveal behavior similar to that observed in images. At noisy timesteps ($t=0.4$), only the lowest-frequency components remain distinguishable from noise, while higher frequencies are largely suppressed. As denoising progresses, increasingly higher frequencies emerge above the noise level, with high-frequency information becoming distinguishable only during the later stages of generation. This suggests that modeling all frequencies uniformly across timesteps may be suboptimal and motivates emphasizing high-frequency components at later diffusion steps.

\textbf{FFT Delay.} We introduce \textit{FFT Delay}, a simple frequency-aware training and sampling strategy inspired by WaiT~\citep{pavasovic2026wait}. FFT Delay applies the Fourier transform along the sequence dimension, splitting text representations into two equal-width low- and high-frequency bands. We use this decomposition to assign separate diffusion schedules to LF and HF information, delaying the denoising of high-frequency components. The complete training and inference procedures are shown in Snippets~\ref{snip:haar_train}
  and~\ref{snip:haar_inference}. In both snippets, \texttt{fft} returns the orthogonal LF and HF projections in token space, whose sum reconstructs the original input.

We introduce a hyperparameter {\texttt{\textcolor{algogreen}{{t*}}}} that separates the diffusion trajectory into coarse and fine stages. Before {\texttt{\textcolor{algogreen}{{t*}}}}, only LF components are denoised, while HF components remain pure noise. Starting at {\texttt{\textcolor{algogreen}{{t*}}}}, both frequency bands are refined jointly. We define the local HF time as
  \[
  u(t)=\texttt{\textcolor{algogreen}{{htime}}(t, \texttt{\textcolor{algogreen}{{t*}}})}=\max\left(0,\frac{t-{\texttt{\textcolor{algogreen}{{t*}}}}}{1-{\texttt{\textcolor{algogreen}{{t*}}}}}\right).
  \]
The local HF time remains zero until {\texttt{\textcolor{algogreen}{{t*}}}}, keeping HF components at the initial noise level while LF components are denoised. Over the remaining interval $[{\texttt{\textcolor{algogreen}{{t*}}}},1]$, $u(t)$ increases linearly from zero to one, allowing both frequency bands to reach the clean state simultaneously at $t=1$.


\textit{Training.} As shown in Snippet~\ref{snip:haar_train}, we sample a single diffusion timestep $t$ per training example and apply the standard flow matching objective independently to each frequency band using its respective local time. The LF objective is active throughout the diffusion trajectory, while the HF objective is activated only for $t>{\texttt{\textcolor{algogreen}{{t*}}}}$. Both objectives are optimized jointly without additional frequency-specific loss weights.

\begin{figure*}[t!]
    \centering
        \centering
        \includegraphics[width=\linewidth]{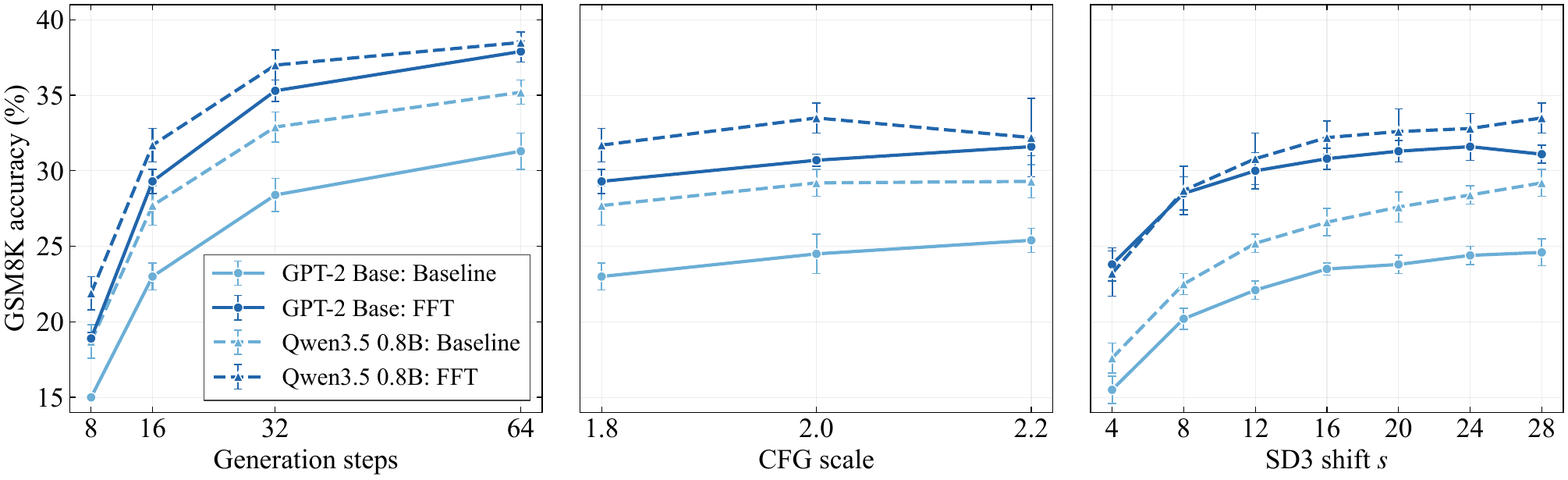}
        \caption{
\textbf{GSM8K accuracy of ELF-B across sampling configurations.}
We compare the baseline and FFT Delay while varying the number of generation steps, CFG scale, and SD3 sampling shift.
}
        \label{fig:exps_gsm_accuracy_sweeps}
\end{figure*}

\begin{figure*}[t!]
    \centering
    \begin{subfigure}[t]{0.52\linewidth}
        \centering
        \includegraphics[width=\linewidth]{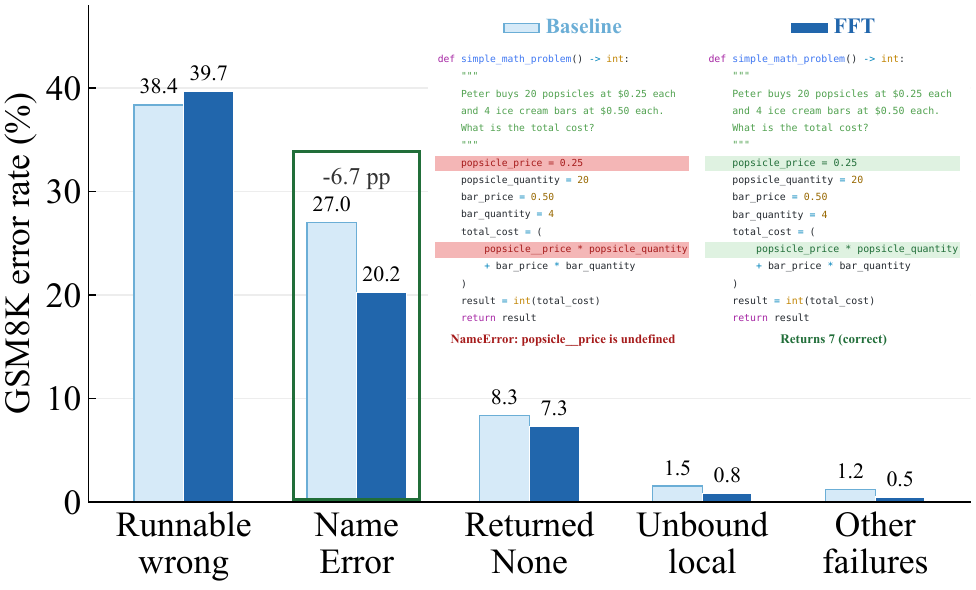}
        \caption{}
    \end{subfigure}
    \hfill
    \begin{subfigure}[t]{0.47\linewidth}
        \centering
        \includegraphics[width=\linewidth]{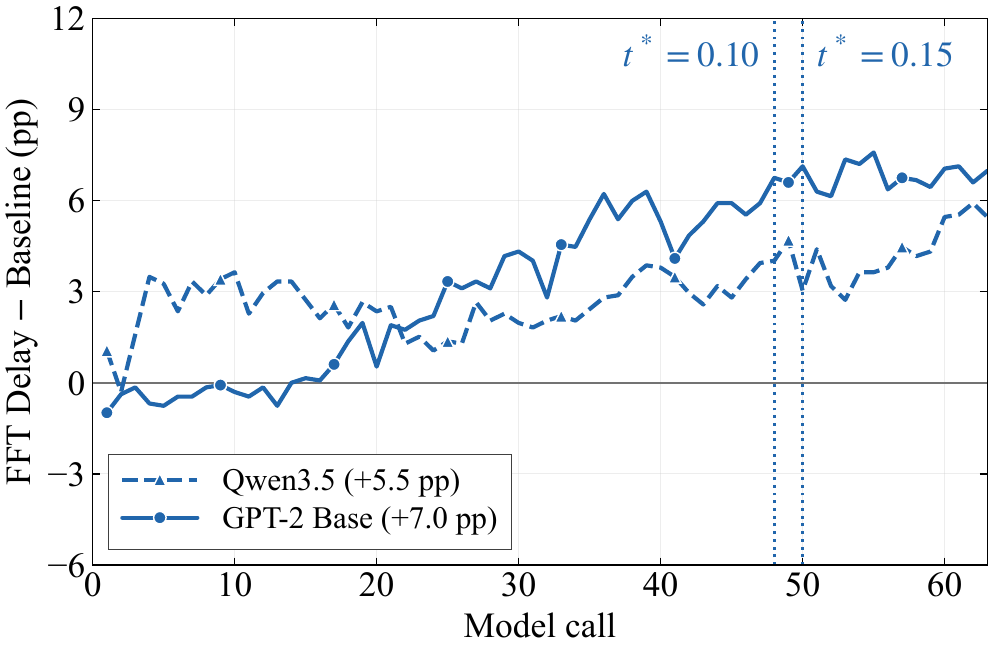}
        \caption{}
    \end{subfigure}

    \caption{
\textbf{Error analysis and quality gap dynamics on GSM8K for ELF-B.}
(a) Error types for the baseline and FFT Delay. The main gain comes from reducing NameError cases, where the baseline more often loses track of previously introduced variables.
(b) FFT Delay improvement over the baseline across denoising calls. The gap emerges before HF introduction and then slightly widens.
}
    \label{fig:exps_gsm_type_eror_example}
\end{figure*}

\textit{Inference.} Sampling follows the same coarse-to-fine process, as shown in Snippet~\ref{snip:haar_inference}. We move the nearest interior grid point to ${\texttt{\textcolor{algogreen}{{t*}}}}$, keeping the step count fixed. At each step, we split the model prediction into LF and HF components and apply Euler updates with step sizes $t_{\mathrm{next}}-t$ and $u(t_{\mathrm{next}})-u(t)$, respectively. The HF step size is zero whenever $t_{\mathrm{next}}\leq {\texttt{\textcolor{algogreen}{{t*}}}}$, so the first joint update starts at $t={\texttt{\textcolor{algogreen}{{t*}}}}$. Both bands share the same prediction, so FFT Delay adds no model evaluations or parameters.


\section{Experiments}

\begin{table*}[t!]
  \centering
  \footnotesize
  \setlength{\tabcolsep}{1.1pt}
  \renewcommand{\arraystretch}{1.18}
  \begin{tabular*}{\linewidth}{@{\extracolsep{\fill}}lcccc@{\hspace{0.8em}}cccc@{}}
  \toprule
  & \multicolumn{4}{c}{4 generation steps} & \multicolumn{4}{c}{32 generation steps} \\
  \cmidrule(lr){2-5}\cmidrule(lr){6-9}
  Method & \shortstack{L0-Trace\\EM} & \shortstack{xLAM\\EM} & \shortstack{Sudoku\\Solved} & \shortstack{WikiSQL\\EM}
         & \shortstack{L0-Trace\\EM} & \shortstack{xLAM\\EM} & \shortstack{Sudoku\\Solved} & \shortstack{WikiSQL\\EM} \\
  \midrule
  \rowcolor{tabsection}\multicolumn{9}{@{}l}{\textbf{GPT-2}} \\
  Baseline
  & \(97.0\,{\scriptscriptstyle\pm}\,0.1\)
  & \(61.8\,{\scriptscriptstyle\pm}\,1.2\)
  & \(98.7\,{\scriptscriptstyle\pm}\,0.0\)
  & \(54.9\,{\scriptscriptstyle\pm}\,0.6\)
  & \(97.0\,{\scriptscriptstyle\pm}\,0.1\)
  & \(64.9\,{\scriptscriptstyle\pm}\,0.9\)
  & \(99.5\,{\scriptscriptstyle\pm}\,0.1\)
  & \(55.8\,{\scriptscriptstyle\pm}\,0.3\) \\
  FFT Delay
  & \cellcolor{green!20}\(97.5\,{\scriptscriptstyle\pm}\,0.3\)
  & \cellcolor{green!20}\(62.8\,{\scriptscriptstyle\pm}\,1.0\)
  & \cellcolor{green!20}\(99.5\,{\scriptscriptstyle\pm}\,0.1\)
  & \cellcolor{green!20}\(55.5\,{\scriptscriptstyle\pm}\,0.4\)
  & \cellcolor{green!20}\(97.3\,{\scriptscriptstyle\pm}\,0.4\)
  & \cellcolor{green!20}\(65.4\,{\scriptscriptstyle\pm}\,0.9\)
  & \cellcolor{green!20}\(99.7\,{\scriptscriptstyle\pm}\,0.1\)
  & \cellcolor{green!20}\(56.3\,{\scriptscriptstyle\pm}\,0.4\) \\
  \addlinespace[2pt]
  \rowcolor{tabsection}\multicolumn{9}{@{}l}{\textbf{T5}} \\
  Baseline
  & -- & --
  & \(95.1\,{\scriptscriptstyle\pm}\,0.6\)
  & \(51.3\,{\scriptscriptstyle\pm}\,0.2\)
  & -- & --
  & \(97.6\,{\scriptscriptstyle\pm}\,0.7\)
  & \cellcolor{green!20}\(52.2\,{\scriptscriptstyle\pm}\,0.3\) \\
  FFT Delay
  & -- & --
  & \cellcolor{green!20}\(98.7\,{\scriptscriptstyle\pm}\,0.2\)
  & \(51.3\,{\scriptscriptstyle\pm}\,0.4\)
  & -- & --
  & \cellcolor{green!20}\(99.2\,{\scriptscriptstyle\pm}\,0.1\)
  & \(52.1\,{\scriptscriptstyle\pm}\,0.5\) \\
  \addlinespace[2pt]
  \rowcolor{tabsection}\multicolumn{9}{@{}l}{\textbf{Qwen3.5}} \\
  Baseline
  & \(93.5\,{\scriptscriptstyle\pm}\,3.6\)
  & \cellcolor{green!20}\(27.2\,{\scriptscriptstyle\pm}\,1.0\)
  & \(99.2\,{\scriptscriptstyle\pm}\,0.1\)
  & \cellcolor{green!20}\(47.2\,{\scriptscriptstyle\pm}\,0.9\)
  & \(95.4\,{\scriptscriptstyle\pm}\,0.6\)
  & \(32.7\,{\scriptscriptstyle\pm}\,1.4\)
  & \(99.4\,{\scriptscriptstyle\pm}\,0.1\)
  & \cellcolor{green!20}\(48.3\,{\scriptscriptstyle\pm}\,0.6\) \\
  FFT Delay
  & \cellcolor{green!20}\(96.9\,{\scriptscriptstyle\pm}\,0.7\)
  & \(27.0\,{\scriptscriptstyle\pm}\,1.1\)
  & \cellcolor{green!20}\(99.4\,{\scriptscriptstyle\pm}\,0.1\)
  & \(46.9\,{\scriptscriptstyle\pm}\,1.0\)
  & \cellcolor{green!20}\(96.9\,{\scriptscriptstyle\pm}\,0.8\)
  & \cellcolor{green!20}\(35.1\,{\scriptscriptstyle\pm}\,1.1\)
  & \cellcolor{green!20}\(99.5\,{\scriptscriptstyle\pm}\,0.1\)
  & \(48.1\,{\scriptscriptstyle\pm}\,0.4\) \\
  \bottomrule
  \end{tabular*}

  \caption{
  \textbf{Results across benchmarks at 4 and 32 generation steps for ELF-B.}
  Values are percentages, reported as mean $\pm$ std over 3 training runs with 3 sampling seeds each.
  FFT Delay achieves higher mean performance in 7 of 10 comparisons
  at 4 steps and 8 of 10 comparisons at 32 steps.
  Green highlights the higher reported mean in each comparison.
  }
  \label{tab:best_fft_4_32_steps}
  \end{table*}

We train ELF-B~\citep{hu2026elf} with all three encoders. On GSM8K, we also train ELF-M with GPT-2 Base and Qwen3.5-0.8B-Base. For GPT-2 and Qwen3.5, we independently identify the best-performing configurations for the baseline and FFT Delay. During training, we tune the mean of the logit-normal distribution of timesteps and, for our method, the delay threshold. At inference, we evaluate different numbers of generation steps, CFG
  scales, and timestep schedule shifts.

\textbf{GSM8K.} First, we consider conditional generation on GSM8K~\citep{cobbe2021training}. Given a natural-language arithmetic word problem as context, the model generates an executable Python function that solves the problem. We measure accuracy by executing the generated code and comparing its output with the ground-truth answer. 
Training details are provided in App.~\ref{app:exps}, with the training recipe and selected hyperparameters summarized in Table~\ref{tab:app_hyperparameters}.

In the GSM8K sweep (Figure~\ref{fig:exps_gsm_accuracy_sweeps}), FFT Delay achieves higher mean accuracy than the baseline at the same bottleneck width for all 48 combinations of step budget, CFG scale, and SD3 shift per encoder. For ELF-M, gains are substantial across all settings (Table~\ref{tab:app_fft_elf_gsm}). In a separate experiment with Haar Delay (Figure~\ref{fig:exps_ablation_t_star}), $t^*=0.10$ achieves or ties for the highest accuracy at each budget.

An important question is what drives these improvements. In Figure~\ref{fig:exps_gsm_type_eror_example}(a), we analyze different types of errors and find that the boost mainly comes from reducing \texttt{NameError} cases. This type of error occurs when the model loses track of previously initialized variables, referring to them using incorrect names. FFT Delay reduces these errors, improving variable-name consistency. 

Interestingly, Figure~\ref{fig:exps_gsm_type_eror_example} shows that a substantial accuracy gap emerges before high-frequency updates begin and widens slightly thereafter. This suggests that FFT Delay benefits generation already during the highly noisy stages of sampling.

Our analysis in Figure~\ref{fig:analysis_tasks_back_word} links different frequency bands to semantic relationships between words at different scales.
We hypothesize that delaying high-frequency prediction allows the model better establish longer-range dependencies before refining local interactions. The reduction in \texttt{NameError} failures is consistent with this hypothesis, as generating valid programs requires maintaining consistent variable definitions and references across token positions.


\textbf{Other benchmarks.} Next, we evaluate FFT Delay on a broader set of conditional-generation tasks: L0-Trace~\citep{sun2025l0}, xLAM~\citep{liu2024apigen}, Sudoku~\citep{rao2019sudoku}, and WikiSQL~\citep{zhong2017seq2sql}. 
We compare the baseline and our approach using their best hyperparameters (Table~\ref{tab:app_hyperparameters}). Table~\ref{tab:best_fft_4_32_steps} reports ELF-B results at 4 and 32 generation steps. FFT Delay achieves higher mean performance than the tuned baseline in 7 of 10 settings at 4 steps and 8 of 10 settings at
  32 steps.

\textbf{Ablations.} In App.~\ref{app:exps}, we verify that the gains of FFT Delay do not come from simpler modifications to training or sampling. A frequency-weighted loss brings only marginal improvements at few generation steps. On GSM8K, two-level FFT Delay has higher mean accuracy than one-level FFT Delay with GPT-2 at 16, 32, and 64 steps but lower accuracy with Qwen3.5 at all five budgets (Table~\ref{tab:app_fft_elf_gsm}). We further ablate an alternative frequency decomposition based on the Haar transform~\citep{pavasovic2026wait}. Finally, we apply our approach to another latent-based DLM, TEncDM~\citep{shabalin2025tencdm}, and also observe improvements.


\clearpage
\section*{AI use statement}
Generative AI assistants were used to support literature search, conducting the evaluation, result collection, language editing and formatting, and figure preparation. 
The authors take responsibility for the final content of the paper.

\bibliography{iclr2027_conference}

@inproceedings{nie2025large,
  title = {{Large Language Diffusion Models}},
  author = {Shen Nie and Fengqi Zhu and Zebin You and Xiaolu Zhang and Jingyang Ou and Jun Hu and Jun Zhou and Yankai Lin and Ji-Rong Wen and Chongxuan Li},
  year = {2025},
  booktitle = {Advances in Neural Information Processing Systems},
  url = {https://arxiv.org/abs/2502.09992},
}

@article{ye2025dream,
  title = {{Dream 7B: Diffusion Large Language Models}},
  author = {Jiacheng Ye and Zhihui Xie and Lin Zheng and Jiahui Gao and Zirui Wu and Xin Jiang and Zhenguo Li and Lingpeng Kong},
  year = {2025},
  journal = {arXiv preprint arXiv:2508.15487},
  url = {https://arxiv.org/abs/2508.15487},
}

@inproceedings{li2022diffusionlm,
  title = {{Diffusion-LM Improves Controllable Text Generation}},
  author = {Xiang Lisa Li and John Thickstun and Ishaan Gulrajani and Percy Liang and Tatsunori B. Hashimoto},
  year = {2022},
  booktitle = {Advances in Neural Information Processing Systems},
  url = {https://arxiv.org/abs/2205.14217},
}

@inproceedings{lovelace2023latent,
  title = {{Latent Diffusion for Language Generation}},
  author = {Justin Lovelace and Varsha Kishore and Chao Wan and Eliot Shekhtman and Kilian Q. Weinberger},
  year = {2023},
  booktitle = {Advances in Neural Information Processing Systems},
  url = {https://arxiv.org/abs/2212.09462},
}

@inproceedings{shabalin2025tencdm,
  title = {{TEncDM: Understanding the Properties of the Diffusion Model in the Space of Language Model Encodings}},
  author = {Alexander Shabalin and Viacheslav Meshchaninov and Egor Chimbulatov and Vladislav Lapikov and Roman Kim and Grigory Bartosh and Dmitry Molchanov and Sergey Markov and Dmitry Vetrov},
  year = {2025},
  booktitle = {Proceedings of the AAAI Conference on Artificial Intelligence},
  url = {https://ojs.aaai.org/index.php/AAAI/article/view/34696},
  doi = {10.1609/aaai.v39i23.34696},
  pages = {25110--25118},
  volume = {39},
}

@inproceedings{lipman2023flow,
  title = {{Flow Matching for Generative Modeling}},
  author = {Yaron Lipman and Ricky T. Q. Chen and Heli Ben-Hamu and Maximilian Nickel and Matt Le},
  year = {2023},
  booktitle = {International Conference on Learning Representations},
  url = {https://arxiv.org/abs/2210.02747},
}

@inproceedings{starodubcev2026scalewise,
  title = {{Scale-wise Distillation of Diffusion Models}},
  author = {Nikita Starodubcev and Ilya Drobyshevskiy and Denis Kuznedelev and Artem Babenko and Dmitry Baranchuk},
  year = {2026},
  booktitle = {International Conference on Learning Representations},
  url = {https://openreview.net/forum?id=Z06LNjqU1g},
}

@article{pavasovic2026wait,
  title = {{WaiT for the Signal: Simple Frequency-Aware Flow-Matching}},
  author = {Krunoslav Lehman Pavasovic and Th{\'e}ophane Vallaeys and St{\'e}phane Mallat and Giulio Biroli and Luke Zettlemoyer and Brian Karrer and Jakob Verbeek},
  year = {2026},
  journal = {arXiv preprint arXiv:2607.28760},
  url = {https://arxiv.org/abs/2607.28760},
}

@article{he2026fouriersampler,
  title = {{FourierSampler: Unlocking Non-Autoregressive Potential in Diffusion Language Models via Frequency-Guided Generation}},
  author = {Siyang He and Qiqi Wang and Xiaoran Liu and Hongnan Ma and Yiwei Shi and Yuerong Song and Ying Zhu and Tianyi Liang and Zengfeng Huang and Ziwei He and Xipeng Qiu},
  year = {2026},
  journal = {arXiv preprint arXiv:2601.23182},
  url = {https://arxiv.org/abs/2601.23182},
}

@misc{dieleman2024spectral,
  author = {Sander Dieleman},
  title = {Diffusion is spectral autoregression},
  year = {2024},
  url = {https://sander.ai/2024/09/02/spectral-autoregression.html},
  note = {Blog post},
}

@inproceedings{ho2020denoising,
  title={Denoising diffusion probabilistic models},
  author={Ho, Jonathan and Jain, Ajay N. and Abbeel, Pieter},
  booktitle={Advances in Neural Information Processing Systems},
  volume={33},
  pages={6840--6851},
  year={2020}
}

@inproceedings{song2019generative,
  title={Generative modeling by estimating gradients of the data distribution},
  author={Song, Yang and Ermon, Stefano},
  booktitle={Advances in Neural Information Processing Systems},
  volume={32},
  year={2019}
}

@inproceedings{rombach2022high,
  title={High-resolution image synthesis with latent diffusion models},
  author={Rombach, Robin and Blattmann, Andreas and Lorenz, Dominik and Esser, Patrick and Ommer, Bj{\"o}rn},
  booktitle={Proceedings of the IEEE/CVF conference on computer vision and pattern recognition},
  pages={10684--10695},
  year={2022}
}

@inproceedings{esser2024scaling,
  title={Scaling rectified flow transformers for high-resolution image synthesis},
  author={Esser, Patrick and Kulal, Sumith and Blattmann, Andreas and Entezari, Rahim and M{\"u}ller, Jonas and Saini, Harry and Levi, Yam and Lorenz, Dominik and Sauer, Axel and Boesel, Frederic and others},
  booktitle={Forty-first international conference on machine learning},
  year={2024}
}

@article{kingma2013auto,
  title={Auto-encoding variational bayes},
  author={Kingma, Diederik P and Welling, Max},
  journal={arXiv preprint arXiv:1312.6114},
  year={2013}
}

@misc{flux2024,
    author={{Black Forest Labs}},
    title={FLUX},
    year={2024},
    howpublished={\url{https://github.com/black-forest-labs/flux}},
}

@inproceedings{
    zheng2026diffusion,
    title={Diffusion Transformers with Representation Autoencoders},
    author={Boyang Zheng and Nanye Ma and Shengbang Tong and Saining Xie},
    booktitle={The Fourteenth International Conference on Learning Representations},
    year={2026},
    url={https://openreview.net/forum?id=0u1LigJaab}
}

@article{oquab2023dinov2,
  title={Dinov2: Learning robust visual features without supervision},
  author={Oquab, Maxime and Darcet, Timoth{\'e}e and Moutakanni, Th{\'e}o and Vo, Huy and Szafraniec, Marc and Khalidov, Vasil and Fernandez, Pierre and Haziza, Daniel and Massa, Francisco and El-Nouby, Alaaeldin and others},
  journal={arXiv preprint arXiv:2304.07193},
  year={2023}
}

@article{van1996modelling,
  title={Modelling the power spectra of natural images: statistics and information},
  author={van der Schaaf, A. and van Hateren, J. H.},
  journal={Vision research},
  volume={36},
  number={17},
  pages={2759--2770},
  year={1996},
  publisher={Elsevier}
}

@article{torralba2003statistics,
  title={Statistics of natural image categories},
  author={Torralba, Antonio and Oliva, Aude},
  journal={Network: computation in neural systems},
  volume={14},
  number={3},
  pages={391--412},
  year={2003},
  publisher={IOP Publishing}
}

@article{simoncelli2001natural,
  title={Natural image statistics and neural representation},
  author={Simoncelli, Eero P and Olshausen, Bruno A},
  journal={Annual review of neuroscience},
  volume={24},
  number={1},
  pages={1193--1216},
  year={2001},
  publisher={Annual Reviews 4139 El Camino Way, PO Box 10139, Palo Alto, CA 94303-0139, USA}
}

@misc{falck2025fourier,
    author        = {Falck, Fabian and Pandeva, Teodora and Zahirnia, Kiarash
                     and Lawrence, Rachel and Turner, Richard E. and
                     Meeds, Edward and Zazo, Javier and Karmalkar, Sushrut},
    title         = {A Fourier Space Perspective on Diffusion Models},
    year          = {2025},
    eprint        = {2505.11278},
    archivePrefix = {arXiv},
    primaryClass  = {stat.ML},
    url           = {https://arxiv.org/abs/2505.11278},
  }

@inproceedings{rissanen2023generative,
    author    = {Rissanen, Severi and Heinonen, Markus and Solin, Arno},
    title     = {Generative Modelling With Inverse Heat Dissipation},
    booktitle = {International Conference on Learning Representations},
    year      = {2023},
    url       = {https://openreview.net/forum?id=4PJUBT9f2Ol},
  }

@inproceedings{hoogeboom2023blurring,
    author    = {Hoogeboom, Emiel and Salimans, Tim},
    title     = {Blurring Diffusion Models},
    booktitle = {International Conference on Learning Representations},
    year      = {2023},
    url       = {https://openreview.net/forum?id=OjDkC57x5sz},
  }

@inproceedings{yang2023diffusion,
    author    = {Yang, Xingyi and Zhou, Daquan and Feng, Jiashi and
                 Wang, Xinchao},
    title     = {Diffusion Probabilistic Model Made Slim},
    booktitle = {Proceedings of the IEEE/CVF Conference on Computer Vision
                 and Pattern Recognition},
    pages     = {22552--22562},
    year      = {2023},
    url       = {https://openaccess.thecvf.com/content/CVPR2023/html/Yang_Diffusion_Probabilistic_Model_Made_Slim_CVPR_2023_paper.html},
  }

@inproceedings{phung2023wavelet,
    author    = {Phung, Hao and Dao, Quan and Tran, Anh},
    title     = {Wavelet Diffusion Models Are Fast and Scalable Image Generators},
    booktitle = {Proceedings of the IEEE/CVF Conference on Computer Vision
                 and Pattern Recognition},
    pages     = {10199--10208},
    year      = {2023},
    url       = {https://openaccess.thecvf.com/content/CVPR2023/html/Phung_Wavelet_Diffusion_Models_Are_Fast_and_Scalable_Image_Generators_CVPR_2023_paper.html},
  }

@inproceedings{li2026back,
  title={Back to basics: Let denoising generative models denoise},
  author={Li, Tianhong and He, Kaiming},
  booktitle={Proceedings of the IEEE/CVF Conference on Computer Vision and Pattern Recognition},
  pages={36115--36125},
  year={2026}
}

@inproceedings{ma2026deco,
  title={Deco: Frequency-decoupled pixel diffusion for end-to-end image generation},
  author={Ma, Zehong and Wei, Longhui and Wang, Shuai and Zhang, Shiliang and Tian, Qi},
  booktitle={Proceedings of the IEEE/CVF Conference on Computer Vision and Pattern Recognition},
  pages={43600--43610},
  year={2026}
}

@inproceedings{qian2024boosting,
    author    = {Yurui Qian and Qi Cai and Yingwei Pan and Yehao Li and
                 Ting Yao and Qibin Sun and Tao Mei},
    title     = {Boosting Diffusion Models with Moving Average Sampling
                 in Frequency Domain},
    booktitle = {Proceedings of the IEEE/CVF Conference on Computer Vision
                 and Pattern Recognition},
    pages     = {8911--8920},
    year      = {2024},
    url       = {https://arxiv.org/abs/2403.17870}
  }

@misc{skorokhodov2025diffusability,
    author        = {Ivan Skorokhodov and Sharath Girish and Benran Hu and
                     Willi Menapace and Yanyu Li and Rameen Abdal and
                     Sergey Tulyakov and Aliaksandr Siarohin},
    title         = {Improving the Diffusability of Autoencoders},
    year          = {2025},
    eprint        = {2502.14831},
    archivePrefix = {arXiv},
    primaryClass  = {cs.CV},
    url           = {https://arxiv.org/abs/2502.14831}
  }

@misc{ning2026spectrum,
    author        = {Mang Ning and Mingxiao Li and Le Zhang and Lanmiao Liu and
                     Matthew B. Blaschko and Albert Ali Salah and
                     Itir Onal Ertugrul},
    title         = {Spectrum Matching: A Unified Perspective for Superior
                     Diffusability in Latent Diffusion},
    year          = {2026},
    eprint        = {2603.14645},
    archivePrefix = {arXiv},
    primaryClass  = {cs.CV},
    url           = {https://arxiv.org/abs/2603.14645}
  }

@inproceedings{han2026adaptive,
    author    = {Jiaqi Han and Juntong Shi and Puheng Li and Haotian Ye and
                 Qiushan Guo and Stefano Ermon},
    title     = {Adaptive Spectral Feature Forecasting for Diffusion
                 Sampling Acceleration},
    booktitle = {Proceedings of the IEEE/CVF Conference on Computer Vision
                 and Pattern Recognition},
    pages     = {43320--43330},
    year      = {2026},
    url       = {https://arxiv.org/abs/2603.01623}
  }

@article{hu2026elf,
  title={Elf: Embedded language flows},
  author={Hu, Keya and Qiu, Linlu and Lu, Yiyang and Zhao, Hanhong and Li, Tianhong and Kim, Yoon and Andreas, Jacob and He, Kaiming},
  journal={arXiv preprint arXiv:2605.10938},
  year={2026}
}

@article{lee2026flow,
  title={Flow map language models: One-step language modeling via continuous denoising},
  author={Lee, Chanhyuk and Yoo, Jaehoon and Agarwal, Manan and Shah, Sheel and Huang, Jerry and Raghunathan, Aditi and Hong, Seunghoon and Boffi, Nicholas M and Kim, Jinwoo},
  journal={arXiv preprint arXiv:2602.16813},
  year={2026}
}

@misc{hoogeboom2021argmax,
    author        = {Emiel Hoogeboom and Didrik Nielsen and Priyank Jaini
                     and Patrick Forr{\'e} and Max Welling},
    title         = {Argmax Flows and Multinomial Diffusion:
                     Learning Categorical Distributions},
    year          = {2021},
    eprint        = {2102.05379},
    archivePrefix = {arXiv},
    primaryClass  = {stat.ML},
    url           = {https://arxiv.org/abs/2102.05379}
  }

@misc{austin2021structured,
    author        = {Jacob Austin and Daniel D. Johnson and Jonathan Ho
                     and Daniel Tarlow and Rianne van den Berg},
    title         = {Structured Denoising Diffusion Models
                     in Discrete State-Spaces},
    year          = {2021},
    eprint        = {2107.03006},
    archivePrefix = {arXiv},
    primaryClass  = {cs.LG},
    url           = {https://arxiv.org/abs/2107.03006}
  }

@misc{campbell2022continuous,
    author        = {Andrew Campbell and Joe Benton and Valentin De Bortoli
                     and Tom Rainforth and George Deligiannidis
                     and Arnaud Doucet},
    title         = {A Continuous Time Framework for
                     Discrete Denoising Models},
    year          = {2022},
    eprint        = {2205.14987},
    archivePrefix = {arXiv},
    primaryClass  = {stat.ML},
    url           = {https://arxiv.org/abs/2205.14987}
  }

@misc{he2022diffusionbert,
    author        = {Zhengfu He and Tianxiang Sun and Kuanning Wang
                     and Xuanjing Huang and Xipeng Qiu},
    title         = {{DiffusionBERT}: Improving Generative Masked
                     Language Models with Diffusion Models},
    year          = {2022},
    eprint        = {2211.15029},
    archivePrefix = {arXiv},
    primaryClass  = {cs.CL},
    url           = {https://arxiv.org/abs/2211.15029}
  }

@misc{zheng2023reparameterized,
    author        = {Lin Zheng and Jianbo Yuan and Lei Yu and Lingpeng Kong},
    title         = {A Reparameterized Discrete Diffusion Model
                     for Text Generation},
    year          = {2023},
    eprint        = {2302.05737},
    archivePrefix = {arXiv},
    primaryClass  = {cs.CL},
    url           = {https://arxiv.org/abs/2302.05737}
  }

@misc{zhou2023diffusionnat,
    author        = {Kun Zhou and Yifan Li and Wayne Xin Zhao and Ji-Rong Wen},
    title         = {{Diffusion-NAT}: Self-Prompting Discrete Diffusion
                     for Non-Autoregressive Text Generation},
    year          = {2023},
    eprint        = {2305.04044},
    archivePrefix = {arXiv},
    primaryClass  = {cs.CL},
    url           = {https://arxiv.org/abs/2305.04044}
  }

@misc{lou2024discrete,
    author        = {Aaron Lou and Chenlin Meng and Stefano Ermon},
    title         = {Discrete Diffusion Modeling by Estimating
                     the Ratios of the Data Distribution},
    year          = {2024},
    eprint        = {2310.16834},
    archivePrefix = {arXiv},
    primaryClass  = {cs.LG},
    url           = {https://arxiv.org/abs/2310.16834}
  }

@misc{sahoo2024simple,
    author        = {Subham Sekhar Sahoo and Marianne Arriola and Yair Schiff
                     and Aaron Gokaslan and Edgar Marroquin and Justin T. Chiu
                     and Alexander Rush and Volodymyr Kuleshov},
    title         = {Simple and Effective Masked Diffusion Language Models},
    year          = {2024},
    eprint        = {2406.07524},
    archivePrefix = {arXiv},
    primaryClass  = {cs.CL},
    url           = {https://arxiv.org/abs/2406.07524}
  }

@misc{shi2024simplified,
    author        = {Jiaxin Shi and Kehang Han and Zhe Wang
                     and Arnaud Doucet and Michalis K. Titsias},
    title         = {Simplified and Generalized Masked Diffusion
                     for Discrete Data},
    year          = {2024},
    eprint        = {2406.04329},
    archivePrefix = {arXiv},
    primaryClass  = {cs.LG},
    url           = {https://arxiv.org/abs/2406.04329}
  }

@misc{ou2024absorbing,
    author        = {Jingyang Ou and Shen Nie and Kaiwen Xue and Fengqi Zhu
                     and Jiacheng Sun and Zhenguo Li and Chongxuan Li},
    title         = {Your Absorbing Discrete Diffusion Secretly Models
                     the Conditional Distributions of Clean Data},
    year          = {2024},
    eprint        = {2406.03736},
    archivePrefix = {arXiv},
    primaryClass  = {cs.LG},
    url           = {https://arxiv.org/abs/2406.03736}
  }

@misc{gat2024discrete,
    author        = {Itai Gat and Tal Remez and Neta Shaul and Felix Kreuk
                     and Ricky T. Q. Chen and Gabriel Synnaeve and Yossi Adi
                     and Yaron Lipman},
    title         = {Discrete Flow Matching},
    year          = {2024},
    eprint        = {2407.15595},
    archivePrefix = {arXiv},
    primaryClass  = {cs.LG},
    url           = {https://arxiv.org/abs/2407.15595}
  }

@inproceedings{hu2024flow,
  title={Flow matching for conditional text generation in a few sampling steps},
  author={Hu, Vincent and Wu, Di and Asano, Yuki and Mettes, Pascal and Fernando, Basura and Ommer, Bj{\"o}rn and Snoek, Cees},
  booktitle={Proceedings of the 18th Conference of the European Chapter of the Association for Computational Linguistics (Volume 2: Short Papers)},
  pages={380--392},
  year={2024}
}

@article{dieleman2022continuous,
  title={Continuous diffusion for categorical data},
  author={Dieleman, Sander and Sartran, Laurent and Roshannai, Arman and Savinov, Nikolay and Ganin, Yaroslav and Richemond, Pierre H and Doucet, Arnaud and Strudel, Robin and Dyer, Chris and Durkan, Conor and others},
  journal={arXiv preprint arXiv:2211.15089},
  year={2022}
}

@misc{strudel2022selfconditioned,
    author        = {Robin Strudel and Corentin Tallec and Florent Altch{\'e}
                     and Yilun Du and Yaroslav Ganin and Arthur Mensch
                     and Will Grathwohl and Nikolay Savinov and Sander Dieleman
                     and Laurent Sifre and R{\'e}mi Leblond},
    title         = {Self-conditioned Embedding Diffusion for Text Generation},
    year          = {2022},
    eprint        = {2211.04236},
    archivePrefix = {arXiv},
    primaryClass  = {cs.CL},
    url           = {https://arxiv.org/abs/2211.04236}
  }

@inproceedings{gong2023diffuseq,
    author    = {Shansan Gong and Mukai Li and Jiangtao Feng and
                 Zhiyong Wu and Lingpeng Kong},
    title     = {{DiffuSeq}: Sequence to Sequence Text Generation
                 with Diffusion Models},
    booktitle = {International Conference on Learning Representations},
    year      = {2023},
    url       = {https://arxiv.org/abs/2210.08933}
  }

@inproceedings{lin2023text,
    author    = {Zhenghao Lin and Yeyun Gong and Yelong Shen and Tong Wu
                 and Zhihao Fan and Chen Lin and Nan Duan and Weizhu Chen},
    title     = {Text Generation with Diffusion Language Models:
                 A Pre-training Approach with Continuous Paragraph Denoise},
    booktitle = {International Conference on Machine Learning},
    year      = {2023},
    url       = {https://arxiv.org/abs/2212.11685}
  }

@inproceedings{gulrajani2023likelihood,
    author    = {Ishaan Gulrajani and Tatsunori B. Hashimoto},
    title     = {Likelihood-Based Diffusion Language Models},
    booktitle = {Advances in Neural Information Processing Systems},
    year      = {2023},
    url       = {https://arxiv.org/abs/2305.18619}
  }

@inproceedings{gao2024empowering,
    author    = {Zhujin Gao and Junliang Guo and Xu Tan and Yongxin Zhu
                 and Fang Zhang and Jiang Bian and Linli Xu},
    title     = {Empowering Diffusion Models on the Embedding Space
                 for Text Generation},
    booktitle = {Proceedings of NAACL},
    year      = {2024},
    url       = {https://arxiv.org/abs/2212.09412}
  }

@misc{chen2026langflow,
    author        = {Yuxin Chen and Chumeng Liang and Hangke Sui and Ruihan Guo
                     and Chaoran Cheng and Jiaxuan You and Ge Liu},
    title         = {{LangFlow}: Continuous Diffusion Rivals Discrete
                     in Language Modeling},
    year          = {2026},
    eprint        = {2604.11748},
    archivePrefix = {arXiv},
    primaryClass  = {cs.CL},
    url           = {https://arxiv.org/abs/2604.11748}
  }

@misc{shen2026codar,
    author        = {Junzhe Shen and Jieru Zhao and Ziwei He and Zhouhan Lin},
    title         = {{CoDAR}: Continuous Diffusion Language Models Are More
                     Powerful Than You Think},
    year          = {2026},
    eprint        = {2603.02547},
    archivePrefix = {arXiv},
    primaryClass  = {cs.CL},
    url           = {https://arxiv.org/abs/2603.02547}
  }

@misc{guo2026continuous,
    author        = {Hongcan Guo and Qinyu Zhao and Yian Zhao and Shen Nie
                     and Rui Zhu and Qiushan Guo and Feng Wang and Tao Yang
                     and Hengshuang Zhao and Guoqiang Wei and Yan Zeng},
    title         = {Continuous Latent Diffusion Language Model},
    year          = {2026},
    eprint        = {2605.06548},
    archivePrefix = {arXiv},
    primaryClass  = {cs.CL},
    url           = {https://arxiv.org/abs/2605.06548}
  }

@article{meshchaninov2026train,
  title={How to train your latent diffusion language model jointly with the latent space},
  author={Meshchaninov, Viacheslav and Shabalin, Alexander and Chimbulatov, Egor and Gushchin, Nikita and Koziev, Ilya and Korotin, Alexander and Vetrov, Dmitry},
  journal={arXiv preprint arXiv:2605.07933},
  year={2026}
}

@inproceedings{tamkin2020language,
    author    = {Alex Tamkin and Dan Jurafsky and Noah Goodman},
    title     = {Language Through a Prism: A Spectral Approach for
                 Multiscale Language Representations},
    booktitle = {Advances in Neural Information Processing Systems},
    volume    = {33},
    year      = {2020},
    url       = {https://proceedings.neurips.cc/paper/2020/hash/3acb2a202ae4bea8840224e6fce16fd0-Abstract.html}
  }

@inproceedings{dai2020funnel,
    author    = {Zihang Dai and Guokun Lai and Yiming Yang and Quoc V. Le},
    title     = {Funnel-Transformer: Filtering out Sequential Redundancy
                 for Efficient Language Processing},
    booktitle = {Advances in Neural Information Processing Systems},
    volume    = {33},
    pages     = {4271--4282},
    year      = {2020},
    url       = {https://proceedings.neurips.cc/paper/2020/hash/2cd2915e69546904e4e5d4a2ac9e1652-Abstract.html}
  }

@inproceedings{he2023fourier,
    author    = {Ziwei He and Meng Yang and Minwei Feng and Jingcheng Yin
                 and Xinbing Wang and Jingwen Leng and Zhouhan Lin},
    title     = {Fourier Transformer: Fast Long Range Modeling by Removing
                 Sequence Redundancy with {FFT} Operator},
    booktitle = {Findings of the Association for Computational Linguistics:
                 ACL 2023},
    pages     = {8954--8966},
    publisher = {Association for Computational Linguistics},
    year      = {2023},
    doi       = {10.18653/v1/2023.findings-acl.570},
    url       = {https://aclanthology.org/2023.findings-acl.570/}
  }

@misc{jiang2026fouriermoe,
    author        = {Juyong Jiang and Fan Wang and Hong Qi and
                     Sunghun Kim and Jing Tang},
    title         = {{FourierMoE}: Fourier Mixture-of-Experts Adaptation
                     of Large Language Models},
    year          = {2026},
    eprint        = {2604.01762},
    archivePrefix = {arXiv},
    primaryClass  = {cs.LG},
    url           = {https://arxiv.org/abs/2604.01762}
  }

@article{raffel2020t5,
  title={Exploring the Limits of Transfer Learning with a Unified Text-to-Text Transformer},
  author={Raffel, Colin and Shazeer, Noam and Roberts, Adam and Lee, Katherine
          and Narang, Sharan and Matena, Michael and Zhou, Yanqi and Li, Wei
          and Liu, Peter J.},
  journal={Journal of Machine Learning Research},
  volume={21},
  number={140},
  pages={1--67},
  year={2020}
}

@misc{radford2019language,
  title={Language Models are Unsupervised Multitask Learners},
  author={Radford, Alec and Wu, Jeff and Child, Rewon and Luan, David
          and Amodei, Dario and Sutskever, Ilya},
  year={2019}
}

@misc{qwen35,
  title={{Qwen3.5}: Towards Native Multimodal Agents},
  author={{Qwen Team}},
  month={February},
  year={2026},
  url={https://qwen.ai/blog?id=qwen3.5}
}

@misc{qwen38,
  title={{Qwen3.8-Max}: A New Bar for Coding and Cowork},
  author={{Qwen Team}},
  month={August},
  year={2026},
  url={https://qwen.ai/blog?id=qwen3.8}
}

@misc{nemotron3nano,
  title={{Nemotron 3 Nano}: Open, Efficient Mixture-of-Experts Hybrid
         {Mamba}-{Transformer} Model for {Agentic} Reasoning},
  author={{NVIDIA}},
  year={2025},
  eprint={2512.20848},
  archivePrefix={arXiv},
  url={https://arxiv.org/abs/2512.20848},
  note={Technical report}
}

@misc{museglimmer2026,
  title={{Muse-Glimmer-30B}},
  author={{Meta Superintelligence Lab}},
  year={2026},
  howpublished={Hugging Face model repository},
  url={https://huggingface.co/meta-models/Muse-Glimmer-30B}
}

@misc{gemma4,
  title={{Gemma 4 Technical Report}},
  author={{Gemma Team}},
  year={2026},
  eprint={2607.02770},
  archivePrefix={arXiv},
  primaryClass={cs.CL},
  url={https://arxiv.org/abs/2607.02770}
}

@inproceedings{penedo2024the,
    title     = {The FineWeb Datasets: Decanting the Web for the Finest Text Data at Scale},
    author    = {Penedo, Guilherme and Kydl{\'i}{\v{c}}ek, Hynek and
                 Ben Allal, Loubna and Lozhkov, Anton and Mitchell, Margaret and
                 Raffel, Colin and Von Werra, Leandro and Wolf, Thomas},
    booktitle = {Advances in Neural Information Processing Systems,
                 Datasets and Benchmarks Track},
    year      = {2024},
    url       = {https://openreview.net/forum?id=n6SCkn2QaG}
  }

@misc{gokaslan2019openwebtext,
  title={OpenWebText Corpus},
  author={Gokaslan, Aaron and Cohen, Vanya},
  howpublished={\url{http://Skylion007.github.io/OpenWebTextCorpus}},
  year={2019}
}

@inproceedings{paster2024openwebmath,
  title={OpenWebMath: An Open Dataset of High-Quality Mathematical Web Text},
  author={Paster, Keiran and Dos Santos, Marco and Azerbayev, Zhangir and Ba, Jimmy},
  booktitle={International Conference on Learning Representations},
  year={2024}
}

@article{kocetkov2022stack,
  title={The Stack: 3 TB of Permissively Licensed Source Code},
  author={Kocetkov, Denis and Li, Raymond and Ben Allal, Loubna and Li, Jia
          and Mou, Chenghao and Mu{\~n}oz Ferrandis, Carlos and Jernite, Yacine
          and Mitchell, Margaret and Hughes, Sean and Wolf, Thomas
          and Bahdanau, Dzmitry and von Werra, Leandro and de Vries, Harm},
  journal={arXiv preprint arXiv:2211.15533},
  year={2022}
}

@article{qwen2025qwen25,
    title   = {Qwen2.5 Technical Report},
    author  = {Qwen and Yang, An and Yang, Baosong and Zhang, Beichen
               and Hui, Binyuan and others},
    journal = {arXiv preprint arXiv:2412.15115},
    year    = {2025}
  }

@article{hui2024qwen25coder,
    title   = {Qwen2.5-Coder Technical Report},
    author  = {Hui, Binyuan and Yang, Jian and Cui, Zeyu and Yang, Jiaxi
               and Liu, Dayiheng and Zhang, Lei and Liu, Tianyu and others},
    journal = {arXiv preprint arXiv:2409.12186},
    year    = {2024}
  }

@article{yang2024qwen25math,
    title   = {Qwen2.5-Math Technical Report:
               Toward Mathematical Expert Model via Self-Improvement},
    author  = {Yang, An and Zhang, Beichen and Hui, Binyuan and Gao, Bofei
               and Yu, Bowen and Li, Chengpeng and Liu, Dayiheng and others},
    journal = {arXiv preprint arXiv:2409.12122},
    year    = {2024}
  }

@article{khatami2018origins,
  title={Origins of Scale Invariance in Vocalization Sequences and Speech},
  author={Khatami, Fatemeh and W{\"o}hr, Markus and Read, Heather L. and Escab{\'i}, Monty A.},
  journal={PLoS Computational Biology},
  volume={14},
  number={4},
  pages={e1005996},
  year={2018},
  doi={10.1371/journal.pcbi.1005996}
}

@inproceedings{koizumi2022specgrad,
  title={SpecGrad: Diffusion Probabilistic Model based Neural Vocoder with Adaptive Noise Spectral Shaping},
  author={Koizumi, Yuma and Zen, Heiga and Yatabe, Kohei and Chen, Nanxin and Bacchiani, Michiel},
  booktitle={Interspeech},
  pages={803--807},
  year={2022},
  doi={10.21437/Interspeech.2022-301}
}

@inproceedings{lang1995newsweeder,
    author    = {Ken Lang},
    title     = {NewsWeeder: Learning to Filter Netnews},
    booktitle = {Proceedings of the Twelfth International Conference on Machine Learning},
    pages     = {331--339},
    year      = {1995},
    publisher = {Morgan Kaufmann},
    doi       = {10.1016/B978-1-55860-377-6.50048-7},
  }

@inproceedings{maas2011learning,
    author    = {Andrew L. Maas and Raymond E. Daly and Peter T. Pham and
                 Dan Huang and Andrew Y. Ng and Christopher Potts},
    title     = {Learning Word Vectors for Sentiment Analysis},
    booktitle = {Proceedings of the 49th Annual Meeting of the Association
                 for Computational Linguistics: Human Language Technologies},
    pages     = {142--150},
    year      = {2011},
    publisher = {Association for Computational Linguistics},
    url       = {https://aclanthology.org/P11-1015/},
  }

@inproceedings{nangia2018listops,
    author    = {Nikita Nangia and Samuel R. Bowman},
    title     = {{ListOps}: A Diagnostic Dataset for Latent Tree Learning},
    booktitle = {Proceedings of the 2018 Conference of the North American
                 Chapter of the Association for Computational Linguistics:
                 Student Research Workshop},
    pages     = {92--99},
    year      = {2018},
    publisher = {Association for Computational Linguistics},
    doi       = {10.18653/v1/N18-4013},
    url       = {https://aclanthology.org/N18-4013/},
  }

@inproceedings{tay2021long,
    author    = {Yi Tay and Mostafa Dehghani and Samira Abnar and Yikang Shen
                 and Dara Bahri and Philip Pham and Jinfeng Rao and Liu Yang
                 and Sebastian Ruder and Donald Metzler},
    title     = {Long Range Arena: A Benchmark for Efficient Transformers},
    booktitle = {International Conference on Learning Representations},
    year      = {2021},
    url       = {https://openreview.net/forum?id=qVyeW-grC2k},
  }

@article{cobbe2021training,
  title={Training Verifiers to Solve Math Word Problems},
  author={Cobbe, Karl and Kosaraju, Vineet and Bavarian, Mohammad and Chen, Mark and Jun, Heewoo and Kaiser, Lukasz and Plappert, Matthias and Tworek, Jerry and Hilton, Jacob and Nakano, Reiichiro and Hesse, Christopher and Schulman, John},
  journal={arXiv preprint arXiv:2110.14168},
  year={2021}
}

@article{sun2025l0,
    title   = {{L0}-Reasoning Bench: Evaluating Procedural Correctness in
               Language Models via Simple Program Execution},
    author  = {Sun, Simeng and Hsieh, Cheng-Ping and Ladhak, Faisal and
               Arakelyan, Erik and Serano, Santiago Akle and Ginsburg, Boris},
    journal = {arXiv preprint arXiv:2503.22832},
    year    = {2025}
  }

@inproceedings{liu2024apigen,
    title     = {{APIGen}: Automated Pipeline for Generating Verifiable and
                 Diverse Function-Calling Datasets},
    author    = {Liu, Zuxin and Hoang, Thai and Zhang, Jianguo and Zhu, Ming
                 and Lan, Tian and Kokane, Shirley and Tan, Juntao and
                 Yao, Weiran and Liu, Zhiwei and Feng, Yihao and
                 Murthy, Rithesh and Yang, Liangwei and Savarese, Silvio and
                 Niebles, Juan Carlos and Wang, Huan and Heinecke, Shelby and
                 Xiong, Caiming},
    booktitle = {Advances in Neural Information Processing Systems},
    year      = {2024}
  }

@misc{rao2019sudoku,
    author       = {Rao, Rohan},
    title        = {9 Million Sudoku Puzzles and Solutions},
    year         = {2019},
    howpublished = {Kaggle},
    url          = {https://www.kaggle.com/datasets/rohanrao/sudoku}
  }

@article{zhong2017seq2sql,
    title   = {{Seq2SQL}: Generating Structured Queries from Natural Language
               using Reinforcement Learning},
    author  = {Zhong, Victor and Xiong, Caiming and Socher, Richard},
    journal = {arXiv preprint arXiv:1709.00103},
    year    = {2017}
  }

@article{fu2023dreamsim,
  title={Dreamsim: Learning new dimensions of human visual similarity using synthetic data},
  author={Fu, Stephanie and Tamir, Netanel and Sundaram, Shobhita and Chai, Lucy and Zhang, Richard and Dekel, Tali and Isola, Phillip},
  journal={arXiv preprint arXiv:2306.09344},
  year={2023}
}

@article{mozer2026recirculation,
  title={Recirculation},
  author={Mozer, Michael C and Siddiqui, Shoaib Ahmed and Sawyer, Danny and Sanyal, Sunny and Liu, Rosanne},
  journal={arXiv preprint arXiv:2608.17981},
  year={2026}
}
\bibliographystyle{iclr2027_conference}

\appendix

\newpage

\section{Related work}\label{sec:background}

\paragraph{Diffusion Language Models.} DLMs~\citep{he2022diffusionbert,zheng2023reparameterized,zhou2023diffusionnat,lou2024discrete,sahoo2024simple,shi2024simplified,ou2024absorbing} generate text by iteratively reversing a corruption process, enabling parallel updates across multiple tokens rather than imposing a fixed left-to-right factorization. Existing methods differ primarily in the space in which denoising is performed. Discrete DLMs operate directly on categorical token states, including early formulations such as D3PM~\citep{austin2021structured} and SEDD~\citep{lou2024discrete}, masked models such as MDLM~\citep{sahoo2024simple}, and larger-scale models such as LLaDA~\citep{nie2025large} and Dream~\citep{ye2025dream}.


Continuous DLMs~\citep{shabalin2025tencdm, gao2024empowering, gulrajani2023likelihood, lin2023text, gong2023diffuseq, strudel2022selfconditioned} can be further distinguished by the continuous representation on which generation is performed. \textit{Token-embedding models} replace each token with a dense vector from an embedding table and directly corrupt the resulting sequence of embeddings. This category includes Diffusion-LM~\citep{li2022diffusionlm}, SED~\citep{strudel2022selfconditioned},
CDCD~\citep{dieleman2022continuous}, DiffuSeq~\citep{gong2023diffuseq},
FlowSeq~\citep{hu2024flow}, and LangFlow~\citep{chen2026langflow}.
Other methods operate on continuous relaxations of the vocabulary space, FLM~\citep{lee2026flow} evolves vocabulary-sized one-hot
representations rather than dense text embeddings.

\textit{Encoder-based models}, by contrast, first process the complete token sequence with a text encoder and then perform diffusion over its contextual hidden states. TEncDM~\citep{shabalin2025tencdm}, ELF~\citep{hu2026elf}, and CoDAR~\citep{shen2026codar} operate on representations from pretrained language encoders.
LD4LG~\citep{lovelace2023latent}, LDLM~\citep{meshchaninov2026train}, and Cola DLM~\citep{guo2026continuous} additionally learn a mapping into the latent space used for diffusion. Our work belongs specifically to the encoder-based setting: following ELF, we apply diffusion to contextual representations produced by a pretrained text encoder and study the spectral structure of this representation space.

\paragraph{Spectral analysis of language.} In vision, the spectral perspective is well established~\citep{dieleman2024spectral}, whereas its application to language remains comparatively underexplored. Most prior work focuses on discriminative language models. Language Through a Prism~\citep{tamkin2020language} applies spectral filtering to BERT representations and shows that different frequency bands capture linguistic information at different scales, ranging from local syntactic properties to document-level semantics. Funnel-Transformer ~\citep{dai2020funnel} progressively compresses hidden sequences to remove redundancy and reduce computation, while Fourier Transformer~\citep{he2023fourier} uses the DCT to identify and discard redundant components for efficient long-range modeling. FourierMoE~\citep{jiang2026fouriermoe} applies Fourier parameterization to model adaptation, constructing frequency-specialized experts for parameter-efficient fine-tuning. Our work extends the spectral perspective beyond discriminative models and model efficiency to the broader setting of LLMs, studying spectral structure as a general property of the continuous representation spaces.

Most closely related is FourierSampler~\citep{he2026fouriersampler}, which studies the spectral structure of hidden representations in discrete DLMs such as LLaDA~\citep{nie2025large}. In contrast, we analyze the continuous training space produced by a text encoder, rather than the internal features of the DLM itself.

\section{Background Details}
\label{app:background}

\textbf{ELF Training.}
  The continuous DLMs considered in ELF~\citep{hu2026elf} map a token
  sequence $\mathbf{s}=[s_1,\ldots,s_L]$ into continuous contextual representations
  \begin{equation}
      \mathbf{x}=\mathbf{E}(\mathbf{s})
      =
      [\mathbf{e}_1,\ldots,\mathbf{e}_L],
      \qquad
      \mathbf{e}_i\in\mathbb{R}^{d},
  \end{equation}
  where $d$ is the text-encoder dimension. Following ELF, we
  train a Flow Matching model directly in this representation space. Training
  timesteps follow a logit-normal distribution, and noisy states are constructed
  by linear interpolation:
  \begin{equation}
  \begin{aligned}
      \eta &\sim
      \mathcal{N}(\mu_{\mathrm{train}},\sigma_{\mathrm{train}}^2),
      & t &= \operatorname{sigmoid}(\eta), \\
      \boldsymbol{\epsilon} &\sim
      \mathcal{N}(\mathbf{0},\mathbf{I}),
      & \mathbf{z}_t
      &=t\mathbf{x}+(1-t)\boldsymbol{\epsilon}.
  \end{aligned}
  \end{equation}
  Thus, $t=0$ corresponds to noise and $t=1$ to clean representations. ELF uses
  an $x$-prediction parameterization,
  $\hat{\mathbf{x}}_\theta=f_\theta(\mathbf{z}_t,t)$, with
  \begin{equation}
      \mathbf{v}
      =
      \mathbf{x}-\boldsymbol{\epsilon},
      \qquad
      \hat{\mathbf{v}}_\theta
      =
      \frac{\hat{\mathbf{x}}_\theta-\mathbf{z}_t}{1-t}.
  \end{equation}
  The denoising objective is
  \begin{equation}
  \begin{aligned}
      \mathcal{L}_{\mathrm{FM}}
      &=
      \mathbb{E}
      \left[
          \left\|
          \hat{\mathbf{v}}_\theta-\mathbf{v}
          \right\|_2^2
      \right] \\
      &=
      \mathbb{E}
      \left[
          \frac{1}{(1-t)^2}
          \left\|
          \hat{\mathbf{x}}_\theta-\mathbf{x}
          \right\|_2^2
      \right].
  \end{aligned}
  \end{equation}

  At inference, the uniform $N$-step grid $t_i=i/N$ is transformed using the SD3~\citep{esser2024scaling}
  schedule shift:
  \begin{equation}
      \widetilde{t}_i
      =
      \frac{t_i}{
          s_{\mathrm{infer}}
          -(s_{\mathrm{infer}}-1)t_i
      },
      \qquad i=0,\ldots,N,
  \end{equation}
  where $s_{\mathrm{infer}}=1$ recovers the uniform schedule.

  ELF also trains the same network to decode continuous representations into
  tokens. Corrupted clean representations $\tilde{\mathbf{z}}$ are processed in
  a separate \textit{decode} mode at $t=1$ and projected to vocabulary logits:
  \begin{equation}
      \mathcal{L}_{\mathrm{CE}}
      =
      \mathbb{E}
      \left[
          \operatorname{CE}
          \left(
              g_\theta(\tilde{\mathbf{z}},1),
              \mathbf{s}
          \right)
      \right],
  \end{equation}
  where $g_\theta$ denotes the shared transformer backbone in \textit{decode} mode together with its vocabulary head.
  The denoising branch uses a separate output head.
  We sample the denoising and decoding branches with probabilities $0.8$ and $0.2$, respectively.

\textbf{Discrete Fourier transform.}
  We analyze the spectral structure of the continuous representations
  $\mathbf{E}(\mathbf{s})$ using the discrete Fourier transform (DFT),
  computed via the fast Fourier transform (FFT). We apply the transform
  along the sequence dimension, treating each hidden dimension as
  an independent one-dimensional signal.

  Formally, let
  $\mathbf{E}^{j} = [e^{j}_{1}, \ldots, e^{j}_{L}] \in \mathbb{R}^{L}$
  denote the signal corresponding to the $j$-th hidden dimension,
  where $j \in \{1,\ldots,d\}$. The DFT maps this signal to a vector
  of complex-valued Fourier coefficients
  $\mathbf{D}^{j} = [D^{j}_{0}, \ldots, D^{j}_{L-1}] \in \mathbb{C}^{L}$,
  where
  \begin{equation}
    D^{j}_{f}=
    \sum_{k=1}^{L} e^{j}_{k}
    \exp\left(-\frac{2\pi i}{L}(k-1)f\right),
    \qquad f=0,\ldots,L-1.
  \end{equation}

  Since the input signal is real-valued, its Fourier coefficients
  exhibit conjugate symmetry. We therefore consider only the
  non-negative frequencies $f=0,\ldots,\lfloor L/2 \rfloor$,
  where $f=0$ corresponds to the zero-frequency (DC) component
  and larger values of $f$ correspond to higher frequencies.
  The corresponding frequency in cycles per token is $f/L$.

  We estimate the power spectral density (PSD) by computing the
  squared magnitude of each Fourier coefficient, normalizing it
  by the sequence length, and averaging across hidden dimensions:
  \begin{equation}
      P(f) = \frac{1}{Ld}\sum_{j=1}^{d}\left|D_f^j\right|^2.
      \label{eq:p}
  \end{equation}

\section{Additional Spectral Analysis}
\label{app:additional_analysis}

\begin{figure*}[t]
    \centering
    \begin{subfigure}[t]{0.495\linewidth}
        \centering
        \includegraphics[width=\linewidth]{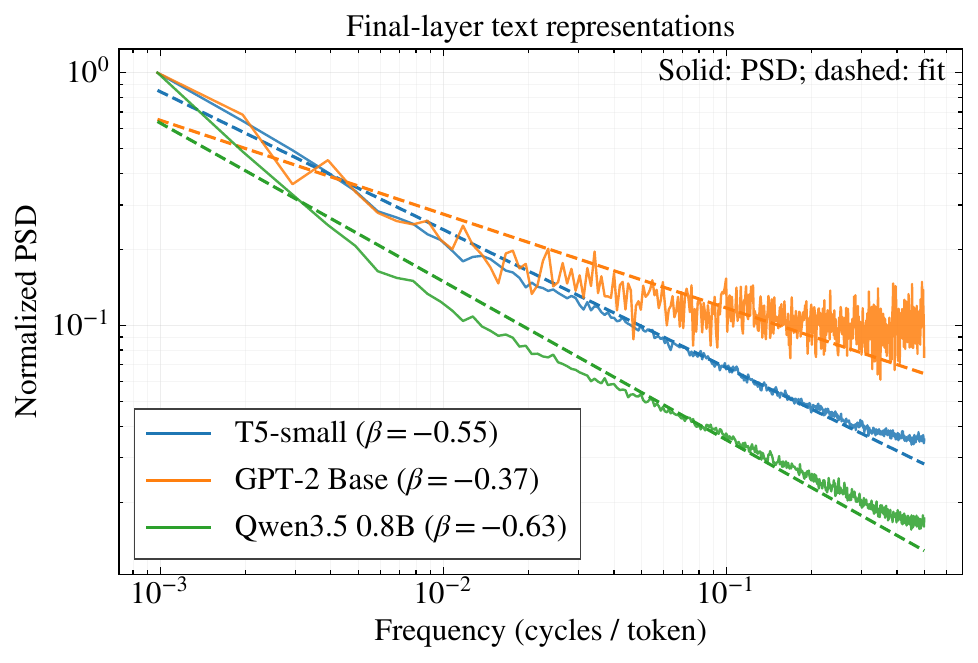}
        \caption{}
        \label{fig:spectrum_a}
    \end{subfigure}
    \hfill
    \begin{subfigure}[t]{0.495\linewidth}
        \centering
        \includegraphics[width=\linewidth]{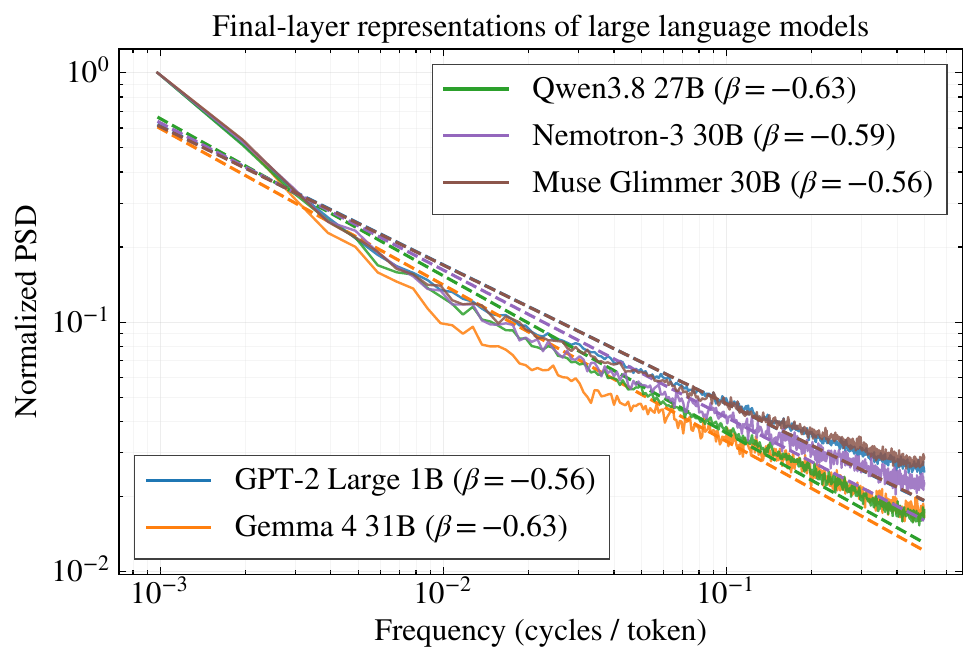}
        \caption{}
        \label{fig:spectrum_b}
    \end{subfigure}

    \caption{
\textbf{Power spectra of representation spaces across text models of different scales.}
(a) Final-layer representation spectra for smaller models, including T5-small, GPT-2 Base, and Qwen3.5 0.8B.
(b) Final-layer representation spectra for larger models, including GPT-2 Large 1B, Qwen3.8 27B, Nemotron-3 30B, Muse Glimmer 30B, and Gemma 4 31B.
Solid lines show the empirical power spectra, while dashed lines denote power-law fits.
Across model families and scales, the spectra exhibit a similar approximately power-law decay.
}
    \label{fig:app_analysis_rapsd_psd}
\end{figure*}

\begin{figure*}[t!]
    \centering
        \centering
        \includegraphics[width=\linewidth]{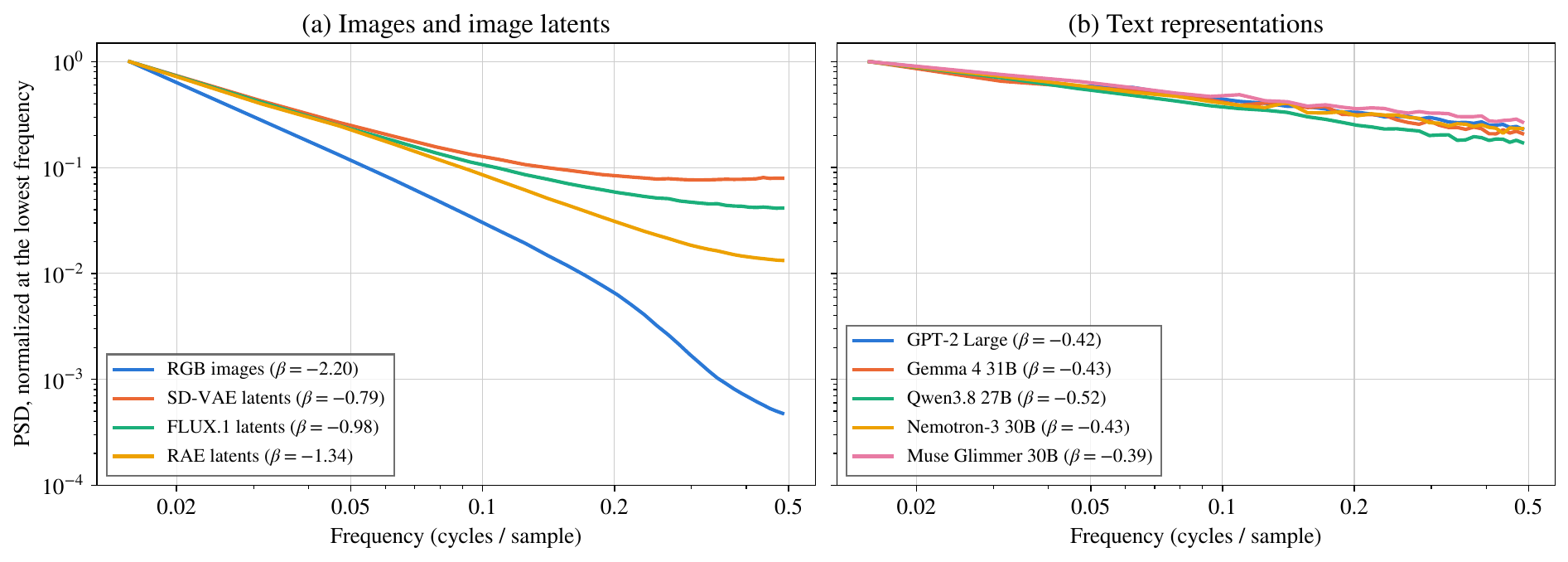}
        \caption{{One-dimensional power spectra of images and image latents and final-layer text representations. Each image row and column is treated as a sequence, in the same way as a sequence of tokens. All spectra are shown on a common frequency range per sample and normalized at the lowest frequency. $\beta$ denotes the fitted power-law slope. Text representations decay about two times slower than autoencoder image latents.}}
        \label{fig:fig_1d_spectra}
\end{figure*}

\begin{figure*}[t]
    \centering

    \begin{subfigure}[t]{0.32\linewidth}
        \centering
        \includegraphics[width=\linewidth]{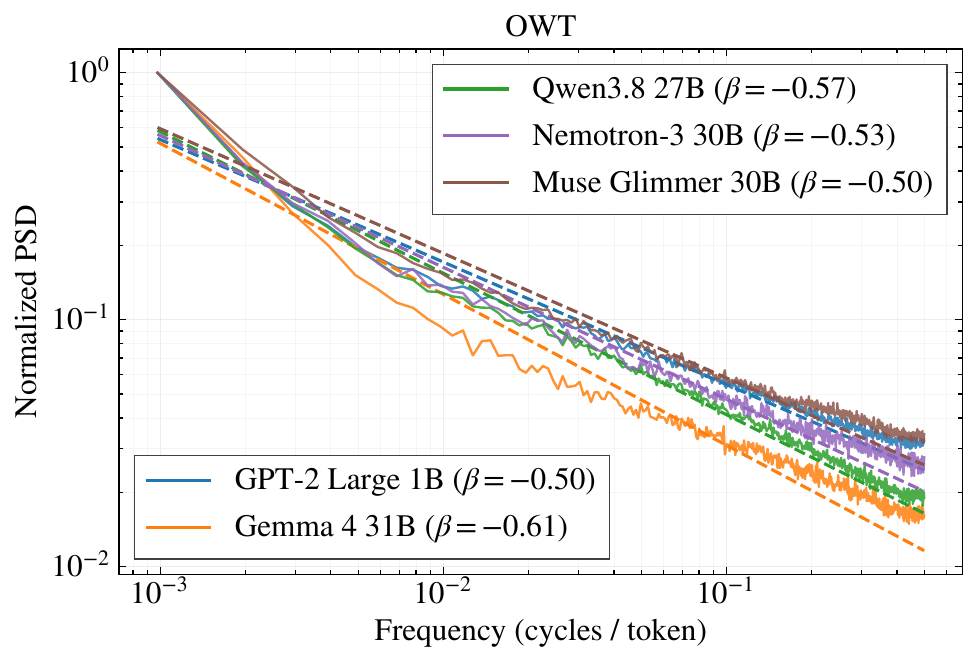}
        \caption{}
        \label{fig:spectrum_a}
    \end{subfigure}
    \hfill
    \begin{subfigure}[t]{0.32\linewidth}
        \centering
        \includegraphics[width=\linewidth]{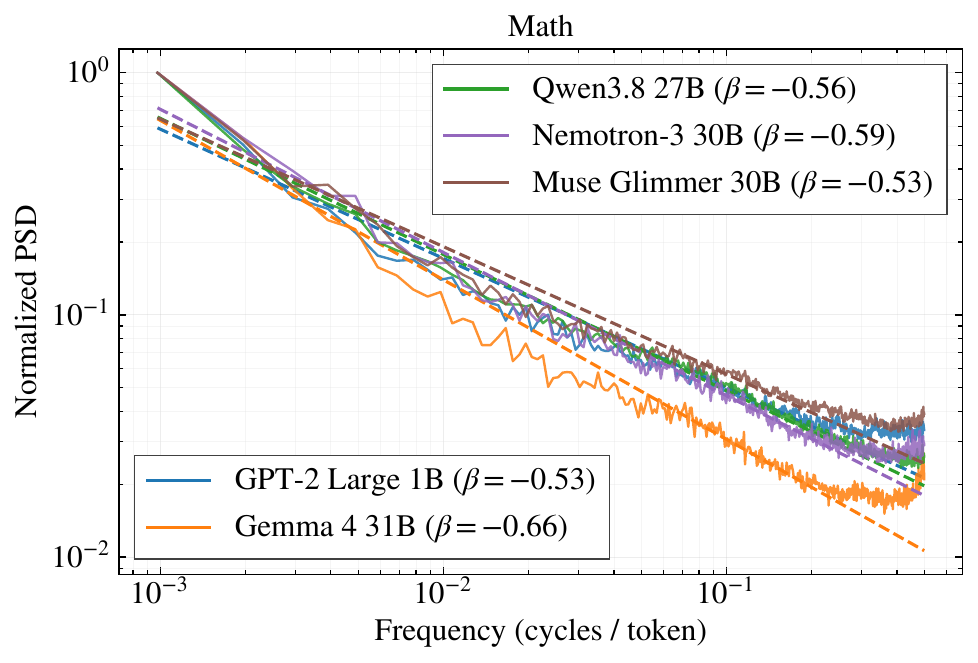}
        \caption{}
        \label{fig:spectrum_b}
    \end{subfigure}
    \hfill
    \begin{subfigure}[t]{0.32\linewidth}
        \centering
        \includegraphics[width=\linewidth]{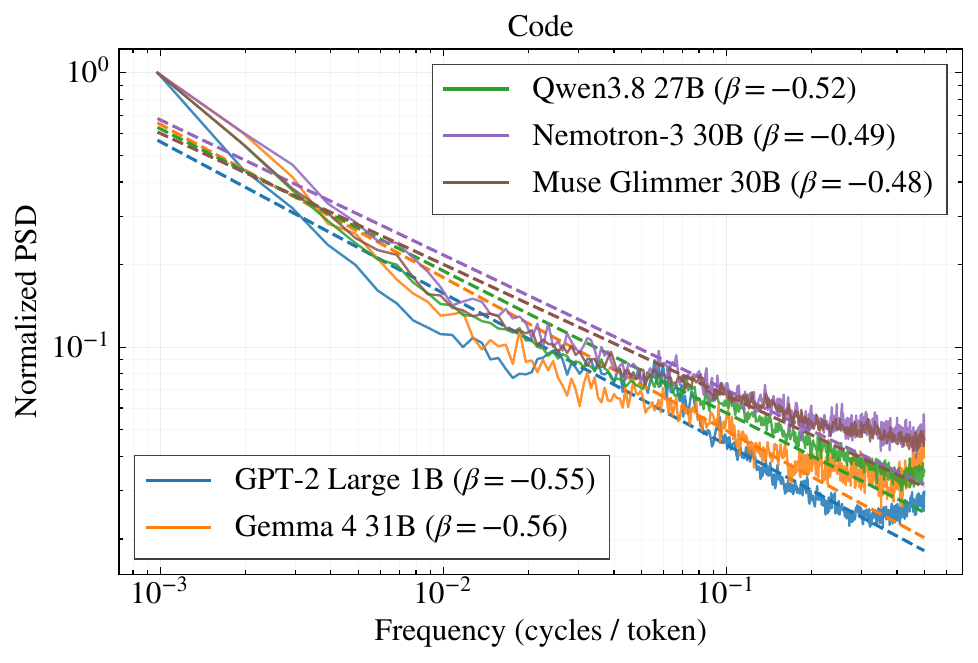}
        \caption{}
        \label{fig:spectrum_c}
    \end{subfigure}

    \caption{
\textbf{Power spectra of text-model representation spaces across different data domains.}
We report the normalized PSD of final-layer representations for large text models on (a) OWT, (b) Math, and (c) Code datasets. Across domains, the representation spaces exhibit a similar approximate power-law decay, suggesting that the observed spectral structure is largely preserved across different types of text.
}
    \label{fig:app_analysis_rapsd_psd_domains}
\end{figure*}

We compute $P(f)$ in \eqref{eq:p} from the final-layer hidden representations of each text encoder using the FineWeb corpus~\citep{penedo2024the}. The same documents are tokenized separately by each model and packed into 32 sequences of length 1,024 without padding. For each sequence, we compute the spectral power independently for every hidden channel, average the power across channels, and then aggregate the spectra across sequences using a geometric mean. We omit the zero-frequency component and normalize each spectrum by its maximum nonzero-frequency power.

The resulting spectra for smaller and larger models are presented in Figure~\ref{fig:app_analysis_rapsd_psd}. Across model families and scales, we observe a remarkably similar, approximately power-law spectral decay. Notably, this behavior persists across substantially different model architectures, including encoder- and decoder-based models, as well as models with different positional encoding schemes. This consistency suggests that the observed spectral structure is not tied to a particular architecture, but may instead reflect a more general property of text representations.

{Figure~\ref{fig:analysis_rapsd_psd} compares two-dimensional radially averaged spectra of images with one-dimensional spectra of text. For a direct comparison, Figure~\ref{fig:fig_1d_spectra} computes the spectra of images and image latents with exactly the same one-dimensional estimator as for text. We use the same images as in Figure~\ref{fig:analysis_rapsd_psd}. Each image row and each image column is treated as a sequence, in the same way as a sequence of tokens. For every sequence, we apply the discrete Fourier transform along it, divide the power by the sequence length, and average it over channels. We then take the logarithm and average it over all rows and columns, which corresponds to the geometric mean over sequences used for text. Since the power is divided by the sequence length, sequences of different lengths are directly comparable at the same frequency in cycles per sample (pixel, latent position, or token). We therefore compare all representations on a common frequency range from 1/64 to 31/64 cycles per sample, which is the full non-zero range of a 64-long latent row. On this range, we fit the power-law slope $\beta$ by least squares in log-log space on a logarithmically uniform frequency grid, so all representations receive the same weighting regardless of their number of frequency bins. Splitting the text sequences into windows of 64 tokens, which gives exactly the frequency bins of the image latents, changes the slope of GPT-2 Large only from $-0.42$ to $-0.43$.}

In addition, in Figure~\ref{fig:app_analysis_rapsd_psd_domains}, we verify that the observed power-law structure persists across
datasets of substantially different nature, including general-domain text
from OpenWebText (OWT)~\citep{gokaslan2019openwebtext}, mathematical text from OpenWebMath~\citep{paster2024openwebmath}, and code~\citep{kocetkov2022stack}. {Interestingly, for Math and Code, the spectra exhibit a mild plateau at high frequencies.}

\begin{figure*}[t]
    \centering

    \begin{subfigure}[t]{0.32\linewidth}
        \centering
        \includegraphics[width=\linewidth]{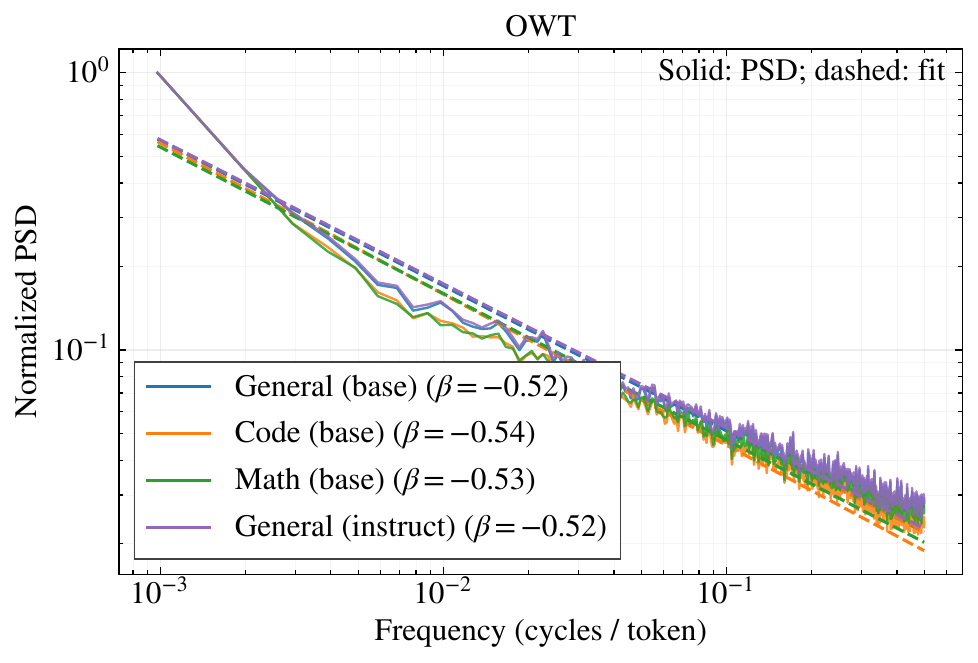}
        \caption{}
        \label{fig:spectrum_a}
    \end{subfigure}
    \hfill
    \begin{subfigure}[t]{0.32\linewidth}
        \centering
        \includegraphics[width=\linewidth]{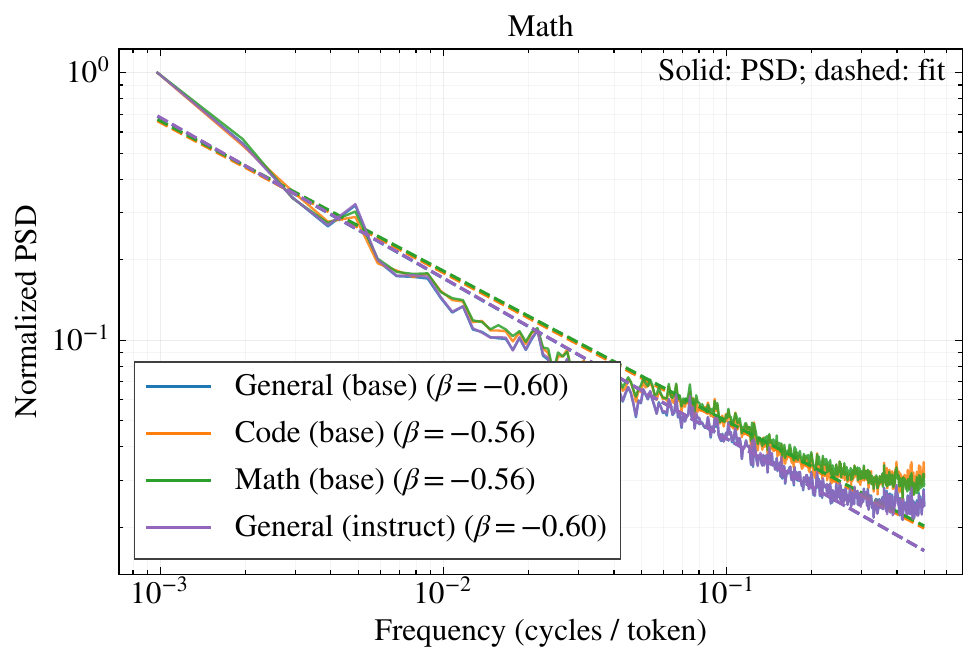}
        \caption{}
        \label{fig:spectrum_b}
    \end{subfigure}
    \hfill
    \begin{subfigure}[t]{0.32\linewidth}
        \centering
        \includegraphics[width=\linewidth]{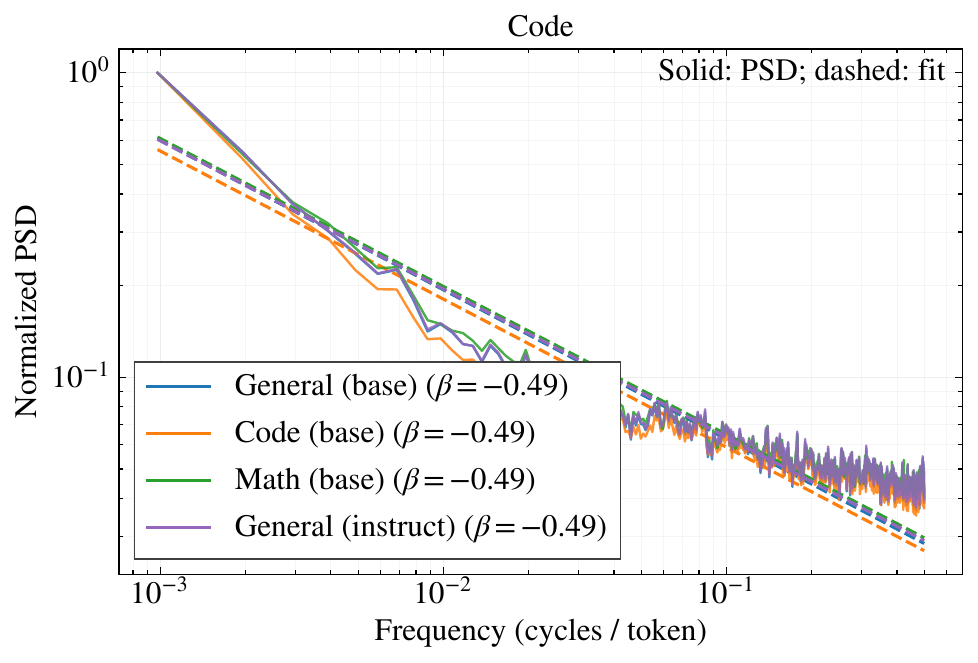}
        \caption{}
        \label{fig:spectrum_c}
    \end{subfigure}

    \caption{
\textbf{Effect of text-encoder training data on spectral structure.}
We compare architecture-matched Qwen2.5-1.5B checkpoints trained or adapted for different domains: a general base model, code- and mathematics-specialized base models, and a general instruction-tuned model.
We report the normalized PSD of their final-layer representations on (a) OWT, (b) Math, and (c) Code data. Despite differences in pretraining specialization and post-training, all variants exhibit similar approximately power-law spectra, indicating that the spectral structure is robust to both domain-specific training and instruction tuning.
}
\label{fig:app_analysis_psd_text_latents_qwen_training_data}
\end{figure*}

\begin{figure*}[t!]
    \centering
        \centering
        \includegraphics[width=\linewidth]{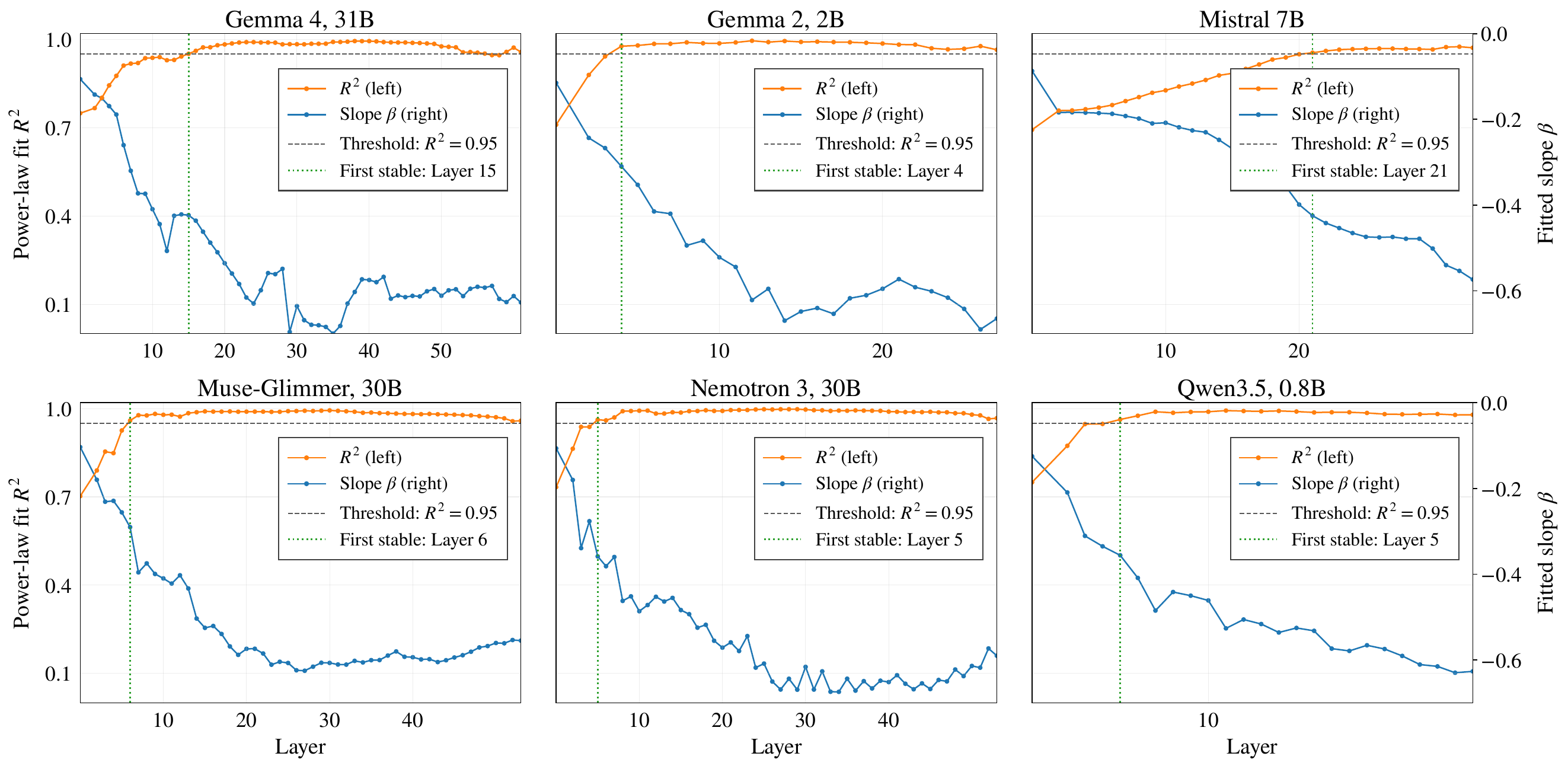}
        \caption{
  \textbf{Layerwise emergence of power-law spectra across six language models.}
  The orange and blue curves show the fit quality ($R^2$, left axis) and spectral slope ($\beta$, right axis), respectively. The green lines mark the first layer where $R^2$ reaches $0.95$ for Gemma~4 31B (15), Gemma~2 2B (4), Mistral 7B (21), Muse-Glimmer 30B (6), Nemotron~3 30B (5), and Qwen3.5 0.8B (5).
  }
        \label{fig:analysis_all_models_layers}
\end{figure*}

Next, we consider the effect of the data used to train the text encoder. We compare four architecture-matched Qwen2.5-1.5B checkpoints: the general base model, code-~\citep{hui2024qwen25coder} and mathematics-~\citep{yang2024qwen25math} specialized base models, and the general instruction-tuned model~\citep{qwen2025qwen25}. As shown in Figure~\ref{fig:app_analysis_psd_text_latents_qwen_training_data}, all variants exhibit similar power-law spectra despite their different training specializations and post-training procedures. These results indicate that the observed spectral structure is robust to both domain-specific training and instruction tuning.

Finally, Figure~\ref{fig:analysis_all_models_layers} shows how the PSD evolves across layers in different language models. Input embeddings exhibit weaker agreement with a power law, as reflected in their lower $R^2$ values. A clear power-law structure emerges relatively early in most models, with Mistral 7B reaching this regime later. The high $R^2$ values indicate a strong linear fit in log--log space across subsequent layers. As depth increases, the spectral decay generally becomes steeper while preserving the overall power-law structure.

\section{Information Encoded Across Frequency Bands}
\label{app:freqs}

\subsection{Relative Word-Position and Contextualization Tasks}
\label{app:freqs_tasks_1}

  \textbf{Configuration.} Both tasks use controlled sequences of length $L=128$, with offsets $K\in\{1,4,8\}$. All controlled words are selected to occupy exactly one token under the corresponding model tokenizer, so word offsets
  coincide with token offsets. We extract the frozen model's final-layer representations $H=[h_1,\ldots,h_L]^\top$ and apply the FFT independently along the sequence dimension for each hidden channel. The
  spectrum is partitioned into five equal-width, non-overlapping bands, labeled $0$--$20\%$, $20$--$40\%$, $40$--$60\%$, $60$--$80\%$, and $80$--$100\%$. For each band $b$, the reconstructed trajectory is
  $$
  H^{(b)}=\mathcal{F}^{-1}\!\left(M_b\odot\mathcal{F}(H)\right),
  $$
  where $M_b$ retains the selected frequencies and their conjugate counterparts. Classification uses the reconstructed vector at the final content-token position. Thus, the FFT covers the entire 128-token
  sequence, and there are no tokens after the readout position.

  For the relative word-position task, each sequence contains 112 randomly sampled filler words followed by a permutation of 16 distinct target words. We generate balanced permutations using cyclic rotations,
  ensuring that every target word appears equally often at every position in the final 16-token segment. This prevents a classifier from exploiting imbalanced word-position frequencies. Given the final
  reconstructed vector $h_L^{(b)}$, a separate 16-class linear classifier predicts the identity of the token at position $L-K$. The training, validation, and test sets contain 1,024, 256, and 512 sequences,
  respectively. We train independent classifiers for every band and offset. Chance accuracy is $1/16=6.25\%$.

  For the contextualization task, we construct a shared dataset of 18 ambiguous target words, each associated with two senses. All controlled words occupy exactly one token under every evaluated model tokenizer. Each input contains 128 tokens
  and consists of a random filler prefix, a sense-bearing cue, a distractor bridge, and the target word:
  $$
  x=\big[
  \text{filler prefix},\;
  c,\;
  \underbrace{d_1,\ldots,d_{K-1}}_{\text{distractor bridge}},\;
  w
  \big],
  \qquad K\in\{1,4,8\}.
  $$
  The target word $w$ is always last, and the cue $c$ appears exactly $K$ tokens earlier. The bridge contains $K-1$ distractor tokens sampled from WikiText and is empty when $K=1$. The target word is identical
  for both sense classes and the cue determines its intended meaning.

  For each target word and sense, we use one cue word in training, another in validation, and another in test. Thus, cue words are disjoint across splits for each target word, requiring generalization to unseen
  cues. For example, the training contexts for \textit{bank} use \textit{deposit} and \textit{river}, whereas the test contexts use \textit{credit} and \textit{flood}. Each cue is used in 16 training, 8
  validation, or 16 test contexts per offset, with varying filler prefixes and distractor bridges. This yields 1,728 training, 864 validation, and 1,728 test examples. Nonempty distractor-bridge pools are
  disjoint across splits, and bridge fragments occur equally often with both senses within each split.

  We encode each sequence independently using the frozen language model and extract its final-layer hidden states. For the isolated-band conditions, we remove the direct contribution of the final target state,
  equivalently setting this state to zero before FFT filtering while retaining all 128 positions. This prevents every band from inheriting part of the same already-contextualized target vector. We then apply the
  FFT along the token dimension, retain one of five equal-width frequency bands, and apply the inverse FFT. The classifier receives only the reconstructed vector at the final position. The full-spectrum reference
  uses the original final target state without removing its contribution.

  A separate binary linear classifier is trained for each target word, cue offset, frequency band, and representation type. Each classifier predicts which of the target word's two senses is indicated by the
  context. For the random-vector control, each token ID is assigned a fixed random direction with the same dimensionality as the model states, rescaled at each position to match the corresponding model state's
  RMS. The same filtering and classification procedures are applied to both representation types.

  Features are standardized using training-split statistics. Classifiers are trained with cross-entropy loss and AdamW, using learning rate $10^{-3}$, weight decay $10^{-3}$, batch size 32, and at most 20 epochs.
  Checkpoints are selected by validation accuracy, with validation cross-entropy breaking ties and early-stopping patience four. We train each probe from three random initializations. For each offset and
  frequency band, test accuracy is macro-averaged over the 18 target words; we report the mean and sample standard deviation across seeds. Chance accuracy is $50\%$.

  \begin{table*}[!tp]
\centering
\footnotesize
\setlength{\tabcolsep}{3pt}
\renewcommand{\arraystretch}{1.13}
\begin{tabular*}{\linewidth}{@{\extracolsep{\fill}}llrrrrrr@{}}
\toprule
Model & Features & Full & \multicolumn{5}{c}{Isolated frequency band} \\
\cmidrule(lr){4-8}
 & & & 0--20\% & 20--40\% & 40--60\% & 60--80\% & 80--100\% \\
\midrule
\rowcolor{black!5}\multicolumn{8}{@{}l}{\textbf{Cue 1-back}} \\
Gemma 4 (31B) & Learned & 93.5\,{\scriptsize$\pm$}\,2.4 & 63.1\,{\scriptsize$\pm$}\,1.7 & 59.8\,{\scriptsize$\pm$}\,1.2 & 49.7\,{\scriptsize$\pm$}\,1.1 & 59.6\,{\scriptsize$\pm$}\,2.8 & \cellcolor{green!20}70.6\,{\scriptsize$\pm$}\,0.6 \\
 & Random & 51.0\,{\scriptsize$\pm$}\,1.2 & 51.9\,{\scriptsize$\pm$}\,3.8 & 52.5\,{\scriptsize$\pm$}\,0.6 & 48.7\,{\scriptsize$\pm$}\,1.3 & 46.8\,{\scriptsize$\pm$}\,1.0 & 50.1\,{\scriptsize$\pm$}\,0.4 \\
\addlinespace[1pt]
Gemma 2 (2B) & Learned & 79.2\,{\scriptsize$\pm$}\,1.6 & 59.0\,{\scriptsize$\pm$}\,2.3 & 57.1\,{\scriptsize$\pm$}\,2.0 & 52.0\,{\scriptsize$\pm$}\,0.8 & 63.4\,{\scriptsize$\pm$}\,2.5 & \cellcolor{green!20}71.8\,{\scriptsize$\pm$}\,1.9 \\
 & Random & 50.8\,{\scriptsize$\pm$}\,0.4 & 49.1\,{\scriptsize$\pm$}\,1.3 & 50.1\,{\scriptsize$\pm$}\,0.9 & 49.2\,{\scriptsize$\pm$}\,1.4 & 49.9\,{\scriptsize$\pm$}\,1.8 & 51.2\,{\scriptsize$\pm$}\,3.9 \\
\addlinespace[1pt]
GPT-2 Large & Learned & 92.1\,{\scriptsize$\pm$}\,1.7 & 66.8\,{\scriptsize$\pm$}\,0.8 & 62.0\,{\scriptsize$\pm$}\,1.1 & 52.5\,{\scriptsize$\pm$}\,1.7 & 68.5\,{\scriptsize$\pm$}\,3.1 & \cellcolor{green!20}71.7\,{\scriptsize$\pm$}\,2.0 \\
 & Random & 51.0\,{\scriptsize$\pm$}\,1.7 & 52.7\,{\scriptsize$\pm$}\,1.4 & 52.8\,{\scriptsize$\pm$}\,3.0 & 50.8\,{\scriptsize$\pm$}\,3.1 & 48.1\,{\scriptsize$\pm$}\,0.5 & 50.2\,{\scriptsize$\pm$}\,2.1 \\
\addlinespace[1pt]
Mistral (7B) & Learned & 93.1\,{\scriptsize$\pm$}\,1.3 & 61.1\,{\scriptsize$\pm$}\,2.4 & 59.6\,{\scriptsize$\pm$}\,1.5 & 49.1\,{\scriptsize$\pm$}\,2.5 & 63.0\,{\scriptsize$\pm$}\,1.3 & \cellcolor{green!20}67.7\,{\scriptsize$\pm$}\,1.6 \\
 & Random & 50.0\,{\scriptsize$\pm$}\,0.0 & 46.9\,{\scriptsize$\pm$}\,2.1 & 51.0\,{\scriptsize$\pm$}\,1.3 & 49.7\,{\scriptsize$\pm$}\,1.3 & 49.5\,{\scriptsize$\pm$}\,2.3 & 51.2\,{\scriptsize$\pm$}\,2.3 \\
\addlinespace[1pt]
Muse-Glimmer (30B) & Learned & 89.9\,{\scriptsize$\pm$}\,3.5 & 64.5\,{\scriptsize$\pm$}\,1.9 & 61.2\,{\scriptsize$\pm$}\,0.5 & 48.3\,{\scriptsize$\pm$}\,0.6 & 71.1\,{\scriptsize$\pm$}\,0.8 & \cellcolor{green!20}74.2\,{\scriptsize$\pm$}\,2.2 \\
 & Random & 50.3\,{\scriptsize$\pm$}\,1.0 & 50.9\,{\scriptsize$\pm$}\,2.2 & 50.8\,{\scriptsize$\pm$}\,2.3 & 49.8\,{\scriptsize$\pm$}\,1.0 & 50.1\,{\scriptsize$\pm$}\,2.2 & 51.5\,{\scriptsize$\pm$}\,2.7 \\
\addlinespace[1pt]
Nemotron-3 Nano (30B-A3B) & Learned & 83.1\,{\scriptsize$\pm$}\,0.9 & 61.4\,{\scriptsize$\pm$}\,1.9 & 55.4\,{\scriptsize$\pm$}\,1.0 & 49.8\,{\scriptsize$\pm$}\,2.9 & 63.4\,{\scriptsize$\pm$}\,0.9 & \cellcolor{green!20}70.0\,{\scriptsize$\pm$}\,1.7 \\
 & Random & 50.3\,{\scriptsize$\pm$}\,0.5 & 52.9\,{\scriptsize$\pm$}\,3.1 & 51.3\,{\scriptsize$\pm$}\,0.5 & 49.4\,{\scriptsize$\pm$}\,1.1 & 48.1\,{\scriptsize$\pm$}\,1.4 & 47.5\,{\scriptsize$\pm$}\,3.7 \\
\addlinespace[1pt]
Qwen3.5 (0.8B) & Learned & 91.9\,{\scriptsize$\pm$}\,2.0 & 61.7\,{\scriptsize$\pm$}\,2.8 & 60.3\,{\scriptsize$\pm$}\,2.2 & 49.2\,{\scriptsize$\pm$}\,1.2 & 68.2\,{\scriptsize$\pm$}\,2.1 & \cellcolor{green!20}71.2\,{\scriptsize$\pm$}\,1.2 \\
 & Random & 50.6\,{\scriptsize$\pm$}\,1.1 & 48.3\,{\scriptsize$\pm$}\,0.8 & 51.4\,{\scriptsize$\pm$}\,8.3 & 48.1\,{\scriptsize$\pm$}\,1.7 & 49.5\,{\scriptsize$\pm$}\,3.3 & 53.2\,{\scriptsize$\pm$}\,2.7 \\
\midrule
\rowcolor{black!5}\multicolumn{8}{@{}l}{\textbf{Cue 4-back}} \\
Gemma 4 (31B) & Learned & 85.6\,{\scriptsize$\pm$}\,0.9 & \cellcolor{green!20}75.1\,{\scriptsize$\pm$}\,1.6 & 70.4\,{\scriptsize$\pm$}\,1.6 & 57.5\,{\scriptsize$\pm$}\,1.2 & 61.2\,{\scriptsize$\pm$}\,3.8 & 54.2\,{\scriptsize$\pm$}\,2.8 \\
 & Random & 51.2\,{\scriptsize$\pm$}\,1.1 & 49.7\,{\scriptsize$\pm$}\,0.8 & 52.1\,{\scriptsize$\pm$}\,0.9 & 52.1\,{\scriptsize$\pm$}\,2.3 & 50.8\,{\scriptsize$\pm$}\,1.5 & 50.6\,{\scriptsize$\pm$}\,0.8 \\
\addlinespace[1pt]
Gemma 2 (2B) & Learned & 54.9\,{\scriptsize$\pm$}\,1.5 & 61.2\,{\scriptsize$\pm$}\,3.9 & \cellcolor{green!20}68.6\,{\scriptsize$\pm$}\,1.4 & 60.5\,{\scriptsize$\pm$}\,1.2 & 59.7\,{\scriptsize$\pm$}\,1.3 & 50.0\,{\scriptsize$\pm$}\,1.7 \\
 & Random & 50.1\,{\scriptsize$\pm$}\,0.2 & 48.4\,{\scriptsize$\pm$}\,2.7 & 50.7\,{\scriptsize$\pm$}\,2.6 & 51.0\,{\scriptsize$\pm$}\,1.9 & 52.6\,{\scriptsize$\pm$}\,2.4 & 48.2\,{\scriptsize$\pm$}\,3.7 \\
\addlinespace[1pt]
GPT-2 Large & Learned & 86.9\,{\scriptsize$\pm$}\,4.5 & \cellcolor{green!20}79.9\,{\scriptsize$\pm$}\,3.4 & 74.0\,{\scriptsize$\pm$}\,2.6 & 62.9\,{\scriptsize$\pm$}\,1.9 & 65.7\,{\scriptsize$\pm$}\,2.5 & 54.5\,{\scriptsize$\pm$}\,1.1 \\
 & Random & 50.3\,{\scriptsize$\pm$}\,0.3 & 51.9\,{\scriptsize$\pm$}\,0.8 & 50.1\,{\scriptsize$\pm$}\,1.8 & 52.7\,{\scriptsize$\pm$}\,5.6 & 47.8\,{\scriptsize$\pm$}\,1.9 & 49.9\,{\scriptsize$\pm$}\,1.5 \\
\addlinespace[1pt]
Mistral (7B) & Learned & 91.0\,{\scriptsize$\pm$}\,1.1 & \cellcolor{green!20}72.2\,{\scriptsize$\pm$}\,1.7 & 65.9\,{\scriptsize$\pm$}\,1.3 & 61.7\,{\scriptsize$\pm$}\,1.6 & 61.9\,{\scriptsize$\pm$}\,0.8 & 54.2\,{\scriptsize$\pm$}\,1.7 \\
 & Random & 50.0\,{\scriptsize$\pm$}\,0.0 & 49.1\,{\scriptsize$\pm$}\,1.5 & 53.1\,{\scriptsize$\pm$}\,2.1 & 48.6\,{\scriptsize$\pm$}\,1.7 & 51.4\,{\scriptsize$\pm$}\,2.4 & 48.9\,{\scriptsize$\pm$}\,1.5 \\
\addlinespace[1pt]
Muse-Glimmer (30B) & Learned & 91.4\,{\scriptsize$\pm$}\,0.9 & \cellcolor{green!20}79.3\,{\scriptsize$\pm$}\,1.5 & 73.5\,{\scriptsize$\pm$}\,1.7 & 63.5\,{\scriptsize$\pm$}\,1.2 & 66.4\,{\scriptsize$\pm$}\,0.8 & 55.4\,{\scriptsize$\pm$}\,0.8 \\
 & Random & 52.7\,{\scriptsize$\pm$}\,3.4 & 48.3\,{\scriptsize$\pm$}\,1.4 & 52.0\,{\scriptsize$\pm$}\,3.1 & 51.2\,{\scriptsize$\pm$}\,2.4 & 50.6\,{\scriptsize$\pm$}\,2.1 & 48.0\,{\scriptsize$\pm$}\,1.0 \\
\addlinespace[1pt]
Nemotron-3 Nano (30B-A3B) & Learned & 87.6\,{\scriptsize$\pm$}\,0.8 & \cellcolor{green!20}78.6\,{\scriptsize$\pm$}\,1.2 & 74.8\,{\scriptsize$\pm$}\,0.8 & 58.6\,{\scriptsize$\pm$}\,1.5 & 63.7\,{\scriptsize$\pm$}\,3.1 & 54.9\,{\scriptsize$\pm$}\,2.6 \\
 & Random & 50.0\,{\scriptsize$\pm$}\,0.0 & 49.9\,{\scriptsize$\pm$}\,1.2 & 51.7\,{\scriptsize$\pm$}\,0.7 & 52.7\,{\scriptsize$\pm$}\,3.2 & 51.3\,{\scriptsize$\pm$}\,1.8 & 49.9\,{\scriptsize$\pm$}\,1.9 \\
\addlinespace[1pt]
Qwen3.5 (0.8B) & Learned & 85.6\,{\scriptsize$\pm$}\,0.6 & \cellcolor{green!20}78.2\,{\scriptsize$\pm$}\,1.9 & 72.7\,{\scriptsize$\pm$}\,1.3 & 57.2\,{\scriptsize$\pm$}\,1.1 & 66.5\,{\scriptsize$\pm$}\,3.6 & 55.2\,{\scriptsize$\pm$}\,1.5 \\
 & Random & 50.3\,{\scriptsize$\pm$}\,0.3 & 48.0\,{\scriptsize$\pm$}\,1.2 & 51.7\,{\scriptsize$\pm$}\,3.9 & 51.6\,{\scriptsize$\pm$}\,1.3 & 51.2\,{\scriptsize$\pm$}\,1.6 & 48.9\,{\scriptsize$\pm$}\,0.4 \\
\midrule
\rowcolor{black!5}\multicolumn{8}{@{}l}{\textbf{Cue 8-back}} \\
Gemma 4 (31B) & Learned & 72.9\,{\scriptsize$\pm$}\,3.4 & \cellcolor{green!20}62.8\,{\scriptsize$\pm$}\,1.3 & 52.7\,{\scriptsize$\pm$}\,2.6 & 54.7\,{\scriptsize$\pm$}\,2.1 & 53.0\,{\scriptsize$\pm$}\,0.7 & 56.8\,{\scriptsize$\pm$}\,2.2 \\
 & Random & 50.4\,{\scriptsize$\pm$}\,0.3 & 53.4\,{\scriptsize$\pm$}\,0.8 & 52.1\,{\scriptsize$\pm$}\,1.2 & 50.5\,{\scriptsize$\pm$}\,0.8 & 52.3\,{\scriptsize$\pm$}\,1.1 & 50.8\,{\scriptsize$\pm$}\,0.8 \\
\addlinespace[1pt]
Gemma 2 (2B) & Learned & 53.4\,{\scriptsize$\pm$}\,1.4 & 52.5\,{\scriptsize$\pm$}\,0.9 & 51.2\,{\scriptsize$\pm$}\,1.0 & 51.5\,{\scriptsize$\pm$}\,3.4 & 52.7\,{\scriptsize$\pm$}\,2.0 & \cellcolor{green!20}54.6\,{\scriptsize$\pm$}\,3.0 \\
 & Random & 50.1\,{\scriptsize$\pm$}\,0.1 & 53.0\,{\scriptsize$\pm$}\,0.6 & 50.6\,{\scriptsize$\pm$}\,1.5 & 49.0\,{\scriptsize$\pm$}\,0.7 & 51.9\,{\scriptsize$\pm$}\,1.0 & 49.7\,{\scriptsize$\pm$}\,1.0 \\
\addlinespace[1pt]
GPT-2 Large & Learned & 70.0\,{\scriptsize$\pm$}\,1.0 & \cellcolor{green!20}59.2\,{\scriptsize$\pm$}\,1.8 & 53.3\,{\scriptsize$\pm$}\,0.6 & 52.9\,{\scriptsize$\pm$}\,1.1 & 54.0\,{\scriptsize$\pm$}\,0.6 & 52.5\,{\scriptsize$\pm$}\,0.9 \\
 & Random & 50.2\,{\scriptsize$\pm$}\,1.0 & 50.3\,{\scriptsize$\pm$}\,2.0 & 52.3\,{\scriptsize$\pm$}\,1.8 & 51.4\,{\scriptsize$\pm$}\,2.3 & 52.3\,{\scriptsize$\pm$}\,3.2 & 50.8\,{\scriptsize$\pm$}\,1.3 \\
\addlinespace[1pt]
Mistral (7B) & Learned & 70.1\,{\scriptsize$\pm$}\,0.6 & \cellcolor{green!20}60.5\,{\scriptsize$\pm$}\,1.6 & 54.4\,{\scriptsize$\pm$}\,1.6 & 53.2\,{\scriptsize$\pm$}\,1.9 & 54.8\,{\scriptsize$\pm$}\,0.9 & 52.3\,{\scriptsize$\pm$}\,2.1 \\
 & Random & 50.0\,{\scriptsize$\pm$}\,0.0 & 52.1\,{\scriptsize$\pm$}\,0.6 & 53.2\,{\scriptsize$\pm$}\,0.4 & 49.8\,{\scriptsize$\pm$}\,1.4 & 51.6\,{\scriptsize$\pm$}\,0.7 & 52.5\,{\scriptsize$\pm$}\,0.4 \\
\addlinespace[1pt]
Muse-Glimmer (30B) & Learned & 72.5\,{\scriptsize$\pm$}\,2.3 & \cellcolor{green!20}60.8\,{\scriptsize$\pm$}\,0.9 & 54.8\,{\scriptsize$\pm$}\,0.7 & 54.6\,{\scriptsize$\pm$}\,2.8 & 52.7\,{\scriptsize$\pm$}\,0.7 & 55.2\,{\scriptsize$\pm$}\,0.9 \\
 & Random & 49.9\,{\scriptsize$\pm$}\,0.6 & 52.4\,{\scriptsize$\pm$}\,1.2 & 53.3\,{\scriptsize$\pm$}\,0.8 & 50.1\,{\scriptsize$\pm$}\,0.1 & 53.2\,{\scriptsize$\pm$}\,1.0 & 53.5\,{\scriptsize$\pm$}\,1.3 \\
\addlinespace[1pt]
Nemotron-3 Nano (30B-A3B) & Learned & 69.8\,{\scriptsize$\pm$}\,2.8 & \cellcolor{green!20}61.6\,{\scriptsize$\pm$}\,1.5 & 52.1\,{\scriptsize$\pm$}\,0.4 & 55.0\,{\scriptsize$\pm$}\,1.8 & 56.5\,{\scriptsize$\pm$}\,1.6 & 56.2\,{\scriptsize$\pm$}\,0.6 \\
 & Random & 50.0\,{\scriptsize$\pm$}\,0.0 & 52.1\,{\scriptsize$\pm$}\,0.8 & 50.2\,{\scriptsize$\pm$}\,0.7 & 49.4\,{\scriptsize$\pm$}\,0.9 & 51.9\,{\scriptsize$\pm$}\,1.8 & 51.9\,{\scriptsize$\pm$}\,1.3 \\
\addlinespace[1pt]
Qwen3.5 (0.8B) & Learned & 71.1\,{\scriptsize$\pm$}\,0.7 & \cellcolor{green!20}64.9\,{\scriptsize$\pm$}\,1.0 & 52.9\,{\scriptsize$\pm$}\,2.3 & 53.2\,{\scriptsize$\pm$}\,2.8 & 55.0\,{\scriptsize$\pm$}\,0.3 & 54.8\,{\scriptsize$\pm$}\,1.4 \\
 & Random & 49.9\,{\scriptsize$\pm$}\,0.2 & 52.7\,{\scriptsize$\pm$}\,2.1 & 51.0\,{\scriptsize$\pm$}\,1.8 & 49.8\,{\scriptsize$\pm$}\,0.8 & 50.4\,{\scriptsize$\pm$}\,2.0 & 50.9\,{\scriptsize$\pm$}\,0.5 \\
\bottomrule
\end{tabular*}
\caption{\textbf{Contextualization accuracy across models and frequency bands.} Values are test accuracy (\%), macro-averaged over 18 ambiguous target words within each seed, then reported as mean $\pm$ sample standard deviation over three probe-initialization seeds. All models use the same 128-token dataset. Learned denotes final-layer model representations; Random denotes RMS-matched fixed random token vectors. Chance accuracy is 50\%. Green highlights the highest displayed mean among isolated bands for each learned model and cue offset.}
\label{tab:app_analysis_contextualization_all_models}
\end{table*}

 \textbf{Additional results.} In the main text, we focus on Gemma 4 31B. Table~\ref{tab:app_analysis_contextualization_all_models} reports contextualization results for additional language models. The 80--100\% band
  achieves the highest isolated-band accuracy for every model when the cue is one token away. At distances of four and eight tokens, the 0--20\% band performs best for most models. Random-vector controls remain
  close to the 50\% chance level across bands and offsets. These patterns broadly extend the Gemma results to other architectures.

\newpage
\subsection{Other language tasks}
\label{app:freqs_tasks_2}

\begin{figure*}[t!]
    \centering
    \includegraphics[width=\linewidth]{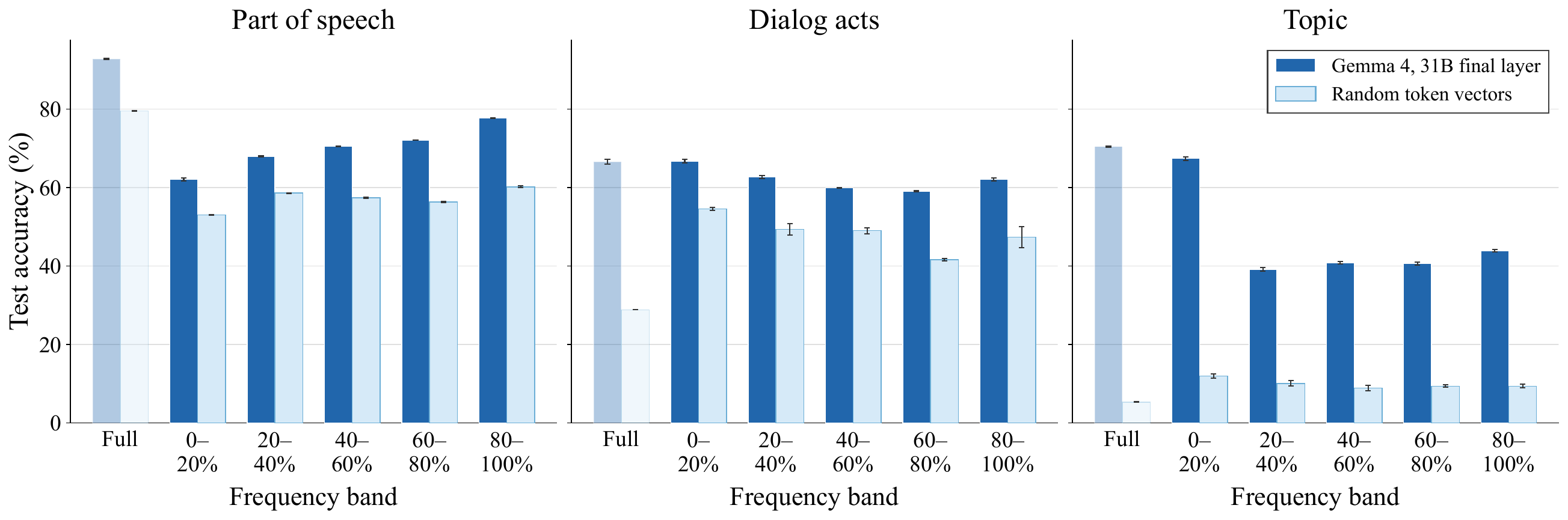}
    \caption{
  \textbf{Task accuracy across frequency bands.}
  Linear-probe accuracy for part-of-speech prediction, dialogue-act classification, and topic classification using Gemma 4 31B representations and RMS-matched
  random token vectors. We compare five equal FFT bands with unfiltered representations (Full).}
    \label{fig:app_analysis_gemma_other_tasks}
\end{figure*}

\begin{table*}[t!]
\centering
\small
\setlength{\tabcolsep}{5pt}
\renewcommand{\arraystretch}{1.12}
\begin{tabularx}{\textwidth}{@{}l*{8}{>{\centering\arraybackslash}X}@{}}
\toprule
& \multicolumn{4}{c}{Last layer} & \multicolumn{4}{c}{Average across layers} \\
\cmidrule(lr){2-5} \cmidrule(lr){6-9}
Configuration & ListOps & Sentiment & Retrieval & Topic
& ListOps & Sentiment & Retrieval & Topic \\
\midrule

\rowcolor{tabsection}
\multicolumn{9}{@{}l}{\textbf{Mistral 7B}} \\
Random Classifier & $10.0$ & $50.0$ & $50.0$ & $5.0$ & $10.0$ & $50.0$ & $50.0$ & $5.0$ \\
Full & $23.1\,{\scriptstyle 1.6}$ & $93.0\,{\scriptstyle 0.2}$ & $53.7\,{\scriptstyle 0.5}$ & $61.6\,{\scriptstyle 0.2}$ & $16.9\,{\scriptstyle 0.3}$ & $89.4\,{\scriptstyle 0.1}$ & $55.1\,{\scriptstyle 0.1}$ & $48.8\,{\scriptstyle 0.1}$ \\
High Frequencies & $31.6\,{\scriptstyle 0.6}$ & $87.8\,{\scriptstyle 0.1}$ & $50.6\,{\scriptstyle 0.3}$ & $33.3\,{\scriptstyle 0.3}$ & $\mathbf{31.8\,{\scriptstyle 0.0}}$ & $81.2\,{\scriptstyle 0.1}$ & $50.9\,{\scriptstyle 0.1}$ & $22.2\,{\scriptstyle 0.1}$ \\
Low Frequencies & $\mathbf{33.5\,{\scriptstyle 0.4}}$ & $\mathbf{91.1\,{\scriptstyle 0.3}}$ & $\mathbf{52.8\,{\scriptstyle 0.6}}$ & $\mathbf{62.8\,{\scriptstyle 0.3}}$ & $31.4\,{\scriptstyle 0.1}$ & $\mathbf{87.1\,{\scriptstyle 0.1}}$ & $\mathbf{54.2\,{\scriptstyle 0.1}}$ & $\mathbf{50.8\,{\scriptstyle 0.0}}$ \\

\addlinespace[3pt]
\rowcolor{tabsection}
\multicolumn{9}{@{}l}{\textbf{Gemma 2 2B}} \\
Random Classifier & $10.0$ & $50.0$ & $50.0$ & $5.0$ & $10.0$ & $50.0$ & $50.0$ & $5.0$ \\
Full & $19.2\,{\scriptstyle 0.5}$ & $84.4\,{\scriptstyle 0.4}$ & $51.4\,{\scriptstyle 0.4}$ & $47.6\,{\scriptstyle 0.2}$ & $15.1\,{\scriptstyle 0.1}$ & $81.1\,{\scriptstyle 0.1}$ & $51.0\,{\scriptstyle 0.1}$ & $30.0\,{\scriptstyle 0.1}$ \\
High Frequencies & $30.9\,{\scriptstyle 0.9}$ & $73.9\,{\scriptstyle 0.4}$ & $50.4\,{\scriptstyle 0.8}$ & $27.4\,{\scriptstyle 0.3}$ & $\mathbf{31.8\,{\scriptstyle 0.3}}$ & $67.2\,{\scriptstyle 0.0}$ & $50.4\,{\scriptstyle 0.6}$ & $15.0\,{\scriptstyle 0.0}$ \\
Low Frequencies & $\mathbf{31.6\,{\scriptstyle 0.2}}$ & $\mathbf{82.6\,{\scriptstyle 0.2}}$ & $\mathbf{51.8\,{\scriptstyle 0.6}}$ & $\mathbf{49.2\,{\scriptstyle 0.8}}$ & $31.3\,{\scriptstyle 0.1}$ & $\mathbf{77.9\,{\scriptstyle 0.1}}$ & $\mathbf{50.9\,{\scriptstyle 0.3}}$ & $\mathbf{34.1\,{\scriptstyle 0.0}}$ \\

\addlinespace[3pt]
\rowcolor{tabsection}
\multicolumn{9}{@{}l}{\textbf{GPT-2 Large}} \\
Random Classifier & $10.0$ & $50.0$ & $50.0$ & $5.0$ & $10.0$ & $50.0$ & $50.0$ & $5.0$ \\
Full & $30.1\,{\scriptstyle 1.2}$ & $92.0\,{\scriptstyle 0.1}$ & $52.1\,{\scriptstyle 0.5}$ & $54.2\,{\scriptstyle 0.2}$ & $17.8\,{\scriptstyle 0.3}$ & $84.5\,{\scriptstyle 0.1}$ & $51.0\,{\scriptstyle 0.2}$ & $38.9\,{\scriptstyle 0.2}$ \\
High Frequencies & $31.8\,{\scriptstyle 0.8}$ & $83.8\,{\scriptstyle 0.1}$ & $50.6\,{\scriptstyle 0.4}$ & $26.9\,{\scriptstyle 0.5}$ & $32.7\,{\scriptstyle 0.7}$ & $72.7\,{\scriptstyle 0.3}$ & $50.6\,{\scriptstyle 0.5}$ & $16.5\,{\scriptstyle 0.1}$ \\
Low Frequencies & $\mathbf{34.6\,{\scriptstyle 0.9}}$ & $\mathbf{88.6\,{\scriptstyle 0.4}}$ & $\mathbf{51.1\,{\scriptstyle 0.4}}$ & $\mathbf{58.4\,{\scriptstyle 0.4}}$ & $\mathbf{33.5\,{\scriptstyle 0.1}}$ & $\mathbf{81.7\,{\scriptstyle 0.2}}$ & $\mathbf{51.3\,{\scriptstyle 0.1}}$ & $\mathbf{43.4\,{\scriptstyle 0.0}}$ \\

\addlinespace[3pt]
\rowcolor{tabsection}
\multicolumn{9}{@{}l}{\textbf{GPT-2 Base}} \\
Random Classifier & $10.0$ & $50.0$ & $50.0$ & $5.0$ & $10.0$ & $50.0$ & $50.0$ & $5.0$ \\
Full & $26.3\,{\scriptstyle 0.3}$ & $86.6\,{\scriptstyle 0.1}$ & $51.7\,{\scriptstyle 0.4}$ & $51.9\,{\scriptstyle 0.1}$ & $15.6\,{\scriptstyle 0.3}$ & $78.8\,{\scriptstyle 0.2}$ & $50.2\,{\scriptstyle 0.4}$ & $31.8\,{\scriptstyle 0.1}$ \\
High Frequencies & $32.8\,{\scriptstyle 0.1}$ & $73.8\,{\scriptstyle 0.0}$ & $49.4\,{\scriptstyle 1.0}$ & $25.7\,{\scriptstyle 0.2}$ & $32.3\,{\scriptstyle 0.4}$ & $66.1\,{\scriptstyle 0.3}$ & $49.7\,{\scriptstyle 0.2}$ & $14.6\,{\scriptstyle 0.2}$ \\
Low Frequencies & $\mathbf{33.6\,{\scriptstyle 0.7}}$ & $\mathbf{84.1\,{\scriptstyle 0.4}}$ & $\mathbf{50.9\,{\scriptstyle 0.7}}$ & $\mathbf{54.6\,{\scriptstyle 0.1}}$ & $\mathbf{33.4\,{\scriptstyle 0.1}}$ & $\mathbf{76.4\,{\scriptstyle 0.1}}$ & $\mathbf{50.7\,{\scriptstyle 0.5}}$ & $\mathbf{36.5\,{\scriptstyle 0.1}}$ \\

\bottomrule
\end{tabularx}
\vspace{1mm}
\caption{
\textbf{Spectral probing results across different text models.}
We compare the full spectrum with isolated high- and low-frequency bands across four benchmarks, using the final layer and averaging across layers.
Bold indicates the better-performing frequency band.
}
\label{tab:app_analysis_low_freqs_benchmarks_all}
\end{table*}

We also consider language tasks following~\cite{tamkin2020language}: part-of-speech prediction, dialogue-act classification, and topic classification. Part-of-speech prediction assigns a grammatical tag to each word, probing word-level information. Dialogue-act classification identifies the communicative role of an utterance, such as a question or statement, probing sentence-level information. Topic classification predicts the subject of a document, probing broader
  semantic structure. We train separate linear classifiers on five isolated frequency bands of Gemma 4 31B representations and compare them with random token
  vectors.

  The results are in Figure~\ref{fig:app_analysis_gemma_other_tasks}. The highest-frequency band, 80--100\%, performs best on part-of-speech prediction, achieving 77.7\% accuracy. In contrast, the lowest-frequency band, 0--20\%,
  performs best on dialogue-act and topic classification, achieving 66.7\% and 67.4\%, respectively. This pattern is consistent with higher frequencies emphasizing
  local grammatical information and lower frequencies preserving information at the utterance and document levels. Random token vectors also support nontrivial
  performance, particularly on part-of-speech prediction, but learned representations outperform them across all three tasks and frequency bands.

In addition, we consider four benchmarks: \textit{Topic}, 20-way topic classification on 20 Newsgroups~\citep{lang1995newsweeder}; \textit{Text}, binary sentiment classification on IMDb~\citep{maas2011learning}; \textit{ListOps}, prediction of the result of a nested expression~\citep{nangia2018listops,tay2021long}; and \textit{Retrieval}, classification of whether two documents from 20 Newsgroups belong to the same topic~\citep{lang1995newsweeder}.

The results in Table~\ref{tab:app_analysis_low_freqs_benchmarks_all} show that low-frequency components outperform high-frequency components on three out of four benchmarks. {On ListOps, Full underperforms both bands because it uses only the final token, while low frequencies aggregate several neighboring tokens.} This suggests that low frequencies primarily encode global, sequence-level information. However, high-frequency components remain competitive, suggesting that they retain useful information rather than merely representing noise.

\begin{figure*}[t!]
\centering

\begin{minipage}[t]{0.495\linewidth}
    \vspace{0pt}
    \begin{minipage}[b][5cm][b]{\linewidth}
        \centering
        \includegraphics[
            width=\linewidth,
            height=4.8cm,
            keepaspectratio
        ]{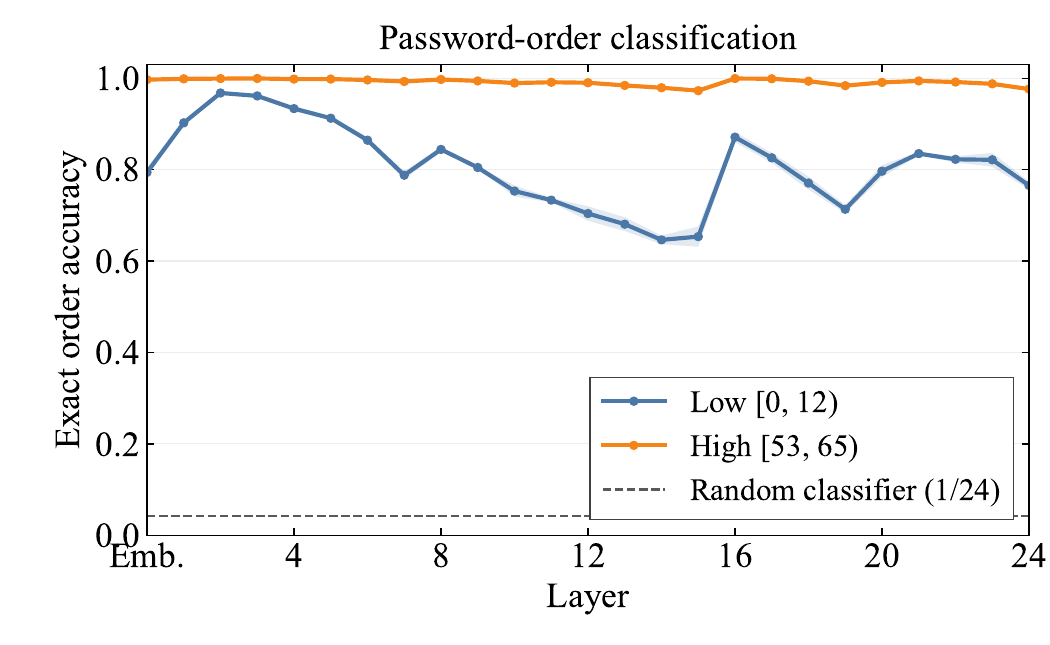}
    \end{minipage}

    \captionof{figure}{
    \textbf{Exact token-order prediction from low- and high-frequency Qwen representations.}
    High frequencies consistently encode token order more accurately across layers, achieving near-perfect performance, while low frequencies retain less position-specific information.
    }
    \label{fig:analysis_order_accuracy_by_layer}
\end{minipage}
\hfill
\begin{minipage}[t]{0.495\linewidth}
    \vspace{0pt}
    \begin{minipage}[c][5cm][c]{\linewidth}
        \centering
        \begingroup
        \color{black}
        \small
        \setlength{\tabcolsep}{5pt}
        \renewcommand{\arraystretch}{1.12}

        \resizebox{\linewidth}{!}{%
        \begin{tabular}{@{}lccc@{}}
        \toprule
        Representation & Low band & High band & High $-$ Low (pp) \\
        \midrule
        Qwen3.5, last layer
            & $76.3\,{\scriptstyle 0.5}$
            & $97.6\,{\scriptstyle 0.2}$
            & $+21.2\,{\scriptstyle 0.3}$ \\
        Raw input embeddings
            & $80.1\,{\scriptstyle 1.0}$
            & $99.7\,{\scriptstyle 0.1}$
            & $+19.6\,{\scriptstyle 1.0}$ \\
        Shuffled hidden states
            & $99.7\,{\scriptstyle 0.1}$
            & $99.6\,{\scriptstyle 0.2}$
            & $-0.1\,{\scriptstyle 0.3}$ \\
        Randomly initialized model
            & $99.6\,{\scriptstyle 0.2}$
            & $100.0\,{\scriptstyle 0.0}$
            & $+0.4\,{\scriptstyle 0.2}$ \\
        Random vectors, no model
            & $98.5\,{\scriptstyle 0.1}$
            & $100.0\,{\scriptstyle 0.0}$
            & $+1.5\,{\scriptstyle 0.1}$ \\
        \bottomrule
        \end{tabular}%
        }
        \endgroup
    \end{minipage}

    \captionof{table}{
    \textbf{Token-order probe accuracy (\%) for different representations.}
    The last column shows the difference between high and low bands in percentage points. Smaller numbers denote standard deviations.
    }
    \label{tab:order_controls}
\end{minipage}

\end{figure*}

Finally, we introduce a synthetic \textit{password-order} probe. Each input is a 128-token sequence containing four adjacent marker tokens---\textit{red}, \textit{blue}, \textit{green}, and \textit{yellow}---at fixed positions. The prediction target is their ordering, yielding $4!=24$ balanced classes. For every random filler context, we generate all 24 permutations, consequently, all classes contain exactly the same tokens and differ only in their order. We extract representations from each frozen Qwen layer and retain either 12 low-frequency or 12 high-frequency Fourier bins. Then, an identical linear classifier is trained to predict the exact permutation. Since token identity and counts are identical across classes, successful classification requires recovering positional order. As shown in Figure~\ref{fig:analysis_order_accuracy_by_layer}, high-frequency components enable nearly perfect order prediction across all layers and consistently outperform low-frequency components.

\begingroup
\color{black}

High frequencies capture differences between neighboring tokens by construction, so their advantage in positional information might follow from the definition of the Fourier filter alone. To separate this effect from the learned representation, we use the same password-order probe. We compare five representations of the same sequences, namely, the last hidden layer of the trained Qwen3.5-0.8B, its raw input embeddings, its last hidden layer with token positions shuffled by a fixed random permutation, the last hidden layer of a randomly initialized model with the same architecture, and i.i.d.\ random vectors assigned to each token without any model.

Table~\ref{tab:order_controls} shows that high frequencies preserve the order for all representations. However, the advantage of high over low frequencies appears only for representations learned from language (the trained model and its raw input embeddings). Interestingly, it largely disappears for shuffled, randomly initialized, and random representations, where low frequencies also successfully recover the order.

Language models learn that tokens used in similar contexts have similar representations. For example, the four color markers in our probe have an average cosine similarity of $0.49$ in the trained embeddings, compared to $0.02$ for random vectors. Low frequencies average neighboring tokens, so when similar tokens stand next to each other, swapping them barely changes the average and their order is lost. That is why learned representations show the worst performance in the low band. In contrast, random vectors and the randomly initialized model assign nearly orthogonal vectors to the markers, so swapping them substantially changes the low-frequency components. High frequencies capture the differences between neighboring tokens and therefore distinguish the order in all cases.

Therefore, the advantage of high frequencies in positional information has two sources. The first is the Fourier transform itself, since high frequencies capture differences between neighboring tokens and thus retain local order for any representation. This is not an artifact, but the expected behavior of high frequencies. The second is a learned language feature, namely the similarity between related tokens, which makes low frequencies lose the order of adjacent similar tokens. It is the combination of both that makes high frequencies essential for positional information in language representations and explains the gap between low and high frequencies.
\endgroup

\subsection{Next-token Prediction and Reconstruction tasks}
\label{app:freqs_tasks_3}

\begin{table*}[!tp]
\centering
\footnotesize
\setlength{\tabcolsep}{4pt}
\renewcommand{\arraystretch}{1.18}
\begin{tabular*}{\linewidth}{@{\extracolsep{\fill}}lrrrrrr@{}}
\toprule
Model & Full & \multicolumn{5}{c}{Five equal frequency bands} \\ 
\cmidrule(lr){3-7}
 & & 0--20\% & 20--40\% & 40--60\% & 60--80\% & 80--100\% \\ 
\midrule
Gemma 4 (31B) & 50.7 & 21.7 & 30.2 & 30.0 & 27.9 & \cellcolor{green!20}30.9 \\
Gemma 2 (2B) & 46.9 & 14.6 & 8.2 & 10.2 & 13.8 & \cellcolor{green!20}15.7 \\
GPT-2 Large & 39.5 & 11.2 & 6.8 & 8.8 & 10.8 & \cellcolor{green!20}11.3 \\
Mistral (7B) & 48.9 & 10.2 & 15.3 & 15.1 & 15.1 & \cellcolor{green!20}16.0 \\
Muse-Glimmer (30B) & 48.0 & 13.8 & 13.2 & \cellcolor{green!20}27.9 & 25.7 & 25.4 \\
Nemotron-3 Nano (30B-A3B) & 47.5 & 11.6 & \cellcolor{green!20}12.4 & 10.2 & 8.3 & 7.8 \\
Qwen3.5 (0.8B) & 41.1 & \cellcolor{green!20}9.7 & 4.4 & 6.6 & 7.9 & 9.2 \\
\bottomrule
\end{tabular*}
\caption{\textbf{Mean next-token prediction accuracy across models and frequency bands.} Values are top-1 accuracies (\%), averaged over context lengths $L\in\{16,32,64,128,256,512\}$, with 256 packed FineWeb sequences per length. We compare five isolated equal-width FFT bands with full-spectrum representations (Full). Isolated-band states are RMS-matched before applying the frozen language-model head. Green highlights the highest displayed mean among isolated bands for each model.}
\label{tab:app_next_token_five_bands_all_models}
\end{table*}

\textbf{Next-token prediction.} We evaluate frozen language models on 256 packed FineWeb streams using context lengths $L\in[16,32,64,128,256,512]$. For each context, we extract final-layer hidden states and apply
  the FFT along the token dimension. We divide the spectrum into five equal-width bands and reconstruct each band separately using the inverse FFT. The reconstructed vector at the final position
  is rescaled to match the RMS of the original final state and passed through the frozen language-model head. Accuracy is measured against the actual held-out next token. Full denotes prediction from the
  unfiltered representation.

  Table~\ref{tab:app_next_token_five_bands_all_models} summarizes the five-band results, averaged over context lengths. The 80--100\% band achieves the highest mean isolated-band accuracy for Gemma 4, Gemma 2, GPT-2
  Large, and Mistral. Muse-Glimmer performs best with the 40--60\% band, Nemotron with 20--40\%, and Qwen3.5 with 0--20\%. Thus, high-frequency components retain useful information for next-token prediction across
  several architectures.

\begin{table*}[!tp]
\centering
\footnotesize
\setlength{\tabcolsep}{4pt}
\renewcommand{\arraystretch}{1.18}
\begin{tabular*}{\linewidth}{@{\extracolsep{\fill}}lrrrrrr@{}}
\toprule
Model & Full & \multicolumn{5}{c}{Five equal frequency bands} \\
\cmidrule(lr){3-7}
 & & 0--20\% & 20--40\% & 40--60\% & 60--80\% & 80--100\% \\
\midrule
Gemma 4 (31B) & 100.0 & 24.0 & 47.2 & 46.4 & 45.6 & \cellcolor{green!20}49.7 \\
Gemma 2 (2B) & 100.0 & 21.6 & 23.8 & 24.4 & 26.2 & \cellcolor{green!20}27.7 \\
GPT-2 Large & 100.0 & \cellcolor{green!20}19.7 & 16.8 & 18.0 & 18.5 & 19.5 \\
Mistral (7B) & 100.0 & 14.9 & \cellcolor{green!20}28.5 & 26.8 & 26.6 & 28.3 \\
Muse-Glimmer (30B) & 100.0 & 21.8 & 47.3 & 47.5 & 46.0 & \cellcolor{green!20}49.0 \\
Nemotron-3 Nano (30B-A3B) & 100.0 & 15.8 & \cellcolor{green!20}16.7 & 14.9 & 15.5 & 15.4 \\
Qwen3.5 (0.8B) & 100.0 & \cellcolor{green!20}16.1 & 11.7 & 11.4 & 13.6 & 14.4 \\
\bottomrule
\end{tabular*}
\caption{\textbf{Relative text-decoding accuracy across models and frequency bands.} Values are zero-normalized accuracies (\%) relative to full-spectrum decoding (Full = 100\%). Each model is evaluated on 512 sequences of 256 positions. A single FFT filters the complete final-layer hidden-state sequence, and the frozen language-model head decodes every position after RMS matching. Accuracy is measured against the original sequence shifted by one token. Green highlights the highest displayed relative accuracy among isolated bands for each model.}
\label{tab:app_reconstruction_accuracy_all_models}
\vspace{0.25em}
\end{table*}

\textbf{Reconstruction task.} We treat the frozen language-model head as a decoder of the complete hidden-state sequence. For each model, we evaluate 512 packed FineWeb streams, decoding 256 positions per
  stream. We extract final-layer representations and apply a single FFT across the entire sequence. Each of five equal-width frequency bands is isolated and transformed back using the inverse FFT. The
  reconstructed vectors are RMS-matched to their original counterparts and decoded at every position using the frozen model head. Accuracy is measured against the original tokens shifted by one position. We
  subtract the accuracy obtained from zero hidden states and normalize by the corresponding full-spectrum improvement, making Full equal to 100\%.

  Table~\ref{tab:app_reconstruction_accuracy_all_models} reports the resulting relative accuracies. The 80--100\% band performs best for Gemma 4, Gemma 2, and Muse-Glimmer, retaining 49.7\%, 27.7\%, and 49.0\% of full-
  spectrum accuracy above the zero baseline, respectively. Mistral and Nemotron achieve their highest mean values with the 20--40\% band, while GPT-2 Large and Qwen3.5 favor 0--20\%. For GPT-2 Large and Mistral,
  the highest-frequency band nearly matches the best-performing band. These results show that high frequencies can retain substantial decoding information.

  \begin{figure*}[t]
    \centering
    \begin{subfigure}[t]{0.495\linewidth}
        \centering
        \includegraphics[width=\linewidth]{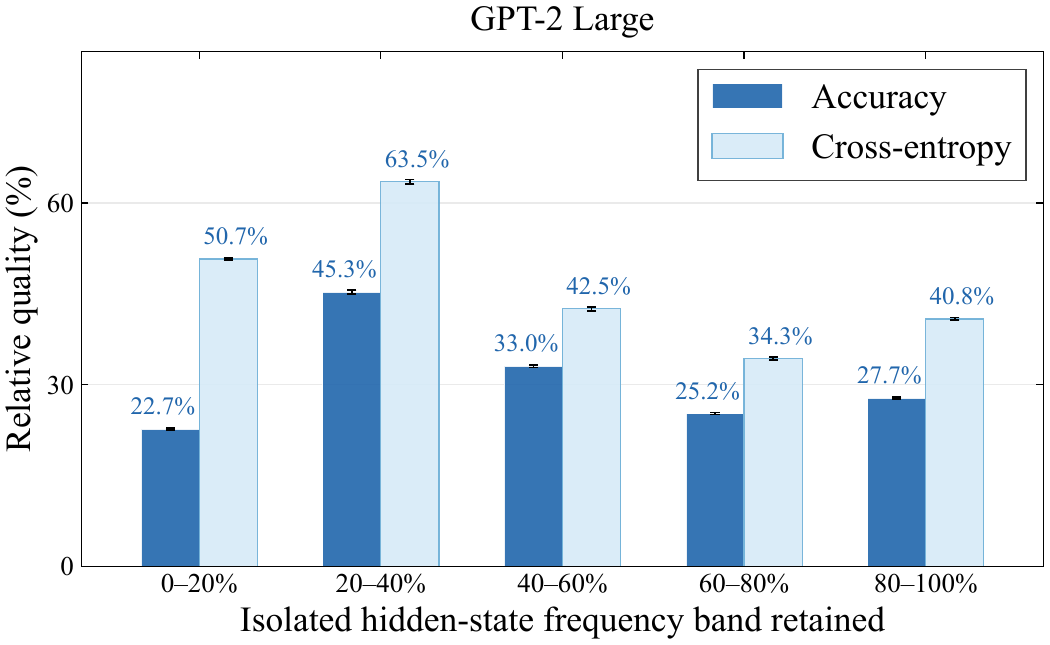}
        \caption{}
        \label{fig:spectrum_a}
    \end{subfigure}
    \hfill
    \begin{subfigure}[t]{0.495\linewidth}
        \centering
        \includegraphics[width=\linewidth]{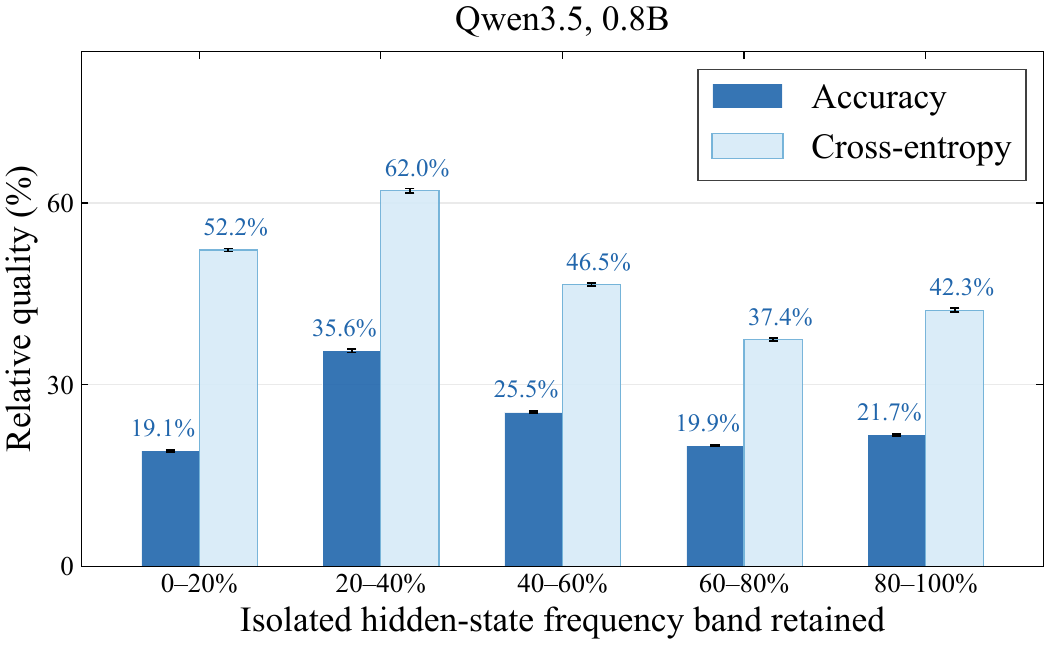}
        \caption{}
        \label{fig:spectrum_b}
    \end{subfigure}

    \caption{
  \textbf{Relative reconstruction quality.}
  We evaluate five isolated, RMS-matched FFT bands for GPT-2 Large (left) and Qwen3.5 0.8B (right). We report accuracy and cross-entropy against the original tokens, zero-normalized relative to full-spectrum decoding.
  }
    \label{fig:app_analysis_elf_decoder}
\end{figure*}

\begin{figure*}[t]
    \centering
    \begin{subfigure}[t]{0.495\linewidth}
        \centering
        \includegraphics[width=\linewidth]{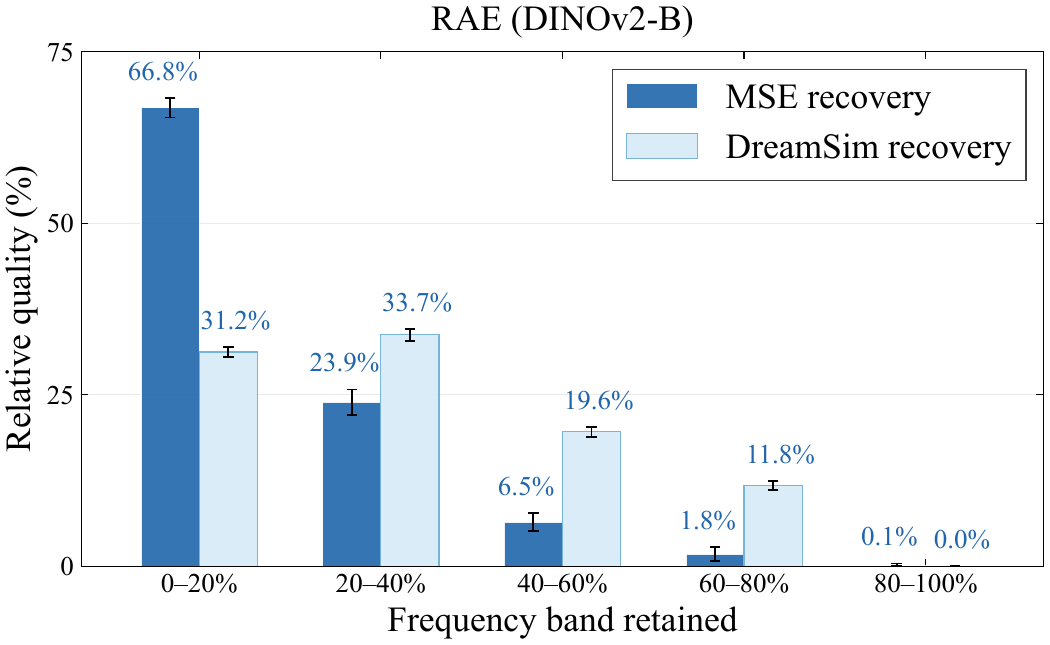}
        \caption{}
        \label{fig:spectrum_a}
    \end{subfigure}
    \hfill
    \begin{subfigure}[t]{0.495\linewidth}
        \centering
        \includegraphics[width=\linewidth]{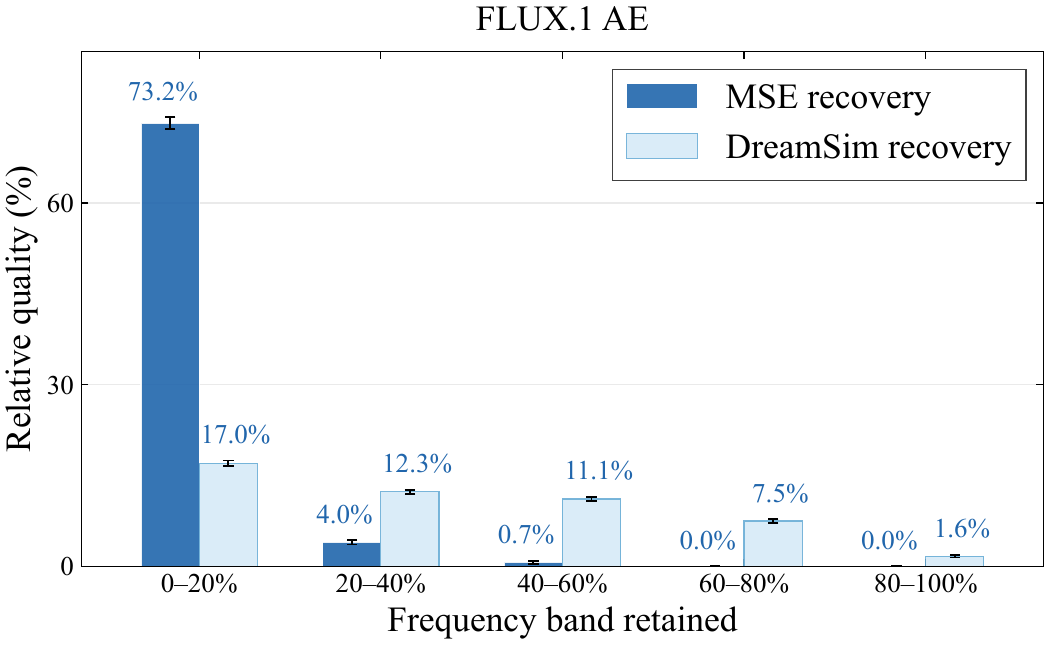}
        \caption{}
        \label{fig:spectrum_b}
    \end{subfigure}

    \caption{
  \textbf{Relative reconstruction quality across frequency bands for RAE and FLUX.}
  We decode isolated frequency bands and compare the outputs with the original images. We measure relative MSE and DreamSim with full-spectrum quality set to
  100\%.
  }
    \label{fig:app_analysis_rae_flux_recon}
\end{figure*}

In particular, the LLM representations and the output head are jointly trained for next-token prediction, so decoding is evaluated against a shifted sequence. This differs from the reconstruction objective of a VAE. For a closer comparison, we also use ELF decoders trained to reconstruct each token at its original position from the encoder representations.

Figure~\ref{fig:app_analysis_elf_decoder} shows the results for GPT-2 Large and Qwen3.5 0.8B. We encode 1,024-token OpenWebText sequences and isolate five equal-width
  frequency bands along the sequence dimension. After the inverse FFT, each band is rescaled using a fixed RMS-matching factor calibrated on 256 training sequences. We keep all encoder and decoder weights fixed
  and decode each band in a single forward pass. We evaluate
  accuracy and cross-entropy against the original tokens, using zero-normalized quality relative to full-spectrum decoding. The qualitative conclusion remains consistent: high-frequency components retain a larger
 fraction of the reconstruction quality in text than in images.

  For images, we consider only SD-VAE in the main text. Here, we also analyze the RAE autoencoder~\citep{zheng2026diffusion} and FLUX-AE~\citep{flux2024}. The former uses a Transformer architecture, making it closer to our text setup, where a Transformer is also used as the encoder. The results in Figure~\ref{fig:app_analysis_rae_flux_recon} show the same trend: high-frequency components alone lead to poor reconstruction of the original images.

\section{Experiments}
\label{app:exps}

\begin{table*}[t!]
\centering
\scriptsize
\addtolength{\tabcolsep}{-0.1pt}
\renewcommand{\arraystretch}{1.20}

\begin{tabular}{@{}lccccccc|cccc@{}}
\toprule
& Max. & Training & Val / test & & Training
& \multicolumn{2}{c}{Baseline}
& \multicolumn{3}{c}{FFT Delay} & Time \\
\cmidrule(lr){7-8}
\cmidrule(lr){9-11}
Task & length & examples & examples & Epochs & iterations
& $\mu_{\mathrm{train}}$ & $s_{\mathrm{infer}}$
& $\mu_{\mathrm{train}}$ & $t^*$ & $s_{\mathrm{infer}}$ & (h) \\
\midrule

\rowcolor{tabsection}
\multicolumn{12}{@{}l}{\textbf{GPT-2}} \\
L0-Trace & $864$ & 100,000 & 512 / 2,000 & $103$ & 20,085 & $-2.00$ & $2$ & $-2.00$ & $0.10$ & $8$ & $3.9$ \\
xLAM & $944$ & 58,218 & 627 / 560 & $176$ & 19,888 & $-1.50$ & $32$ & $-1.50$ & $0.10$ & $16$ & $4.3$ \\
Sudoku & $196$ & 8,819,606 & 2,000 / 2,000 & $2$ & 34,450 & $-3.00$ & $2$ & $-3.00$ & $0.01$ & $1$ & $2.0$ \\
WikiSQL & $144$ & 56,027 & 2,000 / 2,000 & $300$ & 32,700 & $-1.75$ & $8$ & $-1.50$ & $0.03$ & $8$ & $1.6$ \\
GSM8K & $512$ & 11.78M & 512 / 1,319 & $20$ & 460,120 & $-1.75$ & $48$ & $-1.75$ & $0.15$ & $48$ & $32$ \\
\addlinespace[1mm]
\rowcolor{tabsection}
\multicolumn{12}{@{}l}{\textbf{T5}} \\
Sudoku & $256$ & 8,819,606 & 2,000 / 2,000 & $2$ & 34,450 & $-2.25$ & $2$ & $-2.25$ & $0.02$ & $16$ & $2.1$ \\
WikiSQL & $192$ & 45,471 & 2,000 / 2,000 & $227$ & 19,976 & $-1.50$ & $32$ & $-1.75$ & $0.04$ & $4$ & $1.1$ \\
\addlinespace[1mm]
\rowcolor{tabsection}
\multicolumn{12}{@{}l}{\textbf{Qwen3.5}} \\
L0-Trace & $784$ & 100,000 & 512 / 2,000 & $103$ & 20,085 & $-2.50$ & $16$ & $-2.50$ & $0.12$ & $16$ & $5.5$ \\
xLAM & $912$ & 58,230 & 627 / 560 & $176$ & 19,888 & $-1.75$ & $32$ & $-1.50$ & $0.08$ & $32$ & $6.2$ \\
Sudoku & $340$ & 8,819,606 & 2,000 / 2,000 & $2$ & 34,450 & $-3.00$ & $16$ & $-3.00$ & $0.04$ & $8$ & $5.4$ \\
WikiSQL & $160$ & 55,889 & 2,000 / 2,000 & $300$ & 32,700 & $-1.50$ & $16$ & $-1.50$ & $0.03$ & $16$ & $3.8$ \\
GSM8K & $448$ & 11.78M & 512 / 1,319 & $15$ & 345,195 & $-1.75$ & $64$ & $-1.75$ & $0.10$ & $48$ & $\approx 71$ \\

\bottomrule
\end{tabular}

\caption{
\textbf{Training recipe and selected hyperparameters for ELF-B.}
We report the settings for Table~\ref{tab:best_fft_4_32_steps} and the primary single-level GSM8K comparisons in Table~\ref{tab:app_fft_elf_gsm}.
We sample the logit of the training timestep from a normal distribution with mean $\mu_{\mathrm{train}}$ and standard deviation $0.8$.
The FFT threshold is $t^*$. We reuse the SD3 shift $s_{\mathrm{infer}}$ across generation budgets for each checkpoint.
Time estimates are for $8{\times}$ H100 GPUs.
}
\label{tab:app_hyperparameters}
\end{table*}

\textbf{Training details.} ELF-B and ELF-M~\citep{hu2026elf} use 12 and 24 Transformer blocks with hidden sizes 768 and 1,056, respectively. Trainable parameter counts depend on the encoder, bottleneck width, and output head. At width 128, ELF-B has 127.8M trainable parameters with GPT-2 Base, 104.6M with T5-small, and 90.5M with Qwen3.5. We freeze the text encoder and, for Qwen3.5, reuse its frozen vocabulary projection.

We standardize the encoder's final hidden states using statistics estimated on the training data for each task. GPT-2 Base uses per-channel statistics. We estimate them separately at the first position, using the scale from later positions for channels with near-zero variance there. T5-small and Qwen3.5 each use a single mean and standard deviation shared across channels and positions.

For GPT-2, T5 and Qwen3.5, we first tune the baseline training-time schedule and then evaluate FFT Delay around the best-performing region. The standard deviation of the logit-normal training schedule is fixed to $0.8$, while its mean is selected on validation data. For FFT Delay, we additionally tune the delay threshold $t^*$. At inference, we sweep the number of generation steps and the SD3 schedule shift, as well as the CFG scale for conditional tasks. Baseline and FFT Delay configurations are selected independently
using the task-specific validation metric.  We provide the training and inference configurations in Table~\ref{tab:app_hyperparameters}.

Figure~\ref{fig:exps_gsm_accuracy_sweeps} is an exploratory test-set sweep. For each method, we use one GPT-2 Base checkpoint and two Qwen3.5 checkpoints. FFT Delay uses $t^*=0.15$ for GPT-2 Base and $t^*=0.10$ for Qwen3.5. We average accuracy over five sampling seeds per checkpoint and across checkpoints before selecting the highest mean for each point. We sweep SD3 shifts $4,8,\ldots,32$ at CFG 1.8 for 8, 16, 32, and 64 steps. At 16 steps we also evaluate CFG 2.0 and 2.2 at each shift. The right panel shows shifts through 28.

At a fixed step budget and CFG setting, FFT Delay and the baseline use the same number of denoiser evaluations. FFT Delay moves the nearest interior grid point to $t^*$, preserving both endpoints and the number of intervals. The grid points can also differ because the two models may use different SD3 shifts.

\begin{table}[t!]
\centering
\footnotesize
\setlength{\tabcolsep}{2.7pt}
\renewcommand{\arraystretch}{0.96}
\begin{tabular*}{\linewidth}{@{\extracolsep{\fill}}lcccrrrrr@{}}
\toprule
& & & & \multicolumn{5}{c}{Generation steps} \\
\cmidrule(lr){5-9}
Method & \(d\) & \(t^*\) & \(s\) & 4 & 8 & 16 & 32 & 64 \\
\midrule
\rowcolor{tabsection}\multicolumn{9}{@{}l}{\textbf{ELF-B, GPT-2}} \\
Baseline & 128 & -- & 48 & \(7.5\,{\scriptscriptstyle\pm}\,0.5\) & \(15.5\,{\scriptscriptstyle\pm}\,0.7\) & \(24.8\,{\scriptscriptstyle\pm}\,0.8\) & \(30.2\,{\scriptscriptstyle\pm}\,1.6\) & \(33.1\,{\scriptscriptstyle\pm}\,1.7\) \\
Baseline & 384 & -- & 64 & \(6.8\,{\scriptscriptstyle\pm}\,0.2\) & \(14.6\,{\scriptscriptstyle\pm}\,0.6\) & \(24.3\,{\scriptscriptstyle\pm}\,0.4\) & \(30.4\,{\scriptscriptstyle\pm}\,0.6\) & \(32.6\,{\scriptscriptstyle\pm}\,0.5\) \\
Baseline & 768 & -- & 48 & \(6.7\,{\scriptscriptstyle\pm}\,0.5\) & \(14.4\,{\scriptscriptstyle\pm}\,0.8\) & \(22.3\,{\scriptscriptstyle\pm}\,0.6\) & \(27.4\,{\scriptscriptstyle\pm}\,0.8\) & \(29.7\,{\scriptscriptstyle\pm}\,0.8\) \\
Two-stage sampler & 128 & -- & 48 & -- & -- & -- & \(29.8\,{\scriptscriptstyle\pm}\,1.0\) & -- \\
HF-weighted loss & 128 & -- & 48 & \cellcolor{green!20}\(8.5\,{\scriptscriptstyle\pm}\,0.5\) & \(16.9\,{\scriptscriptstyle\pm}\,0.8\) & \(25.2\,{\scriptscriptstyle\pm}\,1.4\) & \(30.2\,{\scriptscriptstyle\pm}\,1.2\) & \(33.1\,{\scriptscriptstyle\pm}\,0.7\) \\
Two-level Haar & 128 & .06/.15 & 8 & \(7.9\,{\scriptscriptstyle\pm}\,0.5\) & \(18.0\,{\scriptscriptstyle\pm}\,0.8\) & \(27.9\,{\scriptscriptstyle\pm}\,0.4\) & \(35.3\,{\scriptscriptstyle\pm}\,0.7\) & \(38.5\,{\scriptscriptstyle\pm}\,0.5\) \\
Two-level FFT & 128 & .06/.15 & 32 & \(8.1\,{\scriptscriptstyle\pm}\,0.4\) & \(18.2\,{\scriptscriptstyle\pm}\,0.8\) & \cellcolor{green!20}\(29.9\,{\scriptscriptstyle\pm}\,1.1\) & \cellcolor{green!20}\(37.2\,{\scriptscriptstyle\pm}\,0.5\) & \cellcolor{green!20}\(40.4\,{\scriptscriptstyle\pm}\,0.5\) \\
Haar Delay & 128 & .10 & 48 & \(8.4\,{\scriptscriptstyle\pm}\,0.4\) & \(17.1\,{\scriptscriptstyle\pm}\,1.1\) & \(26.9\,{\scriptscriptstyle\pm}\,0.8\) & \(33.1\,{\scriptscriptstyle\pm}\,0.8\) & \(35.6\,{\scriptscriptstyle\pm}\,0.4\) \\
Haar Delay & 128 & .15 & 48 & \(7.5\,{\scriptscriptstyle\pm}\,0.4\) & \(16.6\,{\scriptscriptstyle\pm}\,0.9\) & \(26.7\,{\scriptscriptstyle\pm}\,0.8\) & \(33.5\,{\scriptscriptstyle\pm}\,1.1\) & \(36.5\,{\scriptscriptstyle\pm}\,1.1\) \\
FFT Delay & 128 & .15 & 48 & \(8.1\,{\scriptscriptstyle\pm}\,0.5\) & \cellcolor{green!20}\(18.6\,{\scriptscriptstyle\pm}\,0.6\) & \(29.8\,{\scriptscriptstyle\pm}\,0.5\) & \(36.5\,{\scriptscriptstyle\pm}\,0.5\) & \(38.7\,{\scriptscriptstyle\pm}\,0.8\) \\
PCA delay & 128 & .10 & 48 & \cellcolor{green!20}\(8.5\,{\scriptscriptstyle\pm}\,0.1\) & \(17.1\,{\scriptscriptstyle\pm}\,0.7\) & \(26.9\,{\scriptscriptstyle\pm}\,0.6\) & \(32.6\,{\scriptscriptstyle\pm}\,0.6\) & \(35.0\,{\scriptscriptstyle\pm}\,0.3\) \\
PCA delay & 768 & .15 & 32 & \(6.7\,{\scriptscriptstyle\pm}\,0.5\) & \(13.2\,{\scriptscriptstyle\pm}\,0.7\) & \(20.3\,{\scriptscriptstyle\pm}\,0.5\) & \(25.9\,{\scriptscriptstyle\pm}\,1.2\) & \(29.1\,{\scriptscriptstyle\pm}\,0.9\) \\
\addlinespace[2pt]

\rowcolor{tabsection}\multicolumn{9}{@{}l}{\textbf{ELF-B, Qwen3.5}} \\
Baseline & 128 & -- & 64 & \(8.6\,{\scriptscriptstyle\pm}\,0.6\) & \(19.9\,{\scriptscriptstyle\pm}\,1.2\) & \(29.8\,{\scriptscriptstyle\pm}\,1.0\) & \(34.2\,{\scriptscriptstyle\pm}\,0.6\) & \(36.0\,{\scriptscriptstyle\pm}\,0.7\) \\
Baseline & 256 & -- & 64 & \(7.9\,{\scriptscriptstyle\pm}\,0.6\) & \(19.6\,{\scriptscriptstyle\pm}\,0.9\) & \(29.5\,{\scriptscriptstyle\pm}\,1.3\) & \(34.2\,{\scriptscriptstyle\pm}\,0.6\) & \(35.0\,{\scriptscriptstyle\pm}\,0.7\) \\
Baseline & 1024 & -- & 64 & \(7.8\,{\scriptscriptstyle\pm}\,0.5\) & \(18.6\,{\scriptscriptstyle\pm}\,0.9\) & \(29.9\,{\scriptscriptstyle\pm}\,0.7\) & \(33.7\,{\scriptscriptstyle\pm}\,0.7\) & \(35.3\,{\scriptscriptstyle\pm}\,0.9\) \\
Two-level FFT & 128 & .06/.15 & 32 & \(9.3\,{\scriptscriptstyle\pm}\,0.7\) & \(20.6\,{\scriptscriptstyle\pm}\,0.6\) & \(31.2\,{\scriptscriptstyle\pm}\,0.7\) & \(35.3\,{\scriptscriptstyle\pm}\,0.8\) & \(35.5\,{\scriptscriptstyle\pm}\,0.3\) \\
Haar Delay & 128 & .15 & 64 & \(8.5\,{\scriptscriptstyle\pm}\,0.3\) & \(21.3\,{\scriptscriptstyle\pm}\,0.9\) & \(31.5\,{\scriptscriptstyle\pm}\,0.5\) & \(37.5\,{\scriptscriptstyle\pm}\,0.8\) & \cellcolor{green!20}\(38.2\,{\scriptscriptstyle\pm}\,0.7\) \\
FFT Delay & 128 & .15 & 32 & \cellcolor{green!20}\(10.3\,{\scriptscriptstyle\pm}\,0.6\) & \cellcolor{green!20}\(23.5\,{\scriptscriptstyle\pm}\,0.9\) & \(32.6\,{\scriptscriptstyle\pm}\,1.1\) & \(36.4\,{\scriptscriptstyle\pm}\,0.8\) & \(36.5\,{\scriptscriptstyle\pm}\,1.4\) \\
FFT Delay & 128 & .10 & 48 & \(9.6\,{\scriptscriptstyle\pm}\,0.5\) & \(22.4\,{\scriptscriptstyle\pm}\,1.4\) & \cellcolor{green!20}\(33.1\,{\scriptscriptstyle\pm}\,0.9\) & \cellcolor{green!20}\(37.6\,{\scriptscriptstyle\pm}\,1.1\) & \cellcolor{green!20}\(38.2\,{\scriptscriptstyle\pm}\,1.2\) \\
PCA delay & 128 & .186 & 64 & \(8.4\,{\scriptscriptstyle\pm}\,0.3\) & \(19.5\,{\scriptscriptstyle\pm}\,0.7\) & \(29.6\,{\scriptscriptstyle\pm}\,1.1\) & \(33.6\,{\scriptscriptstyle\pm}\,0.6\) & \(35.2\,{\scriptscriptstyle\pm}\,0.9\) \\
\addlinespace[2pt]

\rowcolor{tabsection}\multicolumn{9}{@{}l}{\textbf{ELF-M, GPT-2}} \\
Baseline & 128 & -- & 48 & \(12.6\,{\scriptscriptstyle\pm}\,0.5\) & \(22.6\,{\scriptscriptstyle\pm}\,1.0\) & \(32.0\,{\scriptscriptstyle\pm}\,1.2\) & \(36.3\,{\scriptscriptstyle\pm}\,1.0\) & \(39.5\,{\scriptscriptstyle\pm}\,1.0\) \\
Haar Delay & 128 & .15 & 32 & \cellcolor{green!20}\(13.0\,{\scriptscriptstyle\pm}\,1.1\) & \(25.1\,{\scriptscriptstyle\pm}\,0.4\) & \(36.3\,{\scriptscriptstyle\pm}\,1.2\) & \(42.3\,{\scriptscriptstyle\pm}\,1.1\) & \(45.3\,{\scriptscriptstyle\pm}\,0.5\) \\
FFT Delay & 128 & .15 & 32 & \cellcolor{green!20}\(13.0\,{\scriptscriptstyle\pm}\,0.7\) & \cellcolor{green!20}\(25.4\,{\scriptscriptstyle\pm}\,0.5\) & \cellcolor{green!20}\(36.4\,{\scriptscriptstyle\pm}\,0.5\) & \cellcolor{green!20}\(42.4\,{\scriptscriptstyle\pm}\,1.0\) & \cellcolor{green!20}\(45.4\,{\scriptscriptstyle\pm}\,0.5\) \\
\addlinespace[2pt]

\rowcolor{tabsection}\multicolumn{9}{@{}l}{\textbf{ELF-M, Qwen3.5}} \\
Baseline & 256 & -- & 48 & \(16.9\,{\scriptscriptstyle\pm}\,0.4\) & \(30.0\,{\scriptscriptstyle\pm}\,0.8\) & \(39.2\,{\scriptscriptstyle\pm}\,0.7\) & \(42.0\,{\scriptscriptstyle\pm}\,1.2\) & \(42.2\,{\scriptscriptstyle\pm}\,1.0\) \\
Haar Delay & 256 & .15 & 64 & \cellcolor{green!20}\(18.0\,{\scriptscriptstyle\pm}\,1.2\) & \cellcolor{green!20}\(34.8\,{\scriptscriptstyle\pm}\,0.8\) & \(44.9\,{\scriptscriptstyle\pm}\,0.7\) & \(50.9\,{\scriptscriptstyle\pm}\,0.8\) & \(51.7\,{\scriptscriptstyle\pm}\,0.7\) \\
FFT Delay & 256 & .15 & 48 & \(17.8\,{\scriptscriptstyle\pm}\,0.4\) & \(34.6\,{\scriptscriptstyle\pm}\,1.5\) & \cellcolor{green!20}\(46.5\,{\scriptscriptstyle\pm}\,1.5\) & \cellcolor{green!20}\(51.0\,{\scriptscriptstyle\pm}\,1.1\) & \cellcolor{green!20}\(52.6\,{\scriptscriptstyle\pm}\,0.5\) \\
\bottomrule
\end{tabular*}
\caption{\textbf{ELF-B and ELF-M on GSM8K.} 
We tune \(s\) on 512 held-out examples at 32 steps with CFG 2 and reuse it across budgets for all ELF-M rows, ELF-B rows with \(d\geq384\), and the ELF-B Qwen3.5 baseline and two-level FFT at \(d=128\). \(d\) is the bottleneck width. Two-level rows list both thresholds. The loss ablation doubles the high-frequency weight. PCA delays the lower-variance half of the hidden directions. Green marks the best accuracy per model and budget.}
\label{tab:app_fft_elf_gsm}
\end{table}

\textbf{GSM8K.} ELF-M has 366M trainable parameters with GPT-2 Base at width 128 and 329M with Qwen3.5 at width 256. Given an arithmetic word problem, the model generates an executable Python function, and accuracy is
  measured by executing the generated code and comparing its output with the
  ground-truth answer. Table~\ref{tab:app_fft_elf_gsm} compares
  the baseline and FFT Delay across different numbers of generation steps for GPT-2 Base and Qwen3.5-0.8B representation
  spaces. FFT Delay consistently improves accuracy for both encoders.

\begin{figure*}[t!]
    \centering
        \centering
        \includegraphics[width=\linewidth]{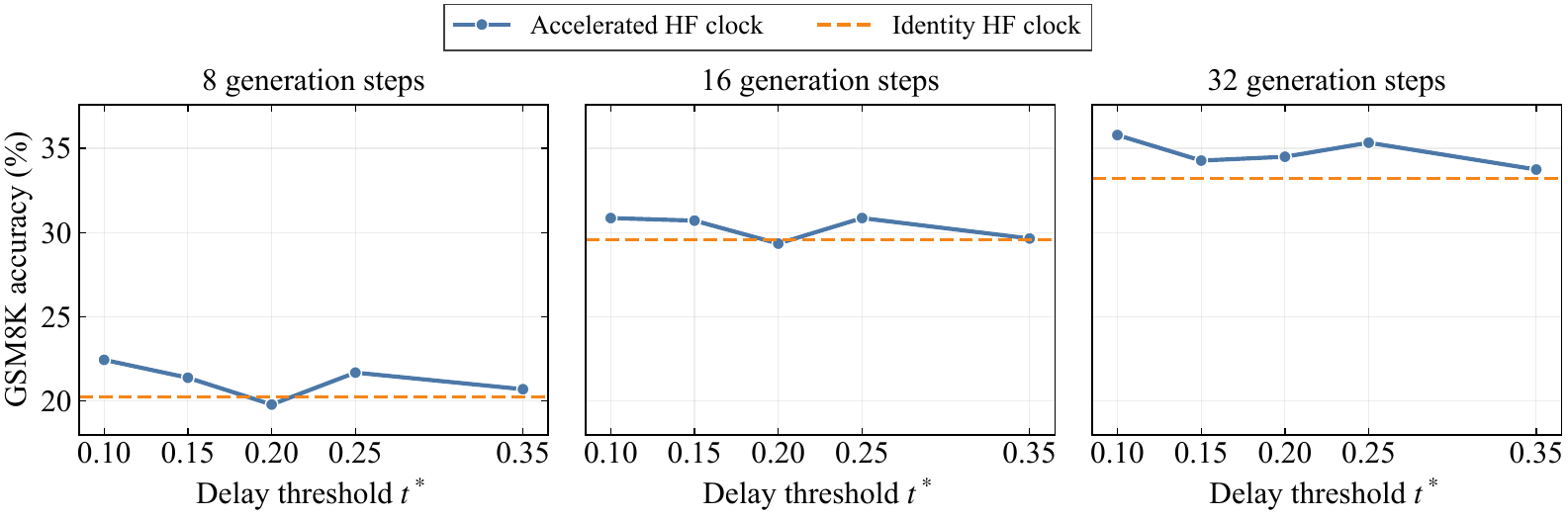}
        \caption{
  \textbf{Delay threshold and HF clock for Haar Delay on GSM8K.}
  All curves use a Haar decomposition with ELF-B and GPT-2 Base. We vary $t^*$ for the accelerated clock and fix $t^*=0.15$ for the identity clock (dashed lines). Each point shows the best test accuracy across CFG scales and SD3 shifts.
  }
        \label{fig:exps_ablation_t_star}
\end{figure*}

\textbf{Haar Delay ablation.} In Figure~\ref{fig:exps_ablation_t_star}, the accelerated clock covers the full HF trajectory after the switch, while the identity clock follows the original time $t$. For the accelerated clock, $t^*=0.10$ gives the highest accuracy at 8 and 32 steps and ties with $t^*=0.25$ at 16 steps.

We compare the two clocks at the same threshold $t^*=0.15$, selecting the best CFG scale and SD3 shift separately for each clock at each budget. Peak test accuracy is $1.1$ percentage points higher with the accelerated clock at 8, 16, and 32 steps.

\textbf{Shifted timestep distribution.} FFT Delay changes when high frequencies are generated, so part of its gain might come from a shifted timestep distribution alone. Our setup already isolates this effect, since the training and sampling schedules are tuned separately for the baseline and FFT Delay (Table~\ref{tab:app_hyperparameters}).

\textbf{Frequency-weighted loss.} We also train the baseline with a frequency-weighted loss, which changes the contribution of each frequency band to the training objective but not the generation order. Results for ELF-B with GPT-2 are shown in Table~\ref{tab:app_fft_elf_gsm}. This modification brings noticeable improvements over the baseline only at 4 and 8 generation steps, while underperforming FFT Delay at 8, 16, 32, and 64 steps.

\textbf{Two-stage sampler.} We use the ELF-B baseline with GPT-2 Base and no frequency split. At SD3 shift 48, we generate a draft in 27 steps, add fresh noise to return to $t=0.10$, and refine for 5 steps with the draft as the initial self-conditioning input. Mean accuracy across five sampling seeds at 32 steps is $29.8$\%, compared with $30.2$\% for the baseline and $36.5$\% for FFT Delay (Table~\ref{tab:app_fft_elf_gsm}).

\textbf{Choice of the transform.} First, we replace the Fourier transform with the Haar transform~\cite{pavasovic2026wait} across all models and text encoders (Table~\ref{tab:app_fft_elf_gsm}). We find that the Fourier transform outperforms the Haar transform in most settings. 

Second, we compare one-level and two-level FFT Delay for ELF-B at $d=128$ (Table~\ref{tab:app_fft_elf_gsm}). The two-level variant activates successive bands at $t^*=0.06$ and $0.15$. With GPT-2, it ties the one-level model at 4 steps to the reported precision, scores lower at 8 steps, and scores higher at 16, 32, and 64 steps (40.4\% versus 38.7\% at 64). With Qwen3.5, it trails both one-level configurations at all five budgets (35.5\% versus 38.2\% for the stronger one-level model at 64). The configurations also differ in sampling shift or training seeds, so these comparisons do not isolate the effect of adding a second level.

\begin{figure*}[t!]
    \centering
        \centering
        \includegraphics[width=\linewidth]{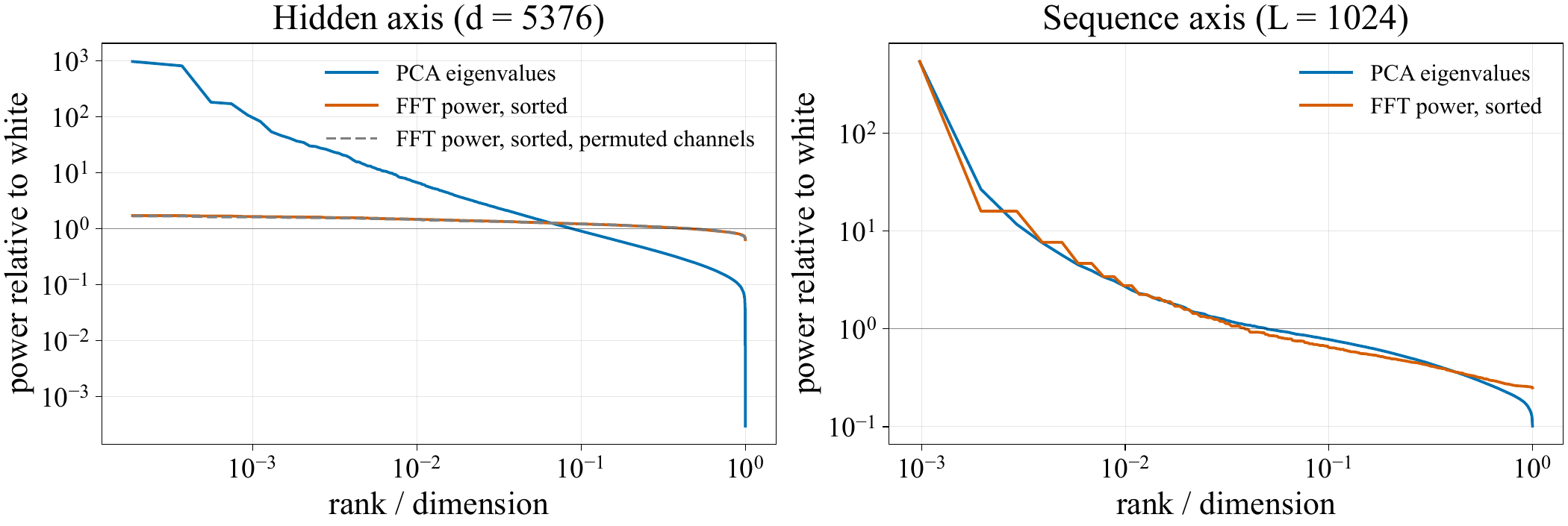}
        \caption{
  \textbf{PCA and Fourier spectra along hidden and sequence axes.}
  We compare ranked PCA eigenvalues with sorted FFT power for centered final-layer representations of Gemma 4 31B, normalized by their mean power.
  Along the sequence axis, both spectra exhibit similar decay.
  Along the hidden axis, FFT power remains nearly flat despite strongly decaying PCA eigenvalues.
  }
        \label{fig:app_analysis_pca}
\end{figure*}

\textbf{PCA Delay.} We also observe a power-law-like decay in the PCA spectrum of final-layer representations along the hidden dimension. Figure~\ref{fig:app_analysis_pca} compares PCA eigenvalues and sorted Fourier power along the hidden and sequence axes for Gemma 4 31B. Along the sequence axis, the two spectra exhibit similar decay. Along the hidden axis, however, the Fourier power remains nearly flat, while PCA eigenvalues decay strongly. Unlike token positions, hidden dimensions have no natural spatial ordering, so the Fourier basis does not need to capture their correlation structure. PCA instead identifies a data-dependent basis that reveals this spectral concentration.

Based on this finding, we tried to apply PCA Delay to the hidden dimension.  The results are in Table~\ref{tab:app_fft_elf_gsm}, but we did not find it consistently outperforms the baseline.

\begin{table}[t!]
\centering
\footnotesize
\setlength{\tabcolsep}{3pt}
\renewcommand{\arraystretch}{1.14}
\begin{tabular*}{\linewidth}{@{\extracolsep{\fill}}lccrrrr@{}}
\toprule
& & & \multicolumn{4}{c}{Generation steps} \\
\cmidrule(lr){4-7}
Method & Native switch & Training updates & 16 & 32 & 48 & 64 \\
\midrule
Baseline & -- & 460,000 & \(9.3\,{\scriptscriptstyle\pm}\,0.5\) & \(12.1\,{\scriptscriptstyle\pm}\,0.1\) & \(12.0\,{\scriptscriptstyle\pm}\,0.5\) & \(11.7\,{\scriptscriptstyle\pm}\,0.2\) \\
FFT Delay & .573 & 460,000 & \(16.5\,{\scriptscriptstyle\pm}\,0.9\) & \(18.4\,{\scriptscriptstyle\pm}\,0.4\) & \(19.8\,{\scriptscriptstyle\pm}\,0.8\) & \(19.9\,{\scriptscriptstyle\pm}\,0.7\) \\
FFT Delay & .705 & 440,000 & \(14.7\,{\scriptscriptstyle\pm}\,0.1\) & \(18.2\,{\scriptscriptstyle\pm}\,0.6\) & \(17.8\,{\scriptscriptstyle\pm}\,0.7\) & \(18.0\,{\scriptscriptstyle\pm}\,0.6\) \\
\bottomrule
\end{tabular*}
\caption{
\textbf{TEncDM on GSM8K using GPT-2 latents.}
We compare the baseline and FFT Delay across generation steps. Test accuracy (\%) is averaged over three sampling seeds. FFT Delay improves accuracy by 6.3 and 8.2 percentage points at 32 and 64 steps, respectively.
}
\label{tab:fft_tencdm}
\end{table}

\textbf{Generalization to TEncDM.} We focus on latent DLMs that operate in the latent space of pretrained text encoders. ELF represents a general flow-matching transformer, which allows us to study different pretrained latent representations. To test another latent diffusion design, we train the diffusion model of TEncDM~\citep{shabalin2025tencdm} on top of GPT-2 latents. FFT improves GSM8K accuracy over the baseline by 6.3 percentage points at 32 generation steps and 8.2 points at 64 (Table~\ref{tab:fft_tencdm}).

\textbf{Other benchmarks.} We evaluate FFT Delay on a broader set of conditional-generation tasks:
  L0-Trace~\citep{sun2025l0},
  xLAM~\citep{liu2024apigen}, Sudoku~\citep{rao2019sudoku}, and
  WikiSQL~\citep{zhong2017seq2sql}. These benchmarks cover both natural-language
  and structured generation. In our L0-Trace adaptation, the
  model generates the complete execution trace of a synthetic scalar-loop program,
  evaluated by exact match. xLAM conditions on a user query and the available tool
  schemas and generates the corresponding JSON function calls, also evaluated by
  exact match. For Sudoku, the model completes a partially filled $9\times9$ grid,
  and we report the percentage of valid solutions that preserve the given clues.
  Finally, WikiSQL requires generating an SQL query from a natural-language
  question and the corresponding table schema, evaluated by exact match.

  For these four benchmarks, we select the SD3 sampling shift $s_{\mathrm{infer}}$ on the validation set at 32 generation steps, separately for the baseline and FFT Delay. We reuse the selected shift at 4 steps without retuning. Table~\ref{tab:app_hyperparameters} lists the final training and sampling hyperparameters.

\begin{figure*}[t!]
    \centering
        \centering
        \includegraphics[width=\linewidth]{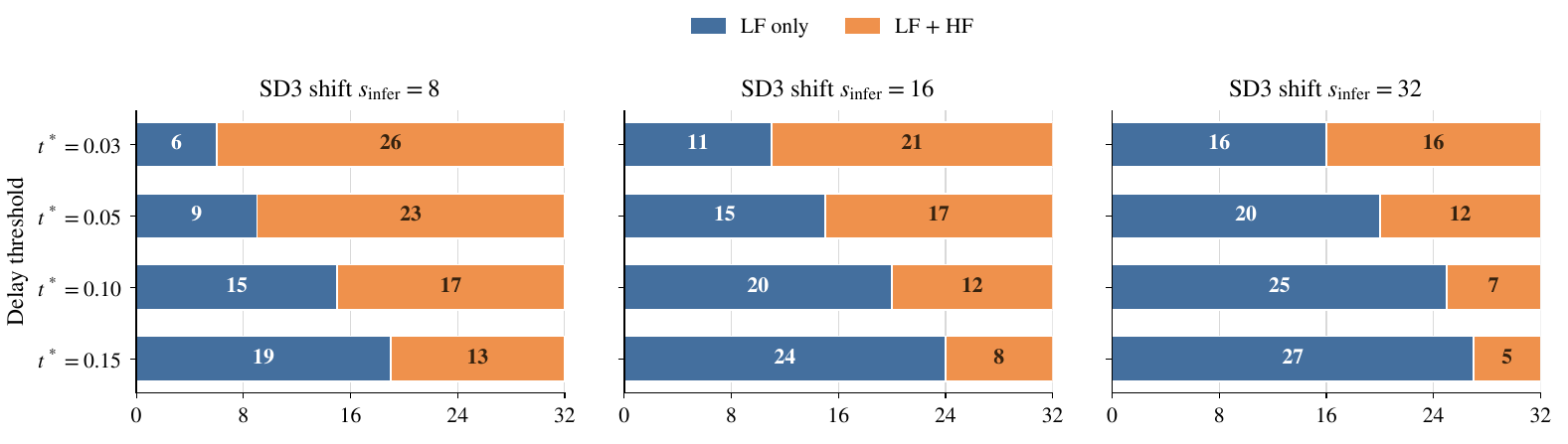}
        \caption{
  \textbf{Allocation of 32 sampling steps in FFT Delay.}
  Each bar counts LF-only intervals ending at or before $t^*$ (blue) and joint LF and HF intervals starting at or after $t^*$ (orange). Moving the nearest interior grid point to $t^*$ keeps the total at 32 for every threshold and SD3 shift.
  }
        \label{fig:app_hf_lf_step_allocation}
\end{figure*}

\textbf{Sampling budget.} LF evolves over all 32 intervals in Figure~\ref{fig:app_hf_lf_step_allocation}. At $t^*=0.15$, increasing the SD3 shift from 8 to 32 reduces the number of joint updates from 13 to 5. Each joint update uses the same denoiser prediction for both bands. With two-branch classifier-free guidance, both the baseline and FFT Delay make 64 denoiser calls per batch at 32 steps, followed by one decoder call.

\end{document}